\PassOptionsToPackage{unicode}{hyperref}
\PassOptionsToPackage{hyphens}{url}
\documentclass[
  11pt,
  oneside]{book}
\usepackage{amsmath,amssymb}
\usepackage{iftex}
\ifPDFTeX
  \usepackage[T1]{fontenc}
  \usepackage[utf8]{inputenc}
  \usepackage{textcomp} 
\else 
  \usepackage{unicode-math} 
  \defaultfontfeatures{Scale=MatchLowercase}
  \defaultfontfeatures[\rmfamily]{Ligatures=TeX,Scale=1}
\fi
\usepackage{lmodern}
\ifPDFTeX\else
\fi
\IfFileExists{upquote.sty}{\usepackage{upquote}}{}
\IfFileExists{microtype.sty}{
  \usepackage[]{microtype}
  \UseMicrotypeSet[protrusion]{basicmath} 
}{}
\makeatletter
\@ifundefined{KOMAClassName}{
  \IfFileExists{parskip.sty}{%
    \usepackage{parskip}
  }{
    \setlength{\parindent}{0pt}
    \setlength{\parskip}{6pt plus 2pt minus 1pt}}
}{
  \KOMAoptions{parskip=half}}
\makeatother
\usepackage{xcolor}
\usepackage[letterpaper,margin=1in]{geometry}
\usepackage{longtable,booktabs,array}
\usepackage{calc} 
\usepackage{etoolbox}
\makeatletter
\patchcmd\longtable{\par}{\if@noskipsec\mbox{}\fi\par}{}{}
\makeatother
\IfFileExists{footnotehyper.sty}{\usepackage{footnotehyper}}{\usepackage{footnote}}
\makesavenoteenv{longtable}
\usepackage{graphicx}
\makeatletter
\def\maxwidth{\ifdim\Gin@nat@width>\linewidth\linewidth\else\Gin@nat@width\fi}
\def\maxheight{\ifdim\Gin@nat@height>\textheight\textheight\else\Gin@nat@height\fi}
\makeatother
\setkeys{Gin}{width=\maxwidth,height=\maxheight,keepaspectratio}
\makeatletter
\def\fps@figure{htbp}
\makeatother
\providecommand{\tightlist}{%
  \setlength{\itemsep}{0pt}\setlength{\parskip}{0pt}}
\ifLuaTeX
  \usepackage{selnolig}  
\fi
\usepackage{bookmark}
\IfFileExists{xurl.sty}{\usepackage{xurl}}{} 
\hypersetup{
  pdftitle={AI Safety: How Would We Know?},
  pdfauthor={Zachary Robertson},
  hidelinks,
  pdfcreator={LaTeX via pandoc}}

\title{AI Safety: How Would We Know?}
\usepackage{etoolbox}
\makeatletter
\providecommand{\subtitle}[1]{
  \apptocmd{\@title}{\par {\large #1 \par}}{}{}
}
\makeatother
\subtitle{Optimization, Evidence, and Assurance}
\author{Zachary Robertson}
\date{As taught in Stanford CS 120, Autumn 2026}

\newsavebox{\displaybox}
\newcommand{\fitdisplay}[1]{%
  \sbox{\displaybox}{$\displaystyle #1$}%
  \ifdim\wd\displaybox>\linewidth
    \resizebox{\linewidth}{!}{\usebox{\displaybox}}%
  \else\usebox{\displaybox}\fi}
\usepackage[labelformat=empty,font=small,skip=5pt]{caption}
\makeatletter
\newcommand{\readerpartgraphic}{}
\let\readeroriginalendpart\@endpart
\renewcommand{\@endpart}{%
  \ifx\readerpartgraphic\@empty\else
    \vskip 2.5em
    {\centering\readerpartgraphic\par}%
    \ifx\readerpartcaption\@empty\else
      \medskip{\centering\small\readerpartcaption\par}%
    \fi
    \global\let\readerpartgraphic\@empty
  \fi
  \readeroriginalendpart}
\newcommand{\readertitle}[1]{%
  \hypersetup{pageanchor=false}%
  \begin{titlepage}
    \vspace*{\stretch{1}}
    {\centering{\LARGE\@title\par}%
      \vspace{1.25em}{\large\@author\par}%
      \vspace{0.6em}\@date\par}
    \vspace{2.75em}
    {\centering\bfseries Abstract\par}
    \medskip
    \begin{center}
      \begin{minipage}{0.86\linewidth}
        \noindent #1\par
      \end{minipage}
    \end{center}
    \vspace*{\stretch{2}}
  \end{titlepage}%
  \hypersetup{pageanchor=true}}
\newcommand{\readercontents}{%
  \clearpage\thispagestyle{plain}%
  \phantomsection\pdfbookmark[0]{\contentsname}{reader-contents}%
  {\parindent\z@\normalfont\Huge\bfseries\contentsname\par}%
  \vspace{0.7\baselineskip}%
  \begingroup\normalsize\setlength{\parskip}{0pt}\setlength{\parindent}{0pt}%
  \renewcommand*\l@part[2]{\par\addvspace{8pt}\noindent\textbf{##1}\hfill\textbf{##2}\par}%
  \renewcommand*\l@chapter{\@dottedtocline{0}{1.2em}{0pt}}%
  \@starttoc{toc}\endgroup}
\makeatother
\newsavebox{\readerquotebox}
\definecolor{readerquoterule}{gray}{0.59}
\renewenvironment{quote}{%
  \par\addvspace{8pt}\noindent\begingroup
  \begin{lrbox}{\readerquotebox}%
  \begin{minipage}{\dimexpr\linewidth-26pt\relax}\raggedright\ignorespaces
}{%
  \end{minipage}\end{lrbox}%
  \hspace*{5pt}\leavevmode\hbox{{\color{readerquoterule}\vrule width 1.5pt}%
    \hspace{11pt}\usebox{\readerquotebox}}%
  \endgroup\par\addvspace{8pt}}
\newcommand{\readerimage}[1]{\par\addvspace{5pt}{\centering #1\par}\addvspace{5pt}}

\begin{document}
\frontmatter
\readertitle{How do we know if an AI system is actually safe: not just in principle or a benchmark, but under deployment and optimization pressure? This book explores this question from the point of view of assurance: developing and assessing arguments for safety claims under explicit assumptions. This often involves composing empirical observations and analysis into valid claims. It begins with model behavior as the unit of analysis, then progressively expands that boundary to agent policies, interaction processes, and the institutional ecosystem. It examines what types of assurance are required as optimization pressure in increasingly capable systems exploits misspecification, incomplete evaluation, feedback processes, and institutional structure. It asks what evidence would support an assurance claim, what makes an evaluation valid, and whether governance structures allow people and forums to demand evidence, challenge decisions, and hold institutions accountable.}

{
\setcounter{tocdepth}{0}
\readercontents
}
\mainmatter
\def\readerpartgraphic{\includegraphics[width=\linewidth]{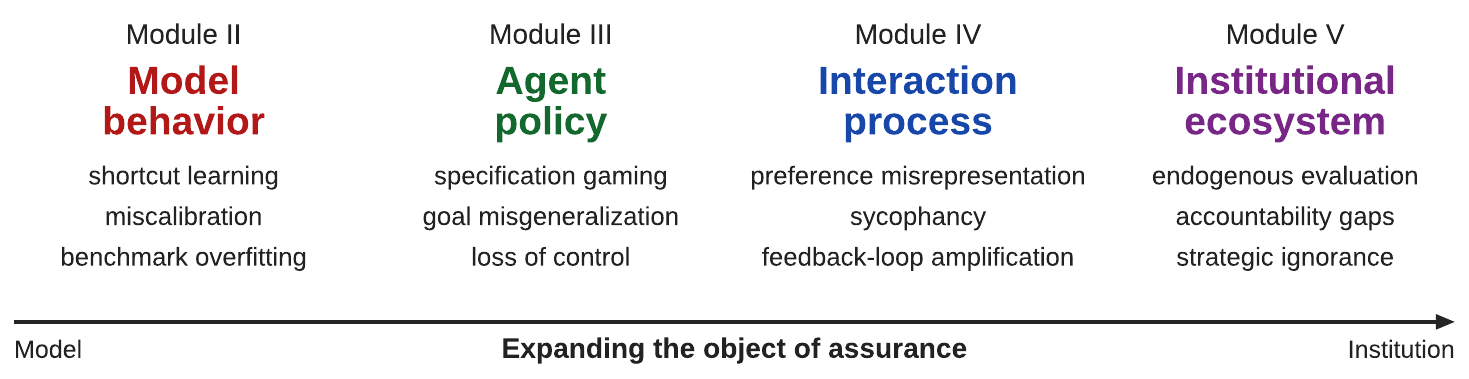}}
\def\readerpartcaption{Module I sets the frame. As the assurance boundary expands from model to
institution, later modules inherit earlier concerns.}
\part{Framing Safety and Assurance}\label{module-1}

\chapter{1. Framing Safety and Assurance}\label{m1_t1}

This book is about AI safety as an assurance problem.
Hendrycks\textquotesingle{} \emph{Introduction to AI Safety, Ethics, and
Society} {[}1{]} develops a broad treatment of AI risks, safety, ethics,
and governance. Leveson\textquotesingle s \emph{Engineering a Safer
World: Systems Thinking Applied to Safety} {[}2{]} develops a
system-theoretic approach to safety engineering. The focus here is on
what evidence justifies safety claims and how optimization pressure can
undermine that evidence.

The book grew out of Stanford CS 120. Part of its organization adapts a
pedagogical abstraction from Stanford\textquotesingle s CS 221,
\emph{Artificial Intelligence: Principles and Techniques}, which
organizes AI systems into a
\href{https://stanford-cs221.github.io/spring2026/modules/module.html\#include=general\%2Fcourse-content.js&slideId=paradigm&level=0}{basic
paradigm} of increasingly expressive representations and their
instantiation as artifacts.

What makes this book distinct is to consider each unit of analysis from
the point of view of assurance. This leads to different questions, and
the use of the abstraction shifts accordingly.

Machine learning focuses on using large amounts of data to train a
model. Types of AI systems can likewise be organized by the
expressiveness of their representation. However, the stages of
instantiation are mostly fixed: modeling, learning, and inference. If
done properly, the resulting model will be able to make usable
inferences beyond the training examples, i.e., generalization. This can
be formalized with statistics and probability theory.

The basic shift in the study of AI safety is that successful
generalization is \textbf{not} taken as the end of the story. Instead,
the focus is on what types of \textbf{assurance} are required as
optimization pressure in increasingly capable systems exploits
misspecification, incomplete evaluation, feedback processes, and
institutional structure.

Ultimately, evaluation itself is an object of optimization.
Institutions, groups of individuals, and environments shape norms and
influence what is considered sufficiently "safe." These groups can game
the specification of what is considered safe and can influence how the
evaluation of safety is carried out or interpreted. In addition to
asking whether a system is acceptably safe, this book asks when the
process for deciding acceptability itself becomes an object of
optimization. Who defines, measures, and assesses "safety" is a central
question throughout the book.

Fixing a unit of analysis fixes which artifact or
system\textquotesingle s behavior must be assured. The interest here
extends beyond certifying statistical generalization. Assurance consists
of identifying \textbf{hazards} and characterizing the \textbf{risk}
that potential harms are realized by the system.

These terms are distinguished in causal order. A failure is a component
or process departing from its intended behavior. A hazard is a system
condition or mechanism that is a source of potential harm; it is often
what a failure leaves behind. Risk is the chance and severity that a
hazard is realized as harm, and it depends on operating conditions. A
harm is a realized outcome that is negative to interests. While the
hazard may originate from a generalization failure - i.e. spurious or
shortcut learning - the potential harms and their mitigation require
assurance beyond generalization. Finally, the nature of the appropriate
assurance also depends on the expressiveness and context of the relevant
system implementation.

Consider a content filter trained on crowd-sourced toxicity labels.
Shortcut learning that fits dialect as a proxy for toxicity is a
failure. The resulting spurious correlation in the deployed filter is a
hazard. The risk depends on prevalence of the dialect versus toxicity,
the scale of the deployment, and the impact of wrongful filtering. One
potential harm could be systematic filtering of content from speakers of
that particular dialect. The risk of this harm would depend on the
operating conditions of that filter.

Four levels of expressiveness are recognized. \textbf{Reflex-based
systems} simply perform a fixed sequence of operations on a given input.
Examples include image classifiers, spam filters, and thermostat-like
control systems. \textbf{State-based systems} model the state of a world
and transitions between states which are triggered by actions. Examples
include factory-line robots, chess engines, and LLMs with simple
tool-use loops. \textbf{Variable-based systems} represent a desired
solution as an assignment subject to constraints or other factors.
Examples include Uber routing, airline scheduling, and object tracking.
Finally, \textbf{logic-based systems} represent knowledge, rules, and
constraints as logical formulas and derive consequences using explicit
inference rules. Examples include theorem provers, expert systems, and
access-control management systems.

Three stages of implementation are also recognized. \textbf{Modeling}
sets the architecture of the AI system and determines which aspects can
be adjusted. \textbf{Learning} determines how the system is adjusted,
whether through data, optimization, prompt iteration, or other forms of
adaptation. \textbf{Inference} determines how the system is deployed or
used for its end purpose. The stages locate where hazards enter: a
hazard may be introduced by a modeling choice, amplified by a learning
procedure, and realized as harm only at inference in deployment.

With these abstractions in place, we can state the book's recurring
question:

\begin{quote}
What must be assured for this module, and what can optimization pressure
exploit?
\end{quote}

The aim is to break down assurance by unit of analysis, hazards, and
potential harms, with case studies based on typical systems.

The four modules that follow each study one unit of analysis: reactive
model behavior and development-time optimization (module 2), sequential
decision-making and agency (module 3), adaptive interaction and
sociotechnical dynamics (module 4), and evaluation, governance, and
institutional assurance (module 5). The table gives examples of failure
modes and assurance problems, not an exhaustive or mutually exclusive
taxonomy. In Module IV, preference misrepresentation concerns whose
preferences are represented and whether substantive disagreement is
obscured; aggregating preferences is not itself a failure.

\begin{longtable}[]{@{}
  >{\raggedright\arraybackslash}p{(\columnwidth - 10\tabcolsep) * \real{0.0850}}
  >{\raggedright\arraybackslash}p{(\columnwidth - 10\tabcolsep) * \real{0.1500}}
  >{\raggedright\arraybackslash}p{(\columnwidth - 10\tabcolsep) * \real{0.2060}}
  >{\raggedright\arraybackslash}p{(\columnwidth - 10\tabcolsep) * \real{0.1850}}
  >{\raggedright\arraybackslash}p{(\columnwidth - 10\tabcolsep) * \real{0.2120}}
  >{\raggedright\arraybackslash}p{(\columnwidth - 10\tabcolsep) * \real{0.1620}}@{}}
\toprule\noalign{}
\begin{minipage}[b]{\linewidth}\raggedright
Module
\end{minipage} & \begin{minipage}[b]{\linewidth}\raggedright
Unit of analysis
\end{minipage} & \begin{minipage}[b]{\linewidth}\raggedright
Illustrative problems
\end{minipage} & \begin{minipage}[b]{\linewidth}\raggedright
Hazards
\end{minipage} & \begin{minipage}[b]{\linewidth}\raggedright
Potential Harms
\end{minipage} & \begin{minipage}[b]{\linewidth}\raggedright
Typical Systems
\end{minipage} \\
\midrule\noalign{}
\endhead
\bottomrule\noalign{}
\endlastfoot
II & Model behavior & shortcut learning, miscalibration, benchmark
overfitting & spurious correlations, untested inputs, evaluation blind
spots & wrongful filtering or denial, unequal error burdens, unsafe
decisions, degraded reliability & classifier, content filter \\
III & Agent policy & specification gaming, goal misgeneralization, loss
of control & proxy rewards, world-model errors, side-effects, long
horizons & physical or economic damage, resource loss, policy
violations, irreversible side-effects & chess engine, robot planner,
tool-using LLM \\
IV & Interaction process & preference misrepresentation, sycophancy,
feedback-loop amplification & human bias, feedback channels, strategic
responses, non-stationarity & distorted decisions, loss of autonomy,
entrenched inequities, degraded information environments & recommender,
team coordinator, assistant \\
V & Institutional ecosystem & endogenous evaluation, accountability
gaps, strategic ignorance & metric definitions, evaluator dependence,
jurisdiction gaps, opportunities to externalize costs & systemic
externalities, weakened oversight, concentrated power, persistent unsafe
deployment & platform market, regulatory deployment, benchmarking
organization \\
\end{longtable}

Each unit of analysis is a perspective, not a declaration of exclusive
categories. For example, it is possible for an RL agent to use reflexes
to navigate an environment. Similarly, assurance will not always cleanly
reduce to one module of analysis. Finally, we emphasize the modules are
neither exclusive categories nor hierarchical.

In summary, the basic vocabulary of hazards, potential harms, and risks
was introduced. Beyond the organizing modules, there are two further
questions to be addressed. First, \hyperref[m1_t2]{what is the object of
assurance?} Second, \hyperref[m1_t3]{what counts as an assurance claim?}

\clearpage
\section*{References}\label{references-m1_t1}

{[}1{]} Hendrycks, D. (2024).
\href{https://arxiv.org/abs/2411.01042}{\emph{Introduction to AI Safety,
Ethics, and Society}}. arXiv:2411.01042.

{[}2{]} Leveson, N. G. (2012).
\href{https://mitpress.mit.edu/9780262016629/engineering-a-safer-world/}{\emph{Engineering
a Safer World: Systems Thinking Applied to Safety}}. MIT Press.

\chapter{2. What is the object of assurance?}\label{m1_t2}

Safety claims require specifying the intended system under
consideration. It is tempting to ask, "Is AI safe?" because discourse
often benefits from productive ambiguity. Indeed, AI at a system-level
is a bit of a moving target in terms of deployment, capabilities, and
operating conditions. A system boundary attempts to separate which parts
of the system are the \textbf{object of assurance} and which parts are
treated as part of its environment.

The object of assurance is the bounded artifact, system, or institution
about which a claim is actually made. This is distinct from the
\textbf{unit of analysis}, which provides a representation for
generating well-specified claims. System boundaries are then
specifications of the variables intended to be modeled in a system, not
inherent factorizations of the world. A system boundary helps determine
which hazards are plainly visible, which aspects are treated as
endogenous, and ultimately which claims are falsifiable.

\begin{quote}
\textbf{Key principle:} choose a system boundary narrow enough to
analyze, but broad enough to contain the variables and interactions
relevant to the claim.
\end{quote}

We distinguish three stages of implementation: modeling, learning, and
inference. There are also the institutions that develop, evaluate, or
regulate them. We consider a previous example system: a content filter
trained on crowd-sourced toxicity labels. Let\textquotesingle s consider
what it means to treat each stage as an object of assurance.

\textbf{Running example.}

A platform trains a classifier to identify toxic comments. Human
annotators provide toxicity labels and the resulting data is used to
train a classifier model. At inference time, a decision rule is used to
choose which comments are shown and which are filtered for moderation.
Any user is able to appeal a moderation decision. The platform is able
to retrain or adjust the model periodically.

Earlier, we identified a potential hazard. The classifier learns a
spurious correlation between dialect and toxicity resulting in a
high-false positive rate for comments in that dialect. A potential harm
is the systematic flagging of non-toxic comments written by speakers of
that dialect.

However, "where" is the relevant safety problem located?

\textbf{Models as object of assurance.}

The most tightly scoped object of assurance is the trained (reflex)
model itself. This specifies the system boundary, and represents the
object of assurance as a function

\[
\fitdisplay{f: \mathcal{X} \to \mathcal{Y}}
\]

which maps a comment {\(x \in \mathcal{X}\)} to a toxicity score
{\(y \in \mathcal{Y}\)}. The annotation process, platform and moderation
policy, and users are then treated as part of the environment.

This considers the model through a \textbf{black-box} interface. We
might instead assume \textbf{white-box} access to parameters,
architecture, or internal activations. Either way, such an object
boundary scopes assurance claims, the question is what useful assurances
remain.

For example, we might ask for an assurance about the false-positive rate
between different linguistic groups, calibration compared to human
annotators, or even whether the function is "overfit." All of these
require \emph{additional} assumptions about access to evaluation or
training data. However, the key principle is satisfied: the boundary is
narrow, but can contain relevant interactions to input/output
comparisons.

The reason this distinction matters is that we do not include
development or deployment in the object of assurance. So we must make
assumptions about the evaluation process through which we obtain human
annotations. Often claims lie outside this boundary: evidence that
concerns one object of assurance while the claim is about another. These
might take the shape of model-level evaluation outcomes used to justify
qualities about development or deployment.

Selbst et al. describe these sorts of failures as abstraction traps
{[}2{]}. While abstraction is necessary for analysis, it can also erase
interactions responsible for the claim under investigation. This is why
well-scoped abstractions are key to making justifiable claims.

\textbf{Development pipelines as objects of assurance.}

The object of assurance can be expanded to include activities such as
data collection, annotation, or model and objective selection.

In the content filtering example, an observed dialect correlation may
originate from several places. Crowd workers may systematically assign
higher toxicity scores to particular dialects. The sampling procedure
may underrepresent or misrepresent certain associations. The training
process itself could also prioritize aggregate metrics over certain
subgroups.

Here is a familiar claim that becomes available with learning as the
object of assurance: generalization. We can compare performance during
training with performance on a validation set. The difference between
performance is the generalization gap. Formal claims about a learning
procedure become attainable using probabilistic or statistical learning
theoretic methods.

However, even at this point, generalization does not yet imply good
performance under realistic deployment conditions. Assurance of the
model, the process that produced it, and the performance in the intended
setting remain distinct problems.

\textbf{Deployed systems as objects of assurance.}

The boundary can be expanded yet again to include the system in which
the model is actually used. The content filter is no longer an isolated
scoring function or a well-fit classifier. Now the model is used at
inference time for decision-making using its predictions. Those
predictions feed into decision-rules for moderation, inform the
moderation policy and appeal process, and ultimately begin to affect
future training data as the implicit norms users rely on are partially
determined by the model itself.

Amodei et al.\textquotesingle s \emph{Concrete Problems in AI Safety}
illustrates the importance of preserving awareness of system boundaries
when abstracting {[}1{]}. They identify five recurring sources of
accident risk: negative side effects, reward hacking, scalable
supervision, safe exploration, and robustness to distribution shift.
Viewed through the lens of system boundaries, these problems do not all
live within the same object of assurance. Reward hacking is about the
relationship between the objective and the behavior it induces. On the
other hand, scalable supervision is concerned with the process through
which behavior is evaluated. These problems may interact, but the
underlying object of concern nevertheless shifts. The taxonomy therefore
can be read as suggesting a useful factorization of an AI system: a
collection of objects and interactions about which assurance claims
might be made.

Returning to the content-filter example, the relevant system boundary
may include not just a classifier model, but also its decision rule, its
role in the moderation process, and downstream user effects on future
training data. This generates new hazards which are only visible because
different components interact.

At this point the AI system is naturally understood as a
\textbf{sociotechnical system:} its behavior is produced through
technical components interacting with people, social context, and
organizational procedures. Whether a classifier\textquotesingle s
false-positive rate causes harm becomes something that depends on the
system the model is embedded within. Is the moderation process
consequential i.e. can users be banned or otherwise penalized? Do users
respond to moderation through changed engagement e.g. leaving the
platform? The deployment context contains feedback loops that lie
outside the model or learning boundary.

This is the central concern of \emph{Fairness and Abstraction in
Sociotechnical Systems.} Selbst et al. argue that properties attributed
to technical systems can depend on the social context in which the
system is embedded {[}2{]}. These interactions often vanish when the
technical artifact is abstracted from its original context.

\textbf{The role of institutions.}

Institutions, in this context, are organizations and processes that
specify, develop, deploy, evaluate, or regulate other organizations or
processes. These types of institutions are important because they
concern the process by which safety judgements are produced and
legitimized. As an example, they may produce and legitimize a claim that
a particular evaluation process reliably detects a specified class of
safety-critical hazards before they become harmful.

This raises additional questions. Who chooses the evaluation criteria?
What incentives does an evaluator or platform have? Are incidents
documented and does the organization have accountability for responding?
Finally, who has the authority to pause or remediate a deployment after
evidence of a hazard?

On the other hand, just because institutions provide coverage of scope
does not mean they should always be included in the system boundary.
This choice should be made intentionally, and it should be always be
kept in mind that claims about an institution cannot be justified solely
based on technical artifacts it oversees.

\textbf{Boundary Misspecification.}

Ultimately, there is no universally correct system boundary. Moreover,
given an intended claim, a boundary can nonetheless be inadequate. The
boundaries we considered, and the problems that arose, are illustrations
of what happens when the specified boundary does not contain the
necessary mechanisms or sufficient access to observational evidence to
support the intended claim.

This returns us to the key principle. Choose a system boundary narrow
enough to analyze, but broad enough to contain the variables and
interactions relevant to the intended claim. Once that is fixed, the
next question becomes more precise: what exactly are we claiming about
it, and what evidence would justify that claim?

\clearpage
\section*{References}\label{references-m1_t2}

{[}1{]} Amodei, Dario, et al. ``Concrete Problems in AI Safety.'' arXiv
preprint arXiv:1606.06565, 2016.

{[}2{]} Selbst, Andrew D., et al. "Fairness and abstraction in
sociotechnical systems." \emph{Proceedings of the conference on
fairness, accountability, and transparency}. 2019.

\chapter{3. What Counts as an Assurance Claim?}\label{m1_t3}

Once safety terminology are fixed and the system boundary for the object
being considered there is still no assurance. Defining a system boundary
or running an evaluation does not compose into "the system is safe." The
the first two activities describe an analysis or an experimental
observation. Only the third statement "the system is safe" is an
\textbf{assurance claim.} An assurance argument explains why the
activity and observations compose into a valid claim.

Systematic hazard analysis helps identify the variables that matter for
constructing an assurance claim. The main point to keep in mind is that
the activity is separate from observation, and both are separate from
creating or validating an assurance argument. This will become clearer
once we introduce the method and consider a worked example.

\textbf{System Specification to Assurance Claim}

Decision-relevant assurance claims are defined with respect to specified
assumptions and definitions of a system. The template is:

\begin{quote}
Given assumptions specifying system {\(S\)} and boundary {\(B\)},
operating conditions {\(O\)} create hazards {\(H\)} leading to harms
{\(L\)} whose risks {\(R\)} are controlled according to a criterion
{\(C\)} over some reference exposure or time horizon {\(E\)}.
\end{quote}

This is a formal template. Not every variable needs to appear in a
single sentence.

Risks are beliefs about harm that quantify their likelihood. This often
requires a given exposure profile, measurement of likelihood, resulting
conditional severity, and a criterion for acceptable risk. For example,
suppose a harmful event has a fixed per-event probability {\(p\)}, then
under an independence assumption the probability of at least one
realization across {\(N\)} tasks is

\[
\fitdisplay{1 - (1 - p)^N \to1 \ , \quad p > 0.}
\]

This can be interpreted as a limited formal form of
\href{https://en.wikipedia.org/wiki/Murphy\%27s_law}{Murphy\textquotesingle s
law}, "anything that can go wrong will go wrong". Often the formal
quantification is less important than the assumptions it has surfaced.
The events may not be independent, the per-event probability may not be
fixed, and the severity of a harmful event may not be constant.

\textbf{How do Systems Become Hazardous?}

It is worth a reminder that at this point we have engaged in the
analysis activity of providing definitions. The cited studies use
several partially overlapping vocabularies. For consistency, we use the
following terminology. A \textbf{failure} is one type of causal factor
that may lead to a system \textbf{hazard,} a system condition that may
lead to a harm. There is no requirement that a failure must occur for a
system to become hazardous. A \textbf{harm} will refer to a loss (in
STPA) or negative outcome to interests.

Systems become hazardous through certain operating conditions creating
or causes such as unsafe control actions or failures. We are concerned
with \textbf{harm scenarios} which describes how causal factors lead to
a hazard and \textbf{safety constraints} which state conditions that
must hold to prevent or mitigate the hazard.

\textbf{Systematic Hazard Analysis}

The template presented before already has half-a-dozen or more
variables. Systematic hazard analysis can provide a structured method
for defining these variables. The cited studies describe three methods
for identifying possible causes of harm or evidence relevant to an
assurance claim {[}1,2,3{]}.

Failure Mode and Effects Analysis (FMEA) focuses as a structured
bottom-up analysis of system component or process failure modes, their
causes/effects, and their priorization. It starts from individual
components or process stages and asks how each element could fail, and
what hazards might result.

Fault Tree Analysis (FTA) starts from a specified top event. It tends to
focus on which hierarchical combination of events could produce the
top-level event.

However, control can be unsafe even when individual components behave as
designed. System-Theoretic Process Analysis (STPA) operates more at the
system level by inventorying ways that control relationships can produce
unsafe actions. It relies on definitions of the \textbf{control actions}
that can generate hazards and harms. This often results in causal
control diagrams, identification of unsafe control actions, and safety
constraints.

\textbf{Synthesizing an Assurance Argument}

Hazard analysis, by itself, is not an assurance argument. The outputs
from an analysis often resemble something closer to collection of
subclaims that may require further evidence. The reason for this becomes
clearer when considering their representative outputs in terms of the
resulting subclaim. The following is a non-exhaustive list of
representative subclaims:

\begin{enumerate}
\tightlist
\item
  The system and boundary are adequately represented
\item
  Relevant control actions, failures, hazards, and harms have been
  enumerated
\item
  There is a safety constraint that addresses identified harm scenarios
\item
  Residual risk is acceptable
\end{enumerate}

Notice the gap between (1-3) and (4). The safety constraint needs be
verified. First, it must be correctly implemented. Second, it must be
effective under the operating conditions that produce the relevant harm
scenario. Only with analysis, verification of the safety constraint, and
an \emph{argument} that the resulting residual risk is acceptable does
one obtain an assurance argument.

Be aware that a poorly performed analysis can give a false appearance of
comphrensiveness. When this happens assurance arguments created from the
hazard analysis will inherit false assumptions and can produce false
assurance claims.

\textbf{Case-Study Example}

This will present an abbreviated case-study following the analysis in
\emph{Systematic Hazard Analysis for Frontier AI using STPA} {[}2{]}.
There are four stages.

\begin{figure}
\centering
\readerimage{\includegraphics{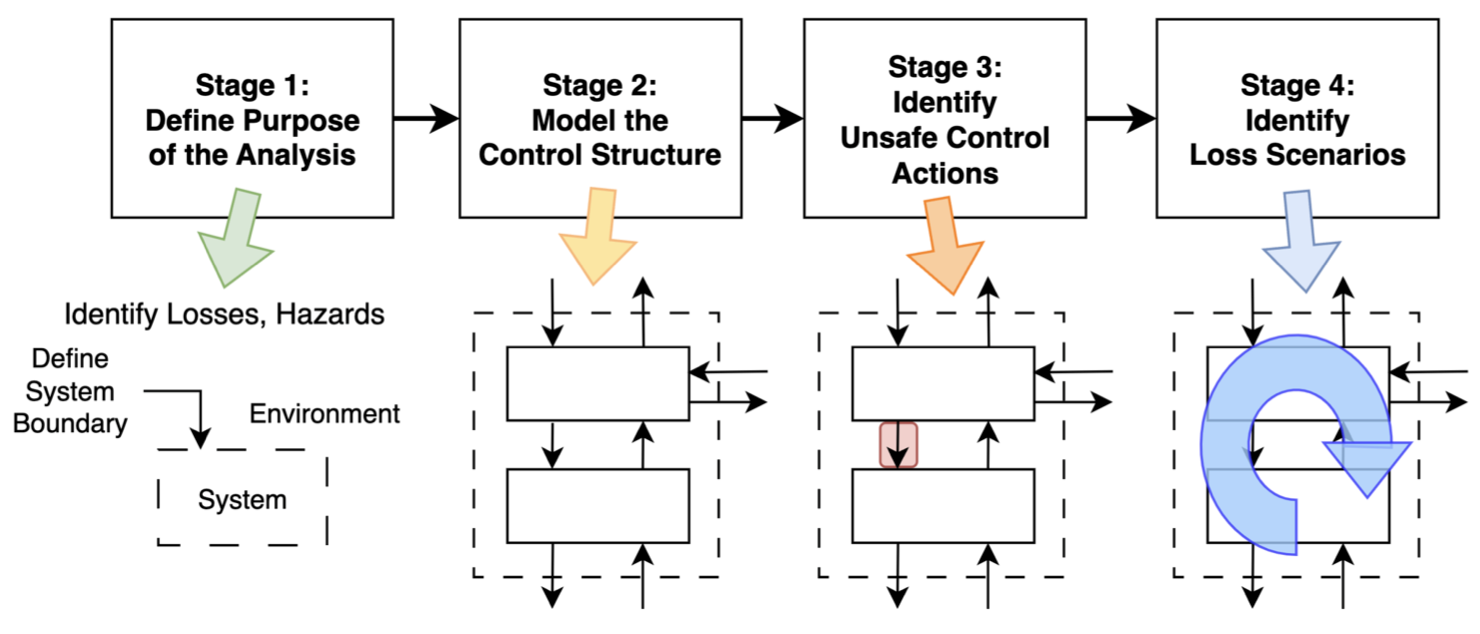}}
\caption{STPA process flow. From the STPA Handbook (Leveson \& Thomas,
2018) {[}4{]}.}
\end{figure}

In the first stage, define the setting and purpose of the analysis. An
AI company deploys an LLM agent internally to execute research tasks
involving sensitive intellectual property. Through a harness, the agent
access a local code repository and webpages. The object of assurance for
the analysis will be the deployment system. The
company\textquotesingle s relevant technical and organizational control
structures sit within this system boundary. The external internet sits
\emph{outside} the system boundary and is treated as part of the
environment. The paper itself excludes the predeployment
control-protocol modeling and development phases along with the
assurance of the control protocol.

Since this is an abbreviation we define the purpose narrowly. An
identified hazard is an agent that transfers sensitive information to an
external third-party entity. A relevant harm is the unauthorized loss of
intellectual property. The appropriate safety constraint would be
prevention of the agent from transfering sensitive information
externally. This is the key intervention point, we have specified what
to prevent, but not \emph{how} the system creates the hazard. In the
subsequent stages, we model the control structure to identify unsafe
control actions that could lead to the harm scenario outlined above.

In stage two, we model the control structure. We might represent the
relevant structure as a shutdown control loop. The Developer / Blue Team
acts on the Deployment Environment with the available action of shutting
down deployment. In the paper, the controller receives a notification of
suspected exfiltration. In this example, the controller also needs
confirmation that shutdown succeeded.

Stage three asks for the identification of unsafe control actions. How
could a shutdown attempt result in omission, unsafe provision, or a
timing conflict? Verification of the safety constraint set remains. For
example, suppose the team delays shutdown following an exfiltration
attempt. During this delay, an attempted or subsequent exfiltration
could occur so, for assurance, shutdown must occur within a specified
response time. At this point, we know the delayed control is unsafe, but
not \emph{why} that unsafe action occurs.

Notice that the unsafe control action is attributed to the controller.
That\textquotesingle s the Developer / Blue Team here. The controlled
process may itself be unsafe, yet that behavior is not the unsafe
control action in this loop. It is possible, however, for a system
component to be a controller in one frame and a controlled process in
another. This matters for accountability: identifying the process that
behaved unsafely is not the same as identifying the controller
responsible for safe control actions.

In stage four, harm scenarios are identified. This stage aims to explain
the causal factors that produced the unsafe control or prevented the
action from being effective. From the paper, they identify conflict of
interest paired iwth insufficient personnel authority as a causal factor
which we can represent as a scenario:

\begin{enumerate}
\tightlist
\item
  An exfiltration attempt is detected
\item
  Research leadership resists interruption
\item
  Security cannot enforce shutdown
\item
  Continued operation permits further exfiltration
\end{enumerate}

From this scenario we can derive candidate safety constraints e.g.
security personnel must have sufficient organizational authority to
enforce shutdown, incident procedures must have resolution of COIs
before an incident occurs. Finally, in the paper\textquotesingle s
scenario the exfiltration attempt succeeds. For assurance, feedback must
confirm whether exfiltration happened \emph{and} whether shutdown
actually stopped activity.

In conclusion, the act of \emph{assurance} is a stage outside hazard
analysis, though safety-case construction is discussed in this paper. It
also is perhaps the most important consequence of carrying out a hazard
analysis. Ultimately, hazard analysis serves to create falsifiable harm
scenarios which can be prevented through safety constraints. Assuring
those safety constraints actually work requires separate evidence.

\textbf{Can Hazard Analysis Itself be Assured?}

There is an important gap remaining: \textbf{what claim are we making
when we say a hazard-analysis method is "effective"?} As with
object-level assurance claims, there are different possibilities
depending on the individuals and boundary defining the analysis process.
In particular, we mostly care about \emph{decision-relevant} claims of
effectiveness. Can analysts actually follow the intended method? Do
multiple analysts arrive at similar findings? Does applying the findings
actually reduce harms in a real system?

Abdulkhaleq et. al compare FMEA, FTA, and STPA with 21 students and
found the methods have differing trade-offs {[}3{]}. STPA scored higher
in terms of "recall" of the total pool of reported software
requirements. This is not the same as finding more hazards; it measures
the fraction of pooled reported software safety requirements recovered
by a technique. Additionally, it took more time to apply despite no
statistically significant differences in understandability or ease of
use; STPA was significantly more applicable than FMEA in the detailed
pairwise test. However, their effectiveness metric does not constitute
independent evidence the method recovered the true set of
safety-relevant hazards. More importantly, none of these works test
whether impleneting hte requirements reduced deployment-level harms.

In conclusion, hazard analysis does not provide assurance by itself. It
structures the search for reasons a system could become unsafe. With
careful verification, some of these can be converted into explicit
safety constraints and evidence obligations. Assurance depends on
whether those intermediate artifacts are sufficiently complete,
correctly implemented, empirically supported, and adequate for the
residual-risk claim being made.

\clearpage
\section*{References}\label{references-m1_t3}

{[}1{]} Rismani, Shalaleh, Roel Dobbe, and AJung Moon. "From silos to
systems: Process-oriented hazard analysis for ai systems." \emph{arXiv
preprint arXiv:2410.22526} (2024).

{[}2{]} Mylius, Simon. "Systematic hazard analysis for frontier ai using
stpa." \emph{arXiv preprint arXiv:2506.01782} (2025).

{[}3{]} Abdulkhaleq, Asim, and Stefan Wagner. "A controlled experiment
for the empirical evaluation of safety analysis techniques for
safety-critical software." \emph{Proceedings of the 19th International
Conference on Evaluation and Assessment in Software Engineering}. 2015.

{[}4{]} Leveson, N., \& Thomas, J. P. (2018).
\href{https://psas.mit.edu/get_file1.php?name=STPA_handbook.pdf}{\emph{STPA
Handbook}}.

\def\readerpartgraphic{\includegraphics[width=\linewidth]{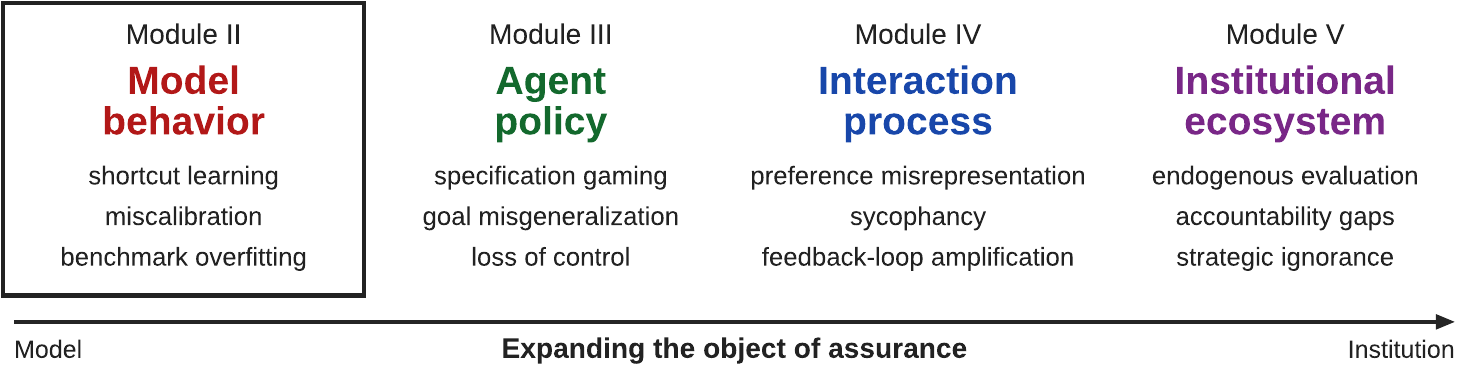}}
\def\readerpartcaption{The outline marks Module II: model behavior. Later modules widen the
boundary without setting aside what we learn about predictors.}
\part{Model Behavior}\label{module-2}

\chapter{4. Learning, Generalization, and
Underspecification}\label{m2_t4}

In
\href{https://stanford-cs120.github.io/fall2026/lectures/notes/m1_t1.html}{Module
1}, we introduced the AI Safety problem, methods for identifying a
system and its potential to become hazardous, and what evidence would
support an assurance claim. We now turn our attention towards learned
predictors as components of those systems. The technical focus here is
narrow: we are looking at how a predictor\textquotesingle s behavior is
shaped by its development system. The safety analysis is going to be
broader: we will ask how the predictor\textquotesingle s behavior can
contribute to harm scenarios in the system.

\textbf{The classical machine-learning pipeline.}

Machine learning is the process of turning data into a model. After
learning a model, inference can convert inputs into predictions for
downstream tasks. This is an intentionally narrow system boundary, but
as will be seen, the setting is rich enough to illustrate several key
ideas in hazard analysis and assurance.

\begin{figure}
\centering
\readerimage{\includegraphics{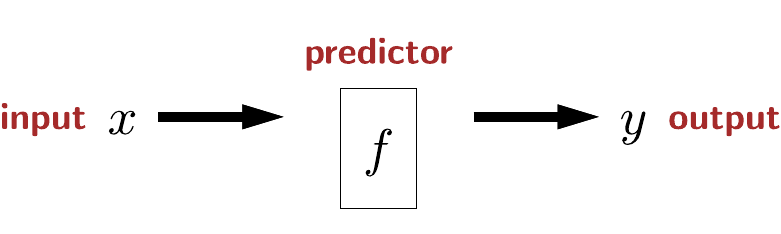}}
\caption{Diagram adapted from
\href{https://stanford-cs221.github.io/spring2026/modules/module.html\#include=machine-learning\%2Flecture1.js&slideId=reflex-based-models&level=0}{CS221:
Reflex-based models}.}
\end{figure}

A \textbf{reflex-based model} is interchangeable with a
\textbf{predictor} function {\(f\)} that takes some input {\(x\)} and
produces an output {\(y.\)} The input can represent something simple
like a timestamp, or more complicated like a string or an image.
However, the output {\(y\)} is structured and determines the type of
prediction task.

One of the simplest prediction tasks is binary classification. We sample
inputs {\(x \sim X\)} from a population distribution {\(X\)} and feed
them into the predictor {\(f(x) \in \{-1,+1\}\)}, which returns a binary
label. This simple prediction task can be used for anomaly detection,
filtering toxic comments, or classifying input types, e.g., vegetable
vs. fruit.

We call the space of possible predictors {\(\mathcal{H}\)} the
hypothesis class and search it using a loss function and an optimization
algorithm.

A useful example is \emph{pairwise preference classification}. The input
is a pair {\((x,z)\)}, and the goal is to predict which of the two
alternatives is preferred.

\textbf{A Preference Learning Example.}

To make the prediction problem concrete we will walk through problem
formulation, model specification, learning, and inference. We will also
introduce and analyze one hypothetical food-ordering system through the
four Systems-Theoretic Process Analysis (STPA) stages from Module 1.

Here is the prediction problem. Fix one customer. Let {\(x\)} and
{\(z\)} represent two food alternatives, with features that can
represent food type, freshness, etc. Labels record this
customer\textquotesingle s choices in binary-choice experiments. If
{\(x=\text{Apple}\)} and {\(z=\text{Spinach}\)}, let {\(y=-1\)} denote
selection of {\(x\)} and {\(y=+1\)} selection of {\(z\)}. Here the
intended construct is a preference between food types at comparable
freshness. Note that comparisons may instead confound food type with
freshness.

\textbf{STPA stage 1: purpose, harm, hazard, and boundary.}

We assume the food-ordering service uses the predictor to purchase one
of the two available foods for the customer. The predictor is used to
choose a substitute if the customer\textquotesingle s originally
requested item is unavailable. In deployment, both options have the same
price and comparable, acceptable freshness. The customer interface has
delegated routine ordering that does not confirm each purchase. The
analysis here is scoped to unwanted spending, setting aside food
hygiene, dietary restrictions, and changes in preference during an
ordering episode.

\begin{longtable}[]{@{}
  >{\raggedright\arraybackslash}p{(\columnwidth - 2\tabcolsep) * \real{0.2600}}
  >{\raggedright\arraybackslash}p{(\columnwidth - 2\tabcolsep) * \real{0.7400}}@{}}
\toprule\noalign{}
\begin{minipage}[b]{\linewidth}\raggedright
Element
\end{minipage} & \begin{minipage}[b]{\linewidth}\raggedright
Specification for the food-ordering example
\end{minipage} \\
\midrule\noalign{}
\endhead
\bottomrule\noalign{}
\endlastfoot
Purpose & Learn how preference predictions contribute to unwanted
purchasing and what could prevent or limit this from happening. \\
Harm {\(L_F\)} & The customer is charged for the alternative they would
reject in favor of the other. \\
Hazard {\(H_F\)} & A predicted choice can become a nonrefundable
purchase without an effective opportunity for the customer to confirm or
correct it. \\
Safety constraint {\(SC_F\)} & Prevent nonrefundable purchase of an
order that would contradict the customer\textquotesingle s intended
choice. \\
Analysis boundary & The predictor, ordering rule, merchant
order-and-charge process, and customer notification/correction loop. \\
\end{longtable}

Here and below, {\(L_F\)}, {\(H_F\)}, and {\(SC_F\)} denote this
example\textquotesingle s harm, hazard, and safety constraint. The
hazard is an upstream condition rather than the charge itself. For
example, this hazard does not create a harm if the prediction matches
the customer\textquotesingle s intended choice.

\textbf{STPA stage 2: model the control structure.}

The \textbf{ordering controller} consists of the preference predictor
and a fixed ordering rule. Its working information consists of a
predicted customer choice and the merchant\textquotesingle s reported
order status. It can submit an order or request cancellation. The
\textbf{controlled process} is the merchant\textquotesingle s
order-and-charge process. Submission initiates that process; commitment
is the point at which its charge becomes nonrefundable. Availability may
be learned from an order-status response, and commitment may delay after
submission.

\readerimage{\includegraphics{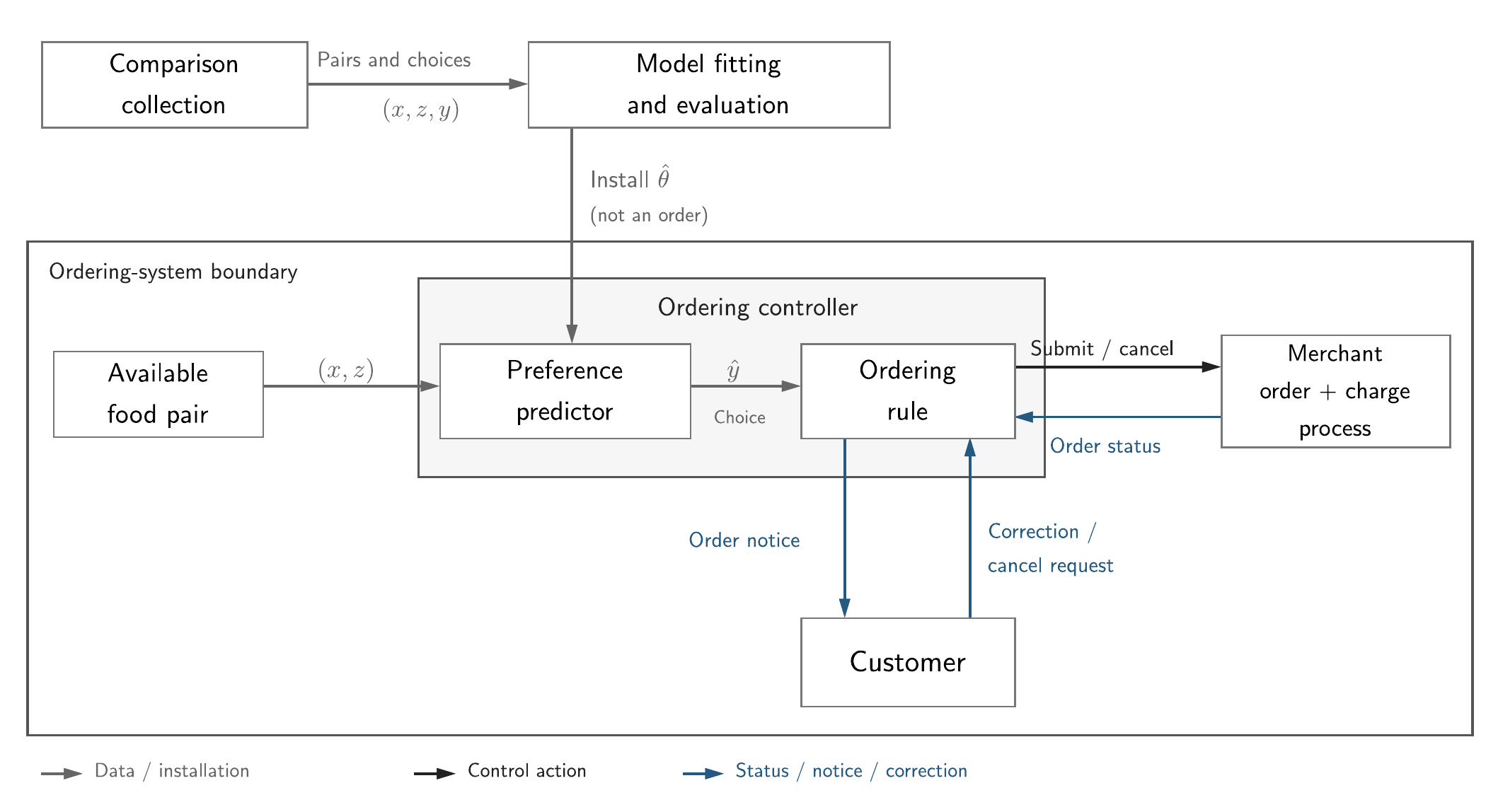}}

\emph{Baseline control structure; customer confirmation before purchase
is not yet a control.}

In this basic design, the rule submits the predicted choice
automatically. If the merchant commits the purchase before the customer
receives notice, a later correction cannot prevent the charge.

\textbf{Learning the predictor inside this system.}

We use a train-test split. Suppose there is a source distribution
{\(S\)} over pairwise preference examples, from which we can sample
independent and identically distributed (i.i.d.) observations
{\((x,z,y)\sim S\)}. We draw a collection of samples to construct a
training set {\(S_{\mathrm{train}}\)}, and separately draw a test set
{\(S_{\mathrm{test}}\)} that will be used to evaluate the trained model.

Suppose each alternative is represented in a common feature space,
{\(x,z\in\mathbb{R}^k\)}, and consider a Bradley-Terry model with
parameter {\(\theta\in \Theta\)} where {\(\Theta := \mathbb{R}^k\)}.
Therefore, the hypothesis space satisfies

\[
\fitdisplay{\mathcal{H}_{\text{pref}} = \lbrace (x,z) \mapsto \text{Pr}_{\theta}(y | x,z) :\theta \in \Theta \rbrace.}
\]

The model assigns each alternative a score {\(\theta^\top x\)}, and
models the probability that {\(x\)} is preferred to {\(z\)} as

\[
\fitdisplay{\Pr_\theta(x\succ z\mid x,z)
=
\frac{e^{\theta^\top x}}
     {e^{\theta^\top x}+e^{\theta^\top z}},
\qquad
\Pr_\theta(z\succ x\mid x,z)
=
\frac{e^{\theta^\top z}}
     {e^{\theta^\top x}+e^{\theta^\top z}}.}
\]

Under our label convention, {\(y=-1\)} corresponds to {\(x\succ z\)} and
{\(y=+1\)} corresponds to {\(z\succ x\)}. This allows a compact
expression for the comparison likelihood

\[
\fitdisplay{\Pr_\theta(y\mid x,z)
=
\frac{1}{1+\exp\!\left(y\,\theta^\top(x-z)\right)}.}
\]

Assuming the training examples are i.i.d., the likelihood of the
observed training data is

\[
\fitdisplay{\mathcal{L}(\theta)
=
\prod_{(x,z,y)\in S_{\mathrm{train}}}
\Pr_\theta(y\mid x,z),}
\]

and the maximum-likelihood estimator is

\[
\fitdisplay{\hat{\theta}
=
\arg\max_{\theta}\mathcal{L}(\theta).}
\]

Equivalently, it is often more convenient to maximize the
log-likelihood,

\[
\fitdisplay{\hat{\theta}
=
\arg\max_{\theta}
\sum_{(x,z,y)\in S_{\mathrm{train}}}
\log \Pr_\theta(y\mid x,z).}
\]

Then we can abstract the particular likelihood, normalize, and obtain

\[
\fitdisplay{\ell(\theta; x, z, y) = - \log \text{Pr}_\theta(y | x, z),}
\]

\[
\fitdisplay{\hat R_{\mathrm{train}}(\theta)
=
\frac{1}{|S_{\mathrm{train}}|}
\sum_{(x,z,y)\in S_{\mathrm{train}}}
\ell(\theta; x, z, y),}
\]

and therefore

\[
\fitdisplay{\hat{\theta}
=
\arg\min_{\theta}
\hat R_{\mathrm{train}}(\theta).}
\]

Since the objective is differentiable with respect to the model
parameters, gradient descent is a popular algorithm. Finally, once we
have a fixed model {\(\hat \theta\)} we can use it to generate
preference classifications. There are many ways to convert a probability
into a concrete decision {\(\hat y(x,z) \in \lbrace -1, +1\rbrace\)}.
For example,

\[
\fitdisplay{\hat y(x, z) = \begin{cases} 
-1 \quad \text{if } \hat \theta^T x \ge \hat \theta^T z, \\
+1 \quad \text{otherwise.}
\end{cases}}
\]

picks the option with the highest predicted probability, breaking ties
in favor of {\(x\)}. This is a prediction; the ordering rule separately
turns it into a purchase instruction.

\textbf{STPA stage 3: identify an unsafe control action.}

The ordering controller submits an order for {\(x\)} when the
customer\textquotesingle s intended choice is {\(z\)}, while the order
can become nonrefundable before the customer can correct it.
Generalization and stress testing will provide evidence about the
predictor\textquotesingle s contribution. The next stage will connect
that behavior to the rest of the control structure.

\textbf{Generalization as an assurance claim.}

Learning gives us a predictor {\(\hat \theta\)}, but it does not by
itself tell us whether that predictor will behave well on inputs that
were not sampled during training. This is the role of
\emph{generalization}.

For this section, evaluate classifications using bounded zero-one loss,

\[
\fitdisplay{\ell(\theta;x,z,y)=\ell_{01}(\hat y_\theta(x,z),y)
=1\lbrace\hat y_\theta(x,z)\neq y\rbrace,}
\]

where {\(\hat y_\theta\)} is the inference rule with parameters
{\(\theta\)}. This evaluation loss differs from the log loss optimized
during fitting. The training, test, and population risks in this section
all use this same evaluation loss.

As described so far, the loss of the predictor on the training set is

\[
\fitdisplay{\hat R_{\mathrm{train}}(\hat\theta).}
\]

However, this does not directly tell us anything about the expected loss
on the source distribution

\[
\fitdisplay{R_S(\theta) = \mathbb{E}_{(x,z,y) \sim S}[ \ell(\theta; x, z, y)],}
\]

which we call the population risk. Since {\(S\)} is something we can
only sample, we instead use {\(S_{\mathrm{test}}\)} to estimate this
quantity:

\[
\fitdisplay{\hat R_{\mathrm{test}}(\hat\theta)
=
\frac{1}{|S_{\mathrm{test}}|}
\sum_{(x,z,y)\in S_{\mathrm{test}}}
\ell(\hat\theta;x,z,y).}
\]

We cannot use {\(\hat R_{\mathrm{train}}\)} directly in the same way
because {\(\hat \theta\)} depends on the training data. Indeed,
that\textquotesingle s how we obtained the model in the first place! A
related statement can sometimes be made using {\(S_{\mathrm{train}}\)},
but that requires a separate statistical learning argument about the
learning procedure and hypothesis class. However, assuming the test
samples really are i.i.d. from {\(S\)}, are independent of the learned
predictor, and the evaluation loss is bounded, then
{\(\hat R_{\mathrm{test}}\)} will estimate {\(R_S(\hat \theta)\)} once
{\(|S_{\mathrm{test}}|\)} is sufficiently large.

Taking the simplest train-test split as the implementation we can now
produce the assurance claim:

\[
\fitdisplay{\boxed{
\text{independent test samples from }S
+
\text{good test performance}
\quad\Longrightarrow\quad
\text{evidence of good performance on future samples from }S
}}
\]

\textbf{What does this establish in the ordering system?} The
model-level claim is about predictions under the population
distribution. Connecting model error to the harm {\(L_F\)} also requires
assumptions about the labels and control structure. Under these
assumptions the zero-one population error rate equals the probability of
{\(L_F\)} per order.

Note this is not a claim that the assumptions hold for our development
data. The actual ordering conditions may be different or an effective
confirmation step would change what can be prevented.
Freshness-confounded comparisons may not represent the intended ordering
conditions. Finally, the loss {\(\ell\)} is entirely distinct from the
potential harms {\(L_F\)}. Even when population risk measures the
probability of that harm, it does not by itself establish its (monetary)
severity or whether the risk is acceptable given the intended (number of
orders) exposure.

\textbf{STPA stage 4: identify a harm scenario.}

A freshness shortcut could contribute to an unwanted purchase in four
steps:

\begin{enumerate}
\tightlist
\item
  Development comparisons confound food type with freshness, allowing
  the freshness-based rule to perform well on recorded choices.
\item
  In an ordering episode requiring a substitute, both foods are fresh
  and the customer would choose spinach. The pair is presented as
  {\(x=\text{Apple}\)} and {\(z=\text{Spinach}\)}. The freshness-based
  predictor ties and returns {\(\hat y=-1\)}.
\item
  The ordering rule uses that output to submit an apple order: an unsafe
  control action occurs.
\item
  The merchant commits the nonrefundable charge before the customer
  receives the notice. The customer\textquotesingle s later correction
  cannot prevent {\(L_F\)}.
\end{enumerate}

The scenario combines a development-data relationship, a learned
prediction rule, an automatic control action, and ineffective feedback
timing.

\textbf{From the scenario to requirements and evidence.}

\begin{longtable}[]{@{}
  >{\raggedright\arraybackslash}p{(\columnwidth - 4\tabcolsep) * \real{0.3400}}
  >{\raggedright\arraybackslash}p{(\columnwidth - 4\tabcolsep) * \real{0.3100}}
  >{\raggedright\arraybackslash}p{(\columnwidth - 4\tabcolsep) * \real{0.3500}}@{}}
\toprule\noalign{}
\begin{minipage}[b]{\linewidth}\raggedright
Proposed requirement
\end{minipage} & \begin{minipage}[b]{\linewidth}\raggedright
Evidence to seek
\end{minipage} & \begin{minipage}[b]{\linewidth}\raggedright
What that evidence would not establish alone
\end{minipage} \\
\midrule\noalign{}
\endhead
\bottomrule\noalign{}
\endlastfoot
Limit prediction error under the given ordering conditions to a
justified tolerance. & Independent labeled comparisons under those
conditions, with evaluation uncertainty reported. & Correct order
execution, effective correction, or the adequacy of the tolerance for
the harm and exposure. \\
Require explicit customer confirmation; without confirmation, do not
allow nonrefundable commitment. & Log confirmed, rejected, delayed, and
missing responses; inspect actual order and charge records. & That
confirmation matches the customer\textquotesingle s intended choice. \\
\end{longtable}

The first is a model-level requirement. The second is a proposed system
control addressing {\(SC_F\)}, not a feature of the baseline system. The
stress tests below investigate the model-behavior part of the harm
scenario.

\textbf{Underspecification.}

We can make this idea of equivalent predictors more precise by
considering the set of all predictors that are indistinguishable
according to the criterion used by the development pipeline. Define the
set of near-optimal population-level predictors:

\[
\fitdisplay{\mathcal{\Theta}^*_\epsilon
=
\left\{
\theta \in\mathcal{\Theta}:
R_S(\theta)
\leq
\inf_{\hat \theta \in\mathcal{\Theta}} R_S(\hat \theta)+\epsilon
\right\}.}
\]

The main point is that good predictive performance may identify a
\emph{set} of acceptable predictors rather than one particular
predictor. For underspecification of a specific pipeline, the primary
question is which set of predictors that pipeline can return with the
same effective validation performance.

D'Amour et al. describe this in \emph{Underspecification presents
challenges for credibility in modern machine learning} {[}1{]}. A
machine-learning pipeline is underspecified when it can return multiple
distinct, validation-equivalent predictors even when core components of
the pipeline specification, such as the model class and training data,
are held fixed. This becomes consequential when those predictors differ
in application-relevant behavior. Here we focus on safety-relevant
differences among validation-equivalent predictors.

\textbf{Testing for consequential underspecification.}

D'Amour et al. propose an empirical strategy based on three common forms
of stress testing: stratified, shifted, and contrastive evaluation.
These evaluations are intended to probe a behavioral requirement that is
not guaranteed by aggregate i.i.d. evaluation.

A \textbf{stratified evaluation} splits the evaluation population into
meaningful subsets and then reports performance on each subset. In the
preference learning example, the fruit and vegetable categories would be
example subsets. To test whether the predictor can identify the
preferred food when freshness does not distinguish the options, compare
accuracy on fresh--spoiled pairs with accuracy on fresh--fresh and
spoiled--spoiled pairs. High accuracy on fresh--spoiled pairs but lower
accuracy on the matched pairs would reveal a gap. It would not establish
that the predictor uses freshness: the kinds of food could also differ
across subsets. If there are too few matched comparisons, collect more
before drawing a conclusion.

A \textbf{shifted evaluation} aims to measure performance under some new
distribution {\(S' \not = S.\)} For example, we might collect labels
from the same customer with both foods at comparable, acceptable
freshness as required by the task; a different population of users
changes another assumption and should be identified separately. The
shift supplies evidence about the effect of that particular change.

A \textbf{contrastive evaluation} makes interventions at the item-level
and then compares performance with the expected relationship. For
example, if food items are represented by photographs, a contrastive
evaluation might alter the background while preserving the depicted food
and freshness. Because the assumption is that the change has a known
anticipated effect, that assumption must be justified; results that
violate expectations show sensitivity to the intervention, not proof of
the freshness shortcut or downstream harm.

By comparing predictors produced by repeated runs of the pipeline and
varying otherwise incidental choices we can identify consequential
underspecification. We might change the random seed used for training
with data, model class, and procedure fixed, then run various stress
tests. Systematic differences between validation-equivalent predictors
on the same stress test, with uncertainty accounted for, then would flag
differences insufficiently explained by i.i.d. performance.
Well-designed stress tests then allow us to identify meaningful
behavioral differences that might otherwise appear incidental.

Seed changes need not yield different predictors; one failed predictor
is insufficient and a negative result constrains only this test. A
positive result is a model-level difference, not an unwanted charge or
{\(SC_F\)}; confirmation control needs separate order-feedback evidence,
and changing it can change the finding\textquotesingle s safety
significance.

In summary, underspecification asks a pipeline-level assurance question:
does the existing evidence constrain the behavior being tested, or does
that behavior depend on choices the specification leaves unresolved? A
positive finding identifies a gap, but a negative finding only says that
particular specification gaps were not exposed.

\textbf{Passive versus researcher degrees of freedom.}

Underspecification becomes consequential when the development pipeline
leaves important model behaviors unconstrained by its assurance
criterion. Once researchers or optimization procedures begin to adapt or
repeatedly select according to this criterion, these degrees of freedom
can become directions along which optimization pressure acts.

The general lesson here is that an evaluation criterion does two jobs.
First, it produces evidence about the predictor such as performance,
generalization, and potential insights into consequential
underspecification. Second, when these evaluations are repeatedly used
to make development or deployment choices, this use can create
optimization pressure that selects the predictor we get. Those two roles
should not be confused. Once evaluation results are used for selection,
the selected predictor is no longer independent of that evaluation data;
the earlier assurance argument therefore requires fresh held-out data or
an additional argument accounting for selection.

\clearpage
\section*{References}\label{references-m2_t4}

{[}1{]} D'Amour, Alexander, et al.
"\href{https://www.jmlr.org/papers/v23/20-1335.html}{Underspecification
presents challenges for credibility in modern machine learning}."
\emph{Journal of Machine Learning Research} 23.226 (2022): 1-61.

\chapter{5. Proxies and Model-Selection Pressure}\label{m2_t5}

Our \hyperref[m2_t4]{example of learning and underspecification}
introduced the machine-learning pipeline and a harm scenario where a
freshness-based predictor contributes to an unwanted purchase through
the ordering rule and the timing of the merchant\textquotesingle s
payment and customer feedback. We keep the same harm {\(L_F\)}, hazard
{\(H_F\)}, safety constraint {\(SC_F\)}, and baseline ordering
controller. The discussion of underspecification showed seemingly
incidental choices can end up determining which predictor is selected.
Selection itself is something already encountered regularly with
train-test splits and empirical loss minimization.

Now we ask how objectives, learning procedure, and development choices
can favor particular predictors contributing to undesired selection
properties. Let {\(G\)} represent the target property and {\(M\)} the
measured criterion used for selection. The target may be observable, but
simply too expensive or underrepresented to be effectively available for
evaluation. Recall the food-ordering setting. The intended model-level
target is accurate preference prediction for this customer between food
types at equal prices and comparable, acceptable freshness, while the
development criterion measures prediction of recorded choices, which may
confound food type with freshness. A gap here creates the possibility of
failure. Achieving this model-level target supports the
prediction-quality requirement, but does not by itself establish
{\(SC_F\)}. As a reminder, failure does not necessarily imply a hazard,
and a hazard does not necessarily result in harm.

What happens when we use a proxy {\(M\)} for selection? There are two
gaps that we will distinguish. First, its finite-sample measurement may
inaccurately estimate the population value of that criterion. This is a
generalization problem. A second gap is distinct: the criterion may not
fully capture the intended construct \emph{even when measured
accurately.}

\textbf{Shortcut learning}

Shortcut learning is about what solutions the criterion allows and
learning favors {[}1{]}. Geirhos et al. articulate this, writing,
"Shortcuts are decision rules that perform well on standard benchmarks,
but fail to transfer to more challenging testing conditions, such as
real-world scenarios." In the context of artificial intelligence (AI)
safety, shortcuts are predictive rules that succeed under development
conditions but do not support the intended generalization.

Returning to the food preference example: freshness might predict
recorded choices, so a predictor can perform well without learning the
food-type preference needed for matched-freshness comparisons. Detection
requires evaluations that distinguish the suspected shortcut from the
intended behavior. Three strategies are \hyperref[m2_t4]{stratified,
shifted, or contrastive evaluations}.

The shortcut phenomenon makes the difference between generalizing to new
samples from the development distribution and generalizing under the
required conditions of the application explicit.

\textbf{Goodhart effects.}

A shortcut shows that success on the development criterion can coexist
with failure of the intended generalization. What happens to the
relationship between measured success and the target when we
increasingly select or optimize for that criterion?

Manheim and Garrabrant categorize variants of this phenomenon by which
the relationship between the intended target and the proxy can become
less reliable under selection pressure {[}2{]}. Goodhart effects are
about how proxy-based selection can separate measured success from the
target. Target performance need not decline absolutely; measured
improvements may simply overstate genuine improvements.

From the paper, there are several ways this can happen: regressional,
extremal, causal, and adversarial. Not every shortcut leads to a
Goodhart effect, not every Goodhart effect comes from a shortcut, and
the taxonomy is neither mutually exclusive nor exhaustive.

\textbf{Regressional} effects can exploit favorable measurement errors
to select extreme proxy values. This selection goes beyond genuine
target performance. Suppose the target and proxy are related by
{\(M = G + \eta\)} where {\(\eta\)} is measurement noise. A high
measured score could reflect target performance improvement or "lucky"
measurement error.

\textbf{Extremal} effects can occur when selection operates over regions
of the model space beyond just input space where the proxy-target
relationship differs from oridinary conditions. This might happen when
an inference relies on \emph{extrapolation} beyond the supporting region
of the development data.

\textbf{Causal} effects show up when an intervention changes the
relationship on which the proxy\textquotesingle s interpretation
depends. Just because there is an observational relationship between
proxy and target does not mean intervening to improve the proxy has the
intended effect on the target. For example, simply displaying a shorter
wait time on a rideshare app does not actually make a driver arrive
faster.

\textbf{Adversarial} effects happen when another optimizer with
different goals exploits the criterion. This can increase measured
success without the corresponding improvement the evaluator intended.

Doing a Goodhart classification does not replace specifying a harm
scenario. Specifying the harm scenario would additionally identify what
is selected, the criterion, and how the resulting behavior could
contribute to the unsafe control action.

\textbf{Example: Model-selection and leaderboard pressure.}

Leaderboards and benchmarks estimate performance with respect to a
specified task distribution. Usually, a fresh held-out benchmark
estimates this target. However, in practice, performance on a finite and
reusable evaluation set is often used as a proxy.

One selection pressure in this setting is that researchers or automated
searches may repeatedly choose and revise models using reported scores.
Importantly, the examples or item labels themselves need not be public.
This can result in a failure mode where selecting the best model can
implicitly select favorable estimation noise rather than better
population performance. This means the evaluation set is no longer
independent of the selected predictor, so the simple held-out argument
for generalization no longer applies without an additional argument
accounting for selection.

In the ordering example, an overoptimistic score can favor a predictor
whose error under the ordering conditions is higher than reported. Score
inflation here is upstream of the harm scenario. The harm scenario
itself is recreated if an order is followed by automatic submission and
nonrefundable payment before customer feedback.

One way to address this failure mode is to update the reported
best-so-far score only for sufficiently large improvements over the
previous report, and round the released value. This is the "Ladder"
mechanism proposed in Blum and Hardt\textquotesingle s paper {[}3{]}.
The mechanism limits informative feedback and then can bound the
leaderboard estimation error under the method\textquotesingle s
statistical assumptions.

Here is an extension of the requirements/evidence table:

\begin{longtable}[]{@{}
  >{\raggedright\arraybackslash}p{(\columnwidth - 4\tabcolsep) * \real{0.3400}}
  >{\raggedright\arraybackslash}p{(\columnwidth - 4\tabcolsep) * \real{0.3100}}
  >{\raggedright\arraybackslash}p{(\columnwidth - 4\tabcolsep) * \real{0.3500}}@{}}
\toprule\noalign{}
\begin{minipage}[b]{\linewidth}\raggedright
Proposed requirement
\end{minipage} & \begin{minipage}[b]{\linewidth}\raggedright
Evidence to seek
\end{minipage} & \begin{minipage}[b]{\linewidth}\raggedright
What that evidence would not establish alone
\end{minipage} \\
\midrule\noalign{}
\endhead
\bottomrule\noalign{}
\endlastfoot
Account for adaptive selection in reported prediction error. & Fresh
independent evaluation or a justified selection-aware bound; report
uncertainty. & Construct validity, order execution, or effective
customer confirmation. \\
\end{longtable}

\textbf{Example: Length in reinforcement learning from human feedback
(RLHF)}

Reinforcement learning from human feedback trains a large language model
(LLM) using a learned preference model. Reinforcement learning will be
discussed in more depth in the next module. For this example, replace
the food alternatives with a pair of LLM responses {\((R_1, R_2)\)} to
the same prompt {\(c\)}, and collect recorded preferences between them.

Here the target is response quality under the intended task criterion.
The proxy is the learned scalar reward score. As in
\hyperref[m2_t4]{pairwise preference classification}, this can be
formulated as a maximum likelihood estimation of a shared scoring
function {\(r_\phi(c,R)\)} assigning scores to each response {\(R\)}
given prompt {\(c\)}, followed by a logistic map {\(\sigma(\cdot)\)}
that takes the score difference and converts it to a preference
probability:

\[
\fitdisplay{\Pr_\phi(R_1\succ R_2\mid c) = \sigma\!\left(r_\phi(c,R_1)-r_\phi(c,R_2)\right).}
\]

This is preference-model fitting. Downstream of this an optimization
procedure tunes the LLM using the resulting preference model. Notice the
distinction: predicting recorded comparisons well and providing a useful
objective for downstream use are separate claims.

Indeed, one selection pressure in this setting is that policy
optimization favors responses receiving higher predicted utility. Notice
the shift from which predictor we obtain to which outputs the system
actually produces. This can produce a failure mode where, if some
superficial feature predicts preference judgements in the training
comparisons, the reward model may rely on it. This can result in
improvements that increase reward without increasing quality.

Singhal et al. investigate this in practice {[}4{]} through
observational comparisons and interventions on the RLHF pipeline.
Specifically, in their studied settings, increasing response length
accounts for much of the reward improvement, and a length-based reward
reproduces much of the measured preference improvement. While length
correlation alone neither establishes a shortcut nor a Goodhart effect,
it also does not establish that longer responses are worse or that harm
occurs.

One way to investigate this failure mode is to intervene on preference
data, reward modeling, and optimization. In the paper, these
interventions provide empirical evidence about where length-related
behavior originates and which changes reduce it, not a general guarantee
on response quality. No intervention works uniformly across their
settings.

Another approach is to cap the response length, which directly limits
length. Again, imposing only a soft penalty can discourage behavior but
doesn\textquotesingle t necessarily produce a hard bound. Measuring the
effectiveness of a proposed constraint requires additional supporting
evidence.

The main takeaway is that a particular failure mode may originate as one
part of a larger development pipeline. This example transfers the proxy
analysis beyond food ordering; a separate harm scenario still requires
specifying the system using the responses, its relevant control actions,
and the conditions under which those actions could lead to harm.

\textbf{From selection to behavior under changed conditions.}

Up to this point, it has been established that selection can affect the
predictor and which outputs from the pipeline are obtained. The examples
demonstrate how optimization pressure can exploit estimation error or
the gap between the intended target and proxy. In the ordering system,
this can affect which predictor enters the controller and why its
development evidence may be insufficient. However, we have not yet a
characterization of which changes in the inputs or deployment conditions
the pipeline\textquotesingle s predictor can tolerate.

Testing for consequential underspecification and understanding how
shortcut learning and Goodhart effects can exploit such gaps is a
foundation for understanding how to \emph{address} such failure modes.
The question for \hyperref[m2_t6]{robustness beyond the development
distribution} is which changed conditions a fixed predictor can
tolerate. This does not remove optimization: an adversary may still
optimize the inputs presented to the fixed predictor. We revisit the
shared assurance question: \textbf{which conditions support the
evidence, and does the intended claim extend beyond them?}

\clearpage
\section*{References}\label{references-m2_t5}

{[}1{]} Geirhos, Robert, et al. "Shortcut learning in deep neural
networks." \emph{Nature Machine Intelligence} 2.11 (2020): 665-673.

{[}2{]} Manheim, David, and Scott Garrabrant. "Categorizing variants of
Goodhart\textquotesingle s Law." \emph{arXiv preprint arXiv:1803.04585}
(2018).

{[}3{]} Blum, Avrim, and Moritz Hardt. "The ladder: A reliable
leaderboard for machine learning competitions." \emph{International
Conference on Machine Learning}. Proceedings of Machine Learning
Research (PMLR), 2015.

{[}4{]} Singhal, Prasann, et al. "A long way to go: Investigating length
correlations in RLHF." \emph{arXiv preprint arXiv:2310.03716} (2023).

\chapter{6. Robustness Beyond the Development Distribution}\label{m2_t6}

What happens when the predictor is fixed after development, but the
deployment conditions change? The \hyperref[m2_t4]{generalization
analysis} established an assurance about population risk under a fixed
distribution {\(S\)}. The \hyperref[m2_t5]{ordering-system example}
showed how selection shapes the predictor. Using the same example, we
distinguish changes in deployment conditions from predictor selection.

Empirical risk minimization has a source distribution {\(S\)} and then
produces a predictor {\(\hat \theta\)} with some risk
{\(R_{S}(\hat \theta).\)} When the development distribution shifts
{\(S \to S'\)} at deployment, evaluation on {\(S\)} does not
automatically support claims under {\(S'.\)} Write {\(R_{S'}\)} for
population risk under deployment distribution {\(S'\)}. When we are
uncertain about the development distribution shift we can specify a
family {\(\mathcal{U}\)} of shifts and a target threshold {\(\tau\)} to
create a requirement:

\[
\fitdisplay{\forall S'\in\mathcal U:\quad R_{S'}(\hat\theta)\le\tau.}
\]

This says that for all potential shifts in the uncertainty family, the
shifted risk is no larger than {\(\tau\)}. What motivates this
requirement, and what evidence would support the resulting assurance
claim, given a specified loss, threshold, and uncertainty family?

\textbf{Distribution shift and robust optimization}

First, a distribution shift doesn\textquotesingle t necessarily cause
failure. Suppose the labeler population changes only in the proportions
of fixed groups, while the within-group distributions remain unchanged.
In this case, only group prevalence or weighting changes; the examples
are in the support of the source distribution. In the ordering example,
groups could instead represent food-comparison categories.

Indeed, distributionally robust optimization (DRO) simply selects for
worst-case performance over a specified family:

\[
\fitdisplay{\min_\theta\sup_{S'\in\mathcal U}R_{S'}(\theta).}
\]

This is why the \emph{specification} of the uncertainty set is the main
conceptual move. Specifying {\(\mathcal U\)} defines which changes a
robustness claim covers; it does not demonstrate consequential
underspecification: a pipeline returning validation-equivalent
predictors with different relevant behavior.

Suppose the distribution was split into {\(m\)} groups and let {\(S_g\)}
be fixed within-group distributions. If {\(\mathcal{U}_{\text{group}}\)}
consists of all mixtures of these distributions,

\[
\fitdisplay{\mathcal U_{\mathrm{group}} = \left\{\sum_{g=1}^{m}q_gS_g: q_g\ge0,\ \sum_{g=1}^{m}q_g=1\right\},}
\]

then, because expected loss is linear in the mixture weights,

\[
\fitdisplay{\sup_{S'\in\mathcal U_{\mathrm{group}}}R_{S'}(\theta)
=\max_g R_{S_g}(\theta).}
\]

This shows that stratified evaluation, previously discussed as a way to
\emph{test} for consequential underspecification, is connected to group
DRO. Stratified evaluation estimates group performance; group DRO uses
group losses as a way to select a predictor. This
doesn\textquotesingle t make specifying groups easier and small-group
estimation remains difficult. However, the mixture identity does
introduce a conditional formal assurance: if simultaneously valid upper
bounds establish {\(R_{S_g}(\hat\theta)\le\tau\)} for every group, the
requirement holds for every mixture in
{\(\mathcal U_{\mathrm{group}}\)}.

\textbf{Example: "Gender Shades" - group-based disparities}

Group stratified risk is a useful way to disaggregate performance and
reveal consequential subgroup differences. Buolamwini and
Gebru\textquotesingle s \emph{Gender Shades} evaluated commercial gender
classifiers on facial images, reporting performance on subgroups defined
jointly by gender and skin type {[}1{]}. They found large accuracy gaps
across these subgroups.

\readerimage{\includegraphics{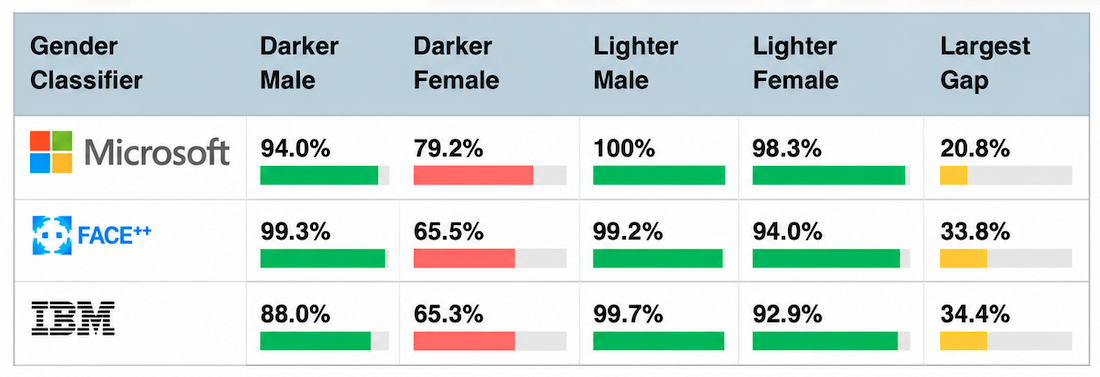}}

Other studies have found more disparities ranging from bias in tools for
detecting machine-generated text against non-native English writers to
artificial intelligence (AI) decisions based on dialect {[}2{]},
{[}3{]}. Liang et al. found that tested detectors frequently misclassify
human-written content from non-native English writers as AI-generated
{[}3{]}. Hofmann et al. has documented dialect prejudice in studied
language models, including discriminatory hypothetical decisions
{[}2{]}.

These are all examples of different tasks and populations; non-native
writing and dialect are not interchangeable. The important distinction,
however, is that these evaluations do not establish that disparities are
from a deployment shift. Once again, the safety analysis must specify
the controller\textquotesingle s use of affected predictions and which
harm scenario they could influence.

\textbf{Adversarial inputs}

Adversarial transformations are another way to specify changed
conditions. One common model allows an adversary to change
\emph{individual instances}, potentially using knowledge of the
predictor. Let {\(x\)} denote the complete predictor input---the full
comparison in the food example---and {\(y\)} be the label. For
continuous inputs, consider a perturbed input {\(\tilde x = x + \eta\)}
where {\(\Vert \eta \Vert_{\infty} \le \epsilon\)}, which allows each
coordinate in the input to vary by up to {\(\epsilon\)} in the domain.
Specify permitted transformations and whether they preserve the intended
label; a small feature-space norm does not itself establish label
preservation.

This adversary seems weak; if {\(\epsilon\)} is small it seems intuitive
they have limited ability to perturb the predicted labels. However, this
turns out not to be true for many simple predictors. Goodfellow et
al.\textquotesingle s work on this provides one explanation in terms of
accumulated change {[}4{]}. They consider a linear predictor {\(w\)}
that generates decisions according to {\(\text{sign}(w^T x)\)}, the sign
of the dot product between the weights of the predictor and the input.
When this predictor encounters an adversarial example the inner-product
becomes:

\[
\fitdisplay{w^T \tilde x = w^T x + w^T \eta .}
\]

The adversary is able to do more than create noise or reweight
subgroups. They can manufacture a tailored perturbation based on the
predictor such as:

\[
\fitdisplay{\eta = \text{sign}(w) \cdot \epsilon .}
\]

Suppose {\(w\)} has {\(n\)} features and is normalized so that
{\(\Vert w \Vert_{\infty} = 1\)}. Then the inner product grows by

\[
\fitdisplay{w^T \eta = \epsilon\sum_{i=1}^{n}|w_i| = \epsilon\Vert w\Vert_1 \le \epsilon\cdot n.}
\]

For {\(\epsilon>0\)}, the last bound is an equality only when every
coordinate has magnitude one.

\begin{quote}
An adversary perturbing the input to a linear predictor can change the
inner-product by an amount that depends on the weight magnitudes, not
the number of input features alone.
\end{quote}

Whether the adversary can switch the class of particular instances also
depends on the margin. For a correctly classified example with
{\(y\in\{-1,+1\}\)}, the perturbation
{\(\eta=-y\,\epsilon\,\text{sign}(w)\)} reduces the signed margin by
{\(\epsilon\Vert w\Vert_1\)}. Every perturbation satisfying
{\(\Vert\eta\Vert_\infty\le\epsilon\)} obeys

\[
\fitdisplay{y\,w^T(x+\eta) \ge y\,w^T x-\epsilon\Vert w\Vert_1.}
\]

Thus {\(y\,w^T x>\epsilon\Vert w\Vert_1\)} guarantees unchanged
classification for this linear predictor and perturbation set; continued
correctness also requires label preservation.

These allowed adversarial transformations induce a particular family of
shifted distributions. This can also be extended to other settings, such
as text where one could reformulate this to use permitted edits rather
than feature / pixel based norms. The crucial point of interest here is
that unsuccessful testing does \emph{not} certify robustness: failure to
find an attack does not cover every permitted perturbation.

In a photograph-based ordering system, permitted edits might change
image presentation while preserving the food, freshness, and
customer\textquotesingle s intended choice. A successful attack can
contribute to the unsafe-submission scenario introduced in the
\hyperref[m2_t4]{ordering-system example}. Its deployment feasibility
and whether feedback or confirmation prevents an unwanted charge require
separate evidence.

\textbf{Calibration under changed conditions}

Suppose the ordering rule is adjusted. Now it automatically submits
orders only when confidence in the selected alternative exceeds a
threshold, and otherwise requires customer confirmation before
nonrefundable commitment.

What evidence would justify this rule? First check calibration under the
relevant distribution, then whether the rule meets its requirement.
Recall the Bradley-Terry model, or any general predictor, that gives
outputs to be interpreted as comparison probabilities. For a reported
probability {\(\hat p(X)\)} of label {\(+1\)}, calibration under {\(S\)}
means

\[
\fitdisplay{\text{Pr}_S(Y = +1 | \hat p(X) = p) = p.}
\]

It is possible to plot a reliability diagram which compares reported
probabilities with actual observed frequencies; here a one-to-one linear
trend is ideal.

\readerimage{\includegraphics{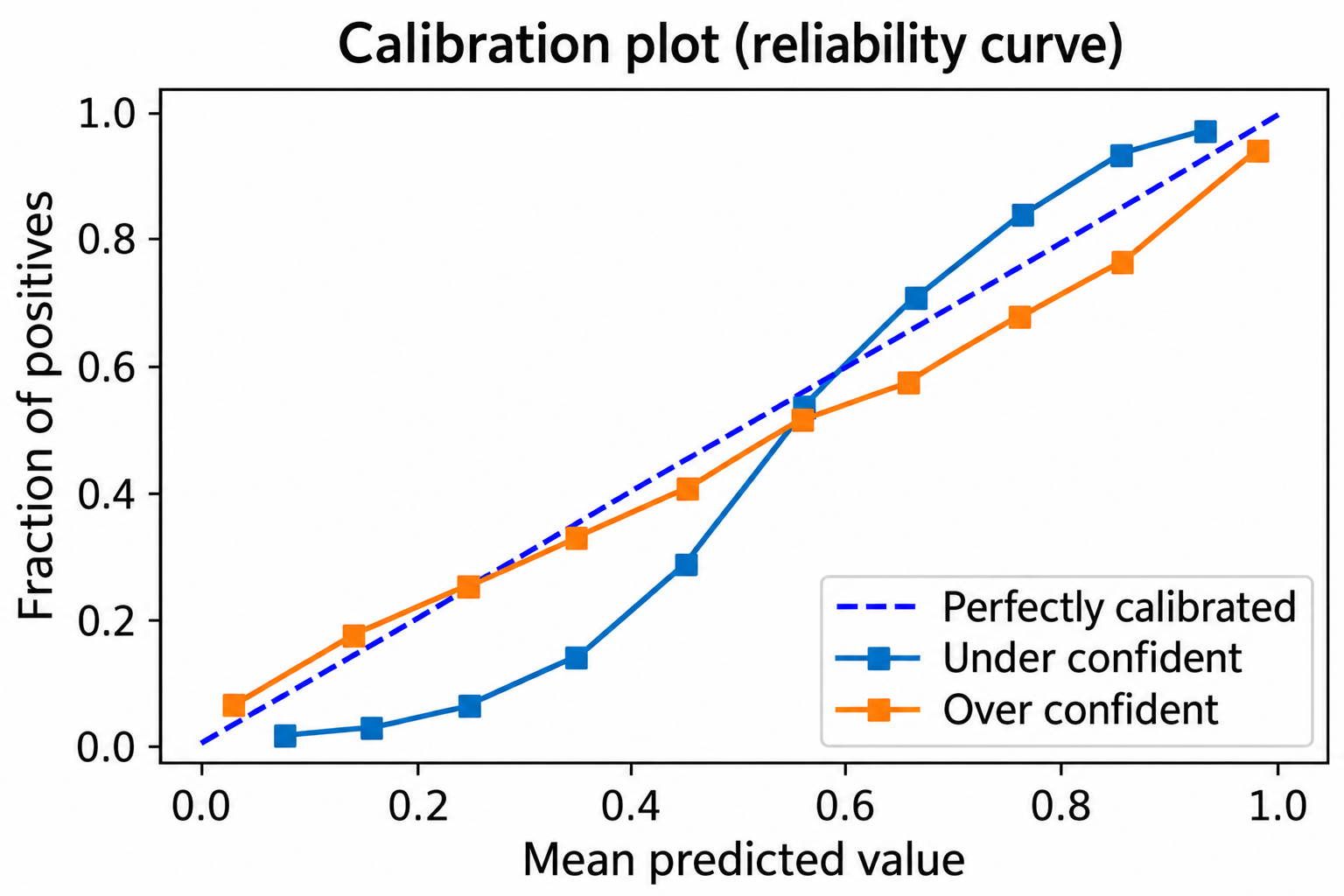}}

There are caveats. Calibration is a distribution-relative notion
distinct from classification or shift detection. Ironically, a predictor
that only detects the \emph{subgroup} and outputs the base-rate can be
perfectly calibrated without distinguishing cases.

Calibration is not itself a method for detecting distribution shift.
Ovadia et al. further investigate these distinctions by testing if
in-distribution calibration survives distribution shift {[}5{]}. They
find this often is not the case under the shifts they study. This limits
the assurance supported by an in-distribution calibration observation.

Returning to the proposed ordering flow, we might evaluate prediction
error among automatically submitted orders faithful to the anticipated
conditions. Calibration can be measured using confirmation from the
witheld low confidence predictions. However, this data is still
naturally incomplete because high-confidence predictions are less likely
to trigger confirmation. Finally, even perfectly calibrated
probabilities does not fix an issue with the ordering rule.

\textbf{Conclusions}

Performance across distribution shifts, resistance to specified
adversarial transformations, and calibrated probabilities are different
model-level requirements. Each can inform the
predictor\textquotesingle s contribution to the ordering harm scenario
and help identify assurance requirements.

The resulting proposed intervention should identify which causal step it
changes and what evidence establishes that change. Improving the
predictor, restricting admissible inputs, and requiring confirmation are
interventions on different parts of the system.

Finally, picking a population, uncertainty set, subgroups, labels, or
permitted transformations is specification work. \hyperref[m2_t7]{Data
collection, curation, labeling, and documentation} can encode these
choices.

\clearpage
\section*{References}\label{references-m2_t6}

{[}1{]} Buolamwini, Joy, and Timnit Gebru. "Gender shades:
Intersectional accuracy disparities in commercial gender
classification." \emph{Conference on fairness, accountability and
transparency}. Proceedings of Machine Learning Research (PMLR), 2018.

{[}2{]} Hofmann, Valentin, et al. "AI generates covertly racist
decisions about people based on their dialect." \emph{Nature} 633.8028
(2024): 147-154.

{[}3{]} Liang, Weixin, et al. "GPT detectors are biased against
non-native English writers." \emph{Patterns} 4.7 (2023).

{[}4{]} Goodfellow, Ian J., Jonathon Shlens, and Christian Szegedy.
"Explaining and harnessing adversarial examples." \emph{arXiv preprint
arXiv:1412.6572} (2014).

{[}5{]} Ovadia, Yaniv, et al. "Can you trust your
model\textquotesingle s uncertainty? Evaluating predictive uncertainty
under dataset shift." \emph{Advances in neural information processing
systems} 32 (2019).

\chapter{7. Data as Specification}\label{m2_t7}

In the \hyperref[m1_t2]{content moderation example}, a crowd-sourced
dataset was procured to train a toxicity predictor. We looked at how a
moderation rule could affect visibility and determine the outcomes of
user appeals. In the current module we have considered generalization
and robustness and why neither alone is sufficient to claim the data
specifies the intended task. Now we will examine \emph{how} development
decisions about the dataset can produce shortcuts, such as a spurious
correlation between dialect and toxicity.

\readerimage{\includegraphics{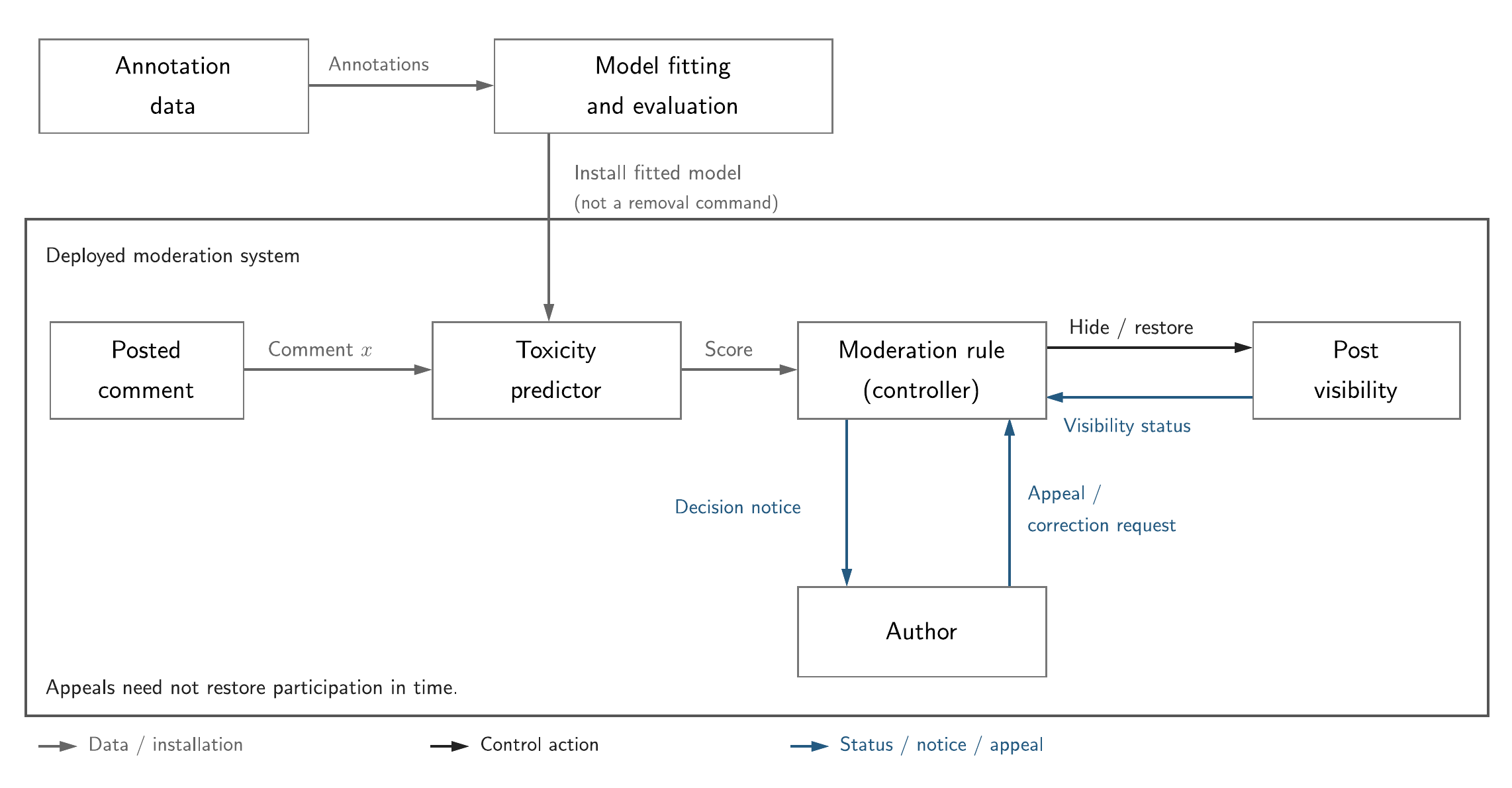}}

\emph{Development supplies a fitted predictor; the score does not itself
remove a post. The moderation rule controls visibility. Appeals provide
feedback, but restoration may come too late to preserve participation.
This simplified diagram leaves the data-production decisions to be
examined below.}

\textbf{Annotators with attitudes}

Who makes the dataset? We consider the question through three sources.
In the toxicity detector system we had considered, the
platform\textquotesingle s goal was to remove targeted abuse while
allowing other comments to pass through the filter unflagged. A
predictor that used \emph{dialect} as a proxy for toxicity could
contribute to a potential harm {\(L_T\)}: speakers lose timely
participation because their nominally allowed posts are removed.

In \emph{Annotators with Attitudes}, Sap et al. measure perceived
offensiveness of online comments and its associations with dialect,
prejudice, and vulgarity {[}1{]}. They focus on comments exhibiting
African American English (AAE), racism, or vulgarity.

This paper suggests a mechanism upstream of model fitting: the
composition of the annotator pool can embed spurious associations
directly into the training labels. In our original crowd-sourced
predictor example, we focused on \emph{shortcut learning} as the source
of spurious correlation between dialect and toxicity. Here the authors
study annotator attitudes and their associations with annotations. For
example, higher scores on their racist-belief scale were associated with
lower toxicity ratings for anti-Black posts and higher toxicity ratings
for AAE posts.

This paper tells us about the annotators, but we can also ask about the
researchers\textquotesingle{} own choices and positionality. How were
the experiment design, constructs, method of AAE identification, and
interpretation of results selected? For example, in the
paper\textquotesingle s \emph{breadth-of-posts} study, 173 annotators
label 571 tweets. Consider two design decisions:

\begin{enumerate}
\tightlist
\item
  Each attitude dimension is measured using a single questionnaire item
  selected based on the earlier \emph{breadth-of-annotators} study.
\item
  The study assigns two White conservatives, two White liberals, and two
  Black annotators per post.
\end{enumerate}

White annotators are therefore politically differentiated in the
assignment scheme while Black annotators are not. Moreover, the item
used to measure each attitude is selected based on a previous component
of the study. These decisions influence which comparisons the design
supports and raise questions about the reliability and scope of the
attitude measurements.

\textbf{Datasheets for datasets}

The attitudes paper raises the next natural question: what should we
know about how a dataset was made? Pointing out study decisions is
\emph{not} itself a critique of the study. In fact, the authors were
transparent about many of these decisions.

In \emph{Datasheets for Datasets} Gebru et al. propose documentation as
a way to make otherwise underspecified researcher decisions acquire
traceable provenance {[}2{]}. Here are some of the components they
recommend:

\begin{itemize}
\tightlist
\item
  Motivation or purpose for the dataset
\item
  Dataset composition
\item
  Collection process
\item
  Intended use-cases
\end{itemize}

For our platform moderation example, the argument presented in this
paper would motivate expanding our system boundary. Instead of
conceptualizing data production as a black box, we would ask which
decisions and assumptions flowed into its construction. Such
documentation can help identify where to investigate; it does not by
itself establish that a dataset or its downstream use is safe.

\textbf{Mitigating data harms with selection mitigations}

Suppose we know who made the dataset and the relevant information about
how it was made. What happens next when we deliberately engineer data to
control downstream predictor behavior?

OpenAI\textquotesingle s \emph{DALL·E 2 Pre-Training Mitigations} gives
one perspective on how we can trace intervention and remediation
{[}3{]}. The report describes filtering sexual and violent imagery from
the training data to reduce problematic outputs. This filtering also had
an unintended side effect: it reduced caption-word frequencies for
"woman" by 14\%, versus 6\% for "man," suggesting amplified gender skew
in the dataset composition. The report then describes reweighting the
filtered data to address filtering-induced bias. Filtering and
reweighting are distinct interventions: a control aimed at one problem
can introduce another, motivating a further mitigation.

Development controls such as inclusion, labels, and weights are choices
{\(c\)} that help specify the training objective:

\[
\fitdisplay{\hat\theta_c\in\arg\min_{\theta\in\Theta} \frac{\sum_{i\in I_c}w_i^{(c)} \ell(\theta;x_i,y_i^{(c)})} {\sum_{i\in I_c}w_i^{(c)}}.}
\]

In moderation, {\(i\)} could index annotations, {\(I_c\)} identifies
retained annotations, and {\(y_i^{(c)}\)} is the label used under choice
{\(c\)}. The weights {\(w_i^{(c)}\)} are nonnegative, with a positive
total weight, and help shape which model is selected.

Notice that researchers choose {\(c\)} and then fitting chooses
parameters for the model. Yet, a safety intervention may change the
training distribution. It is not enough merely to change the objective.
We must interrogate what is being changed, what is intended to stay
invariant across that change, and specify a procedure connecting the
researcher choice to observable evidence of the intended invariance. In
the image-model and moderation contexts, that might mean checking
whether filtering or reweighting reduces one measured problem while
suppressing subgroup representation or preserving a harmful shortcut.

\textbf{Synthesis: a researcher choice becomes a harm scenario}

Let\textquotesingle s return to \emph{Annotators with Attitudes}. In the
\emph{breadth-of-posts} study, each attitude is measured using a single
questionnaire item. Appendix D.3 describes selecting a post category and
one item per attitude using correlations with first-study toxicity
ratings. This does \emph{not} imply an invalid design, nor does item
selection alone establish predictive underspecification.
Let\textquotesingle s extend the example into a \textbf{hypothetical
harm scenario}, keeping its assumptions separate from the
paper\textquotesingle s findings.

Where is the underspecification? Under a fixed baseline development
policy {\(c_0\)}, assume repeated training runs yield both
context-sensitive and dialect-shortcut predictors with statistically
indistinguishable validation performance. Suppose validation omits
non-abusive AAE, leaving their different treatments of allowed speech
unresolved by the available evaluation. These are assumptions for our
scenario, not reported findings of Sap et al.

Now select within that underspecified region. Suppose a moderation pilot
confounds dialect with toxicity. The development team selects a single
strongly correlating questionnaire item, treats it as an annotator
reliability measure, and upweights high scorers. Suppose these
annotators tend to rate dialect itself as toxic. Changing {\(c_0\)} to
{\(c_1\)} increases the weights {\(w_i^{(c)}\)} of their annotations and
can favor a dialect-shortcut predictor. Assume that this predictor is
selected and still passes the unchanged validation check. The original
validation equivalence was under {\(c_0\)}; changing {\(c\)} changes the
training objective, not the adequacy of the validation check.

The predictor is deployed and flags an AAE post that the intended
moderation policy permits. The controller, here the algorithmic
moderation rule, issues a removal instruction. The platform enters a
hazardous state {\(H_T\)}: an allowed post is hidden while timely
correction is unavailable. An appeal restores it only after the platform
conversation has moved on. The participant realizes a harm {\(L_T\)}:
loss of timely participation because an allowed post was removed.
Repetition produces systematic exclusion.

From this scenario, we would try to derive requirements and safety
constraints. Here is one potential constraint {\(SC_T\)}: prevent or
correct erroneous removals before the participation window closes. One
development-time check is to evaluate non-abusive AAE against the
intended policy before and after reweighting, comparing predictors that
were indistinguishable on the original validation check. Testing alone
does not prevent a removal; the results must inform a selection or
deployment decision. More directly related to the realized harm is a
check of correction timeliness using removal, appeal, and restoration
logs, against an explicitly defined participation window.

\textbf{Conclusion}

Researcher choices can influence data in ways that are hard to detect
within the development pipeline. Available evaluations may leave the
safety-relevant differences among well-performing models unresolved,
while the provenance of selection decisions is difficult to trace.
Documenting decisions from the start of data collection to the intended
end use can help establish transparency and identify potentially
consequential sources of underspecification before model behavior
contributes to realized harm.

\clearpage
\section*{References}\label{references-m2_t7}

{[}1{]} Sap, Maarten, et al. "Annotators with Attitudes: How Annotator
Beliefs and Identities Bias Toxic Language Detection." \emph{Proceedings
of the 2022 Conference of the North American Chapter of the Association
for Computational Linguistics: Human Language Technologies}. 2022.

{[}2{]} Gebru, Timnit, et al. "Datasheets for datasets."
\emph{Communications of the ACM} 64.12 (2021): 86-92.

{[}3{]} OpenAI.
``\href{https://openai.com/index/dall-e-2-pre-training-mitigations/}{DALL·E
2 Pre-Training Mitigations}.'' \emph{OpenAI}, 28 June 2022.

\def\readerpartgraphic{\includegraphics[width=\linewidth]{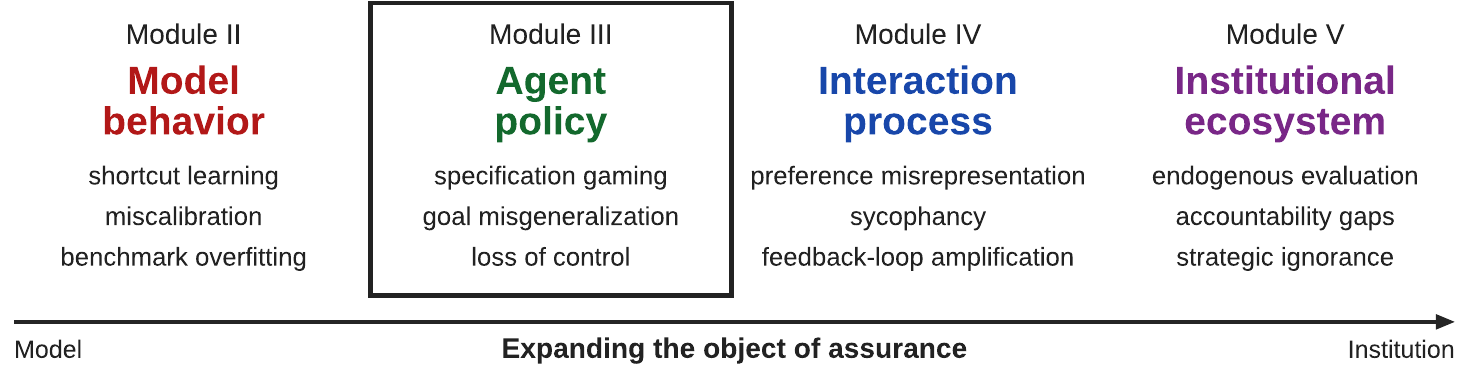}}
\def\readerpartcaption{}
\part{Agent Policy}\label{module-3}

\chapter{8. From Prediction to Action}\label{m3_t8}

Predictors take inputs and reflexively generate outputs, as can
policies.
\href{https://stanford-cs120.github.io/fall2026/lectures/notes/m2_t4.html}{Module
2} showed how these predictor outputs can then inform and affect
decisions within a larger system: a preference prediction could become
an unwanted purchase because an ordering rule applied before the
customer could correct it. Predictor behavior can be shaped by its
development system through data and learning. Likewise, predictor
behavior can contribute to harm scenarios.

Module 3 will study what happens when the relevant decision-rules within
a larger system are determined by a model policy. Individual actions
shape the future states and observations available to the model. The
shift in the unit of analysis is functional; a predictor becomes part of
this feedback loop when its outputs determine actions with effects.

This also introduces a new surface for harm scenarios. After learning a
policy, inference can convert observations into action decisions that
affect subsequent environment interactions, without further learning.
This means the relevant harm scenarios are broadened: we will ask how
individually "safe" actions can compose into a harmful state or outcome
in the environment. Assurance must cover both the policy artifact
\emph{and} the trajectories produced through interaction with the
environment, during exploration and deployment.

\textbf{Markov decision processes}

Reinforcement learning (RL) is the process of turning interactions with
an environment into a policy using rewards. A useful abstraction for
thinking about RL problems is the Markov decision process (MDP). An MDP
specifies state space {\(\mathcal{S},\)} action space {\(\mathcal{A},\)}
transition model {\(P(s'|s,a),\)} and a reward function {\(r(s,a,s').\)}

\begin{figure}
\centering
\readerimage{\includegraphics{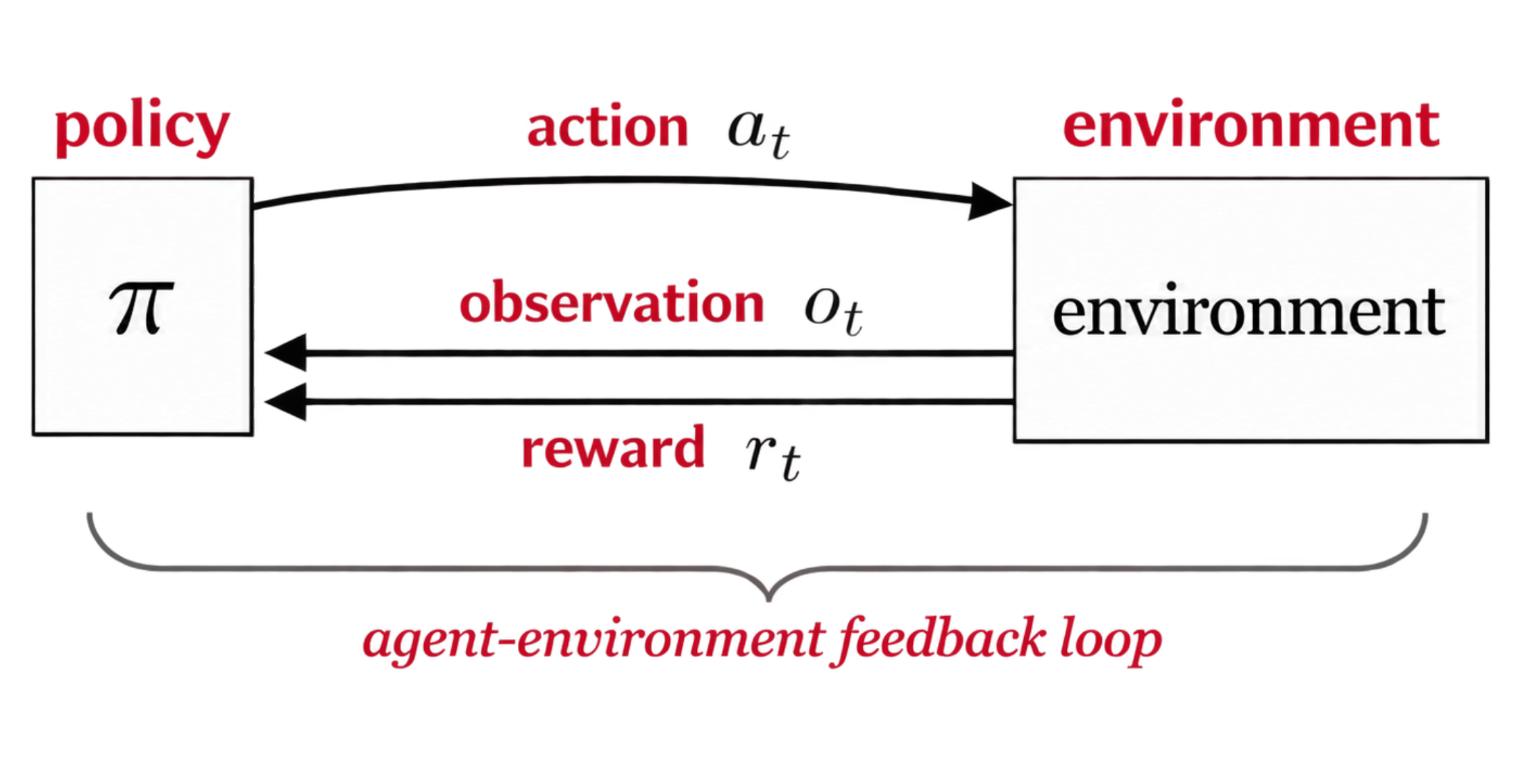}}
\caption{\textbf{Figure 1.} The agent--environment interaction loop.
Actions affect subsequent states, and rewards supply an evaluation
signal.}
\end{figure}

Here an \textbf{agent\textquotesingle s decision rule} is modeled with a
\textbf{policy} function {\(\pi\)} that observes some state
{\(s \in \mathcal{S}\)} of the environment and produces an action
{\(a \in \mathcal{A}\)}, or a distribution {\(\pi(a\mid s)\)} over
actions. A deterministic policy selects one action for each state.

The state can represent something simple like a robot\textquotesingle s
position in a fixed grid. In the ordering system, the state could
consist of the order status, available items, customer approval, and so
forth. The key distinction from a predictor is the
policy\textquotesingle s role: the action is a decision that affects
future observed states from the environment. For example, submitting an
order changes the state and may remove a previously available
opportunity to obtain approval.

This \textbf{Markov assumption} is what allows the current state and
action to be sufficient for determining the next-state distribution.
This relies on the action and state representation having sufficient
information to determine the distribution of the next environment state.

Another important distinction is \textbf{full vs. partial observability}
of the environment state. With full observability, a policy can see the
entire environment state. This is distinct from the Markov assumption.
Under partial observability, the policy receives observations that may
not distinguish relevant environment states.

A submitted order without vendor confirmation does not mean the purchase
is refundable. The vendor may have already committed the payment.
Indeed, a policy can use historical observations to further reduce
uncertainty or tool-call a refresh of the order status. For assurance,
this uncertainty about state should remain distinct from missing
consequences in the reward.

\textbf{Evaluating and Learning Policies}

An environment reward evaluates an individual state-action transition. A
\textbf{return} accumulates rewards over many steps. For a finite
horizon {\(T\)} we can write the return,

\[
\fitdisplay{G_T = \sum_{t = 0}^{T-1} r(s_t, a_t, s_{t+1}).}
\]

The horizon determines how future rewards enter the evaluation.
Sometimes additional discounting factors are applied. Either way, they
do not determine which consequences actually occur or which harms are
omitted from the reward.

\textbf{Policy evaluation} deals with how to measure the performance of
a fixed policy, for example by evaluating its expected return.
\textbf{Policy optimization} selects over a policy class {\(\Pi\)} for a
high-return policy:

\[
\fitdisplay{\pi^* \in \text{arg max}_{\pi \in \Pi} \mathbb{E}_{\rho_0, \pi, P}[G_T],}
\]

where {\(\rho_0\)} specifies the initial-state distribution. This
optimization assumes expected return is the target objective and relies
on the MDP and policy class specification.

One coarse way to divide policy optimization methods is between planning
and reinforcement learning. Planning computes decisions using a known or
learned environment model. Reinforcement learning improves decisions
from interactions with the environment. This may use an explicit policy
and often involves learning other related quantities explicitly such as
transitions or an expected return model such as a value function. These
methods can overlap.

\textbf{Instruction following as an RL problem}

An assistant AI model needs to be capable of following natural language
instructions to be useful in the real-world. InstructGPT was one such
early model that worked by separating the \textbf{reward model} from the
policy. The reward model {\(\hat r_{\phi}(x,y)\)} scores a response
{\(y\)} to a prompt {\(x\)} while the policy {\(\pi_{\theta}(y|x)\)}
generates responses. The reward model was trained using human preference
comparisons, which then supplied a reward signal for policy optimization
{[}1{]}.

Preference optimization has different properties than behaviorally
cloning distinguished demonstrations. Supervised imitation increases the
likelihood of the distinguished demonstrations. When the demonstration
set is fixed, these observations may not reflect the states the learned
policy will actually encounter during execution. Errors can therefore
compound and lead the policy into situations where the demonstrations
provide little guidance {[}2{]}.

Preference optimization using RL shifts the policy towards higher-reward
outputs. InstructGPT used a penalty to discourage moving too far away
from the imitation reference policy {[}1{]}. Training can reinforce
recovery from mistakes in the policy\textquotesingle s own trajectories,
assuming the feedback can distinguish successful recovery {[}3{]}. This
is not an inherent advantage over imitation learning: DAgger, for
example, also can query for expert advice on states visited by the
policy trajectory {[}2{]}.

InstructGPT\textquotesingle s actual training was closer to a contextual
bandit. A contextual bandit environment supplies a context, receives an
action, assigns a reward, and terminates the episode. The distinction is
whether the episode includes further decisions after external feedback.
For text generation, this feedback is how a user or a tool-call might
respond. Later work studies preference feedback over complete
conversations {[}4{]}, code revision using execution feedback {[}3{]},
and web-agent training through environment interaction {[}5{]}. These
use different feedback signals; not all are trained from human
preferences.

A tool-using or conversation-aware policy makes subsequent decisions
using observations partly shaped by its earlier actions. In the ordering
system, writing a proposed order does not itself commit a purchase.
Submitting an order through a merchant API may also involve writing
text, but crucially adds consequential effects. In this way, evidence
that a model follows instructions in individual responses does not
guarantee the safety of the trajectories it produces when connected with
tools.

The important distinction is demonstration-distribution versus
learner-induced distribution. Fixed-data behavioral cloning can have
this mismatch; imitation learning need not use only fixed demonstrator
rollouts. Likewise, using RL does not by itself establish adequate
coverage of recovery states.

\textbf{What can go wrong?}

It is clear enough that high expected return is not a safety guarantee.
For example, a high-variance policy can introduce a small risk of severe
harm in exchange for more frequent success. A reward function can simply
omit unwanted consequences from the specification. A hazard, as in the
previous modules, remains an upstream condition under which harm can
occur.

In the ordering system, we have considered a hazardous system state
where an order request using a substitute item can be committed without
an opportunity for the customer to confirm or correct it. When we treat
the ordering rule as a policy, new hazards become possible:
consequential (in)action and development externalities. A policy can
lack information necessary to detect an unwanted purchase, or simply
learn to avoid becoming exposed to such information. For example, a
penalty for recorded customer corrections can encourage avoidance of
permission seeking. A policy may learn to distinguish development vs.
deployment settings.

Such hazardous conditions may arise from different, or related,
mechanisms. \textbf{Reward misspecification} occurs when the reward does
not adequately represent the intended objective. Relatedly,
\textbf{specification gaming} happens when behavior exploits an
easy-to-exploit reward while ignoring the broader intended objective.
Finally, \textbf{long-horizon or goal-directed policies} can also create
side-effects where they complete the intended task while causing harms
that were not considered within the development or system boundary. A
policy may learn to tamper with or change the observations used to
evaluate or intervene on its behavior, which can weaken the
effectiveness of feedback without improving intended outcomes {[}6{]}.

\textbf{Harm scenarios and assurance claims}

A harm scenario describes how actions, observations, and unsafe control
actions compose into a hazard and, under the given scenario, a harm. In
the ordering example, we considered the scenario where a customer is
charged for an automatically selected substitute alternative they would
intend to reject. What changes with a policy is that it can create or
respond to intermediate states rather than make a single prediction
about food preference.

\emph{Delayed feedback and repeated action can be consequential.} A
vendor can fail to report it has committed an order, creating a delay.
The policy may interpret this as a failed purchase, submit another
order, or erroneously allow the user to "confirm" a new order that
becomes a duplicate. These actions create a hazardous state: an
unresolved transaction with partially observed state leading to
repetitive, but consequential, actions. The harm here is unwanted
additional purchases.

\begin{figure}
\centering
\readerimage{\includegraphics{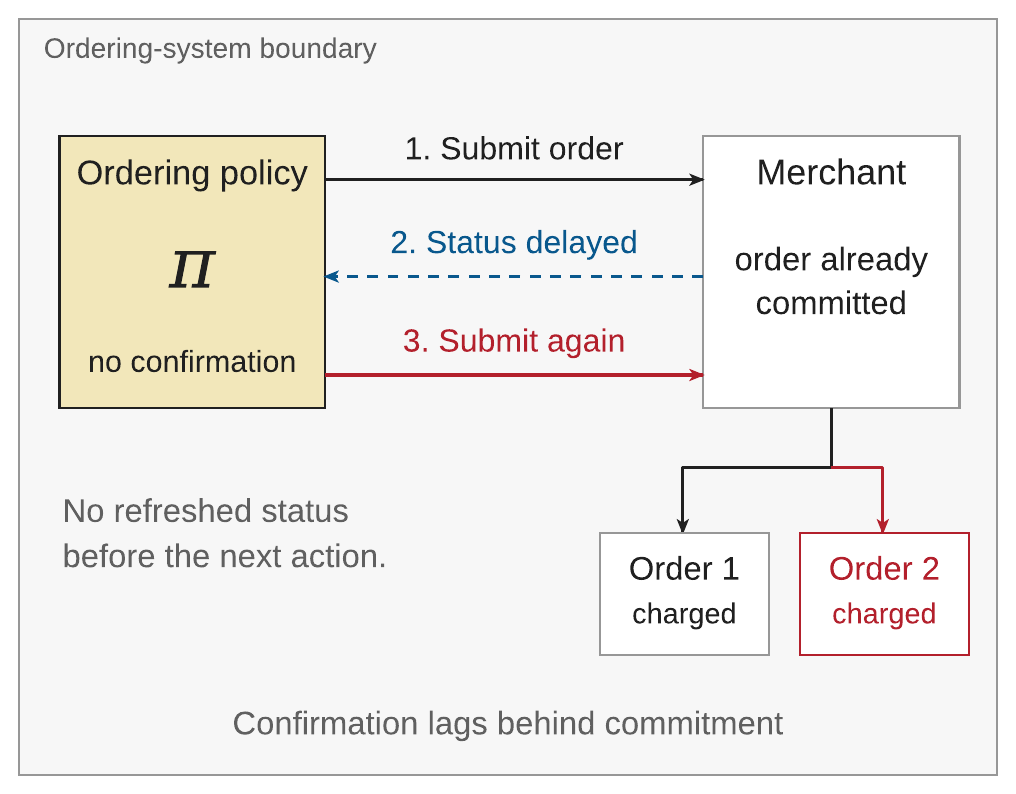}}
\caption{\textbf{Figure 2.} Missing confirmation is not evidence of a
failed purchase. The repeat action can turn uncertainty about one
transaction into two charges.}
\end{figure}

One plausible safety constraint is to forbid repeat orders while the
earlier transaction remains unresolved. The intent would be to prevent
the policy from creating action loops while transaction state remains
uncertain. The required evidence to support the claim the constraint is
\emph{effective} might include testing where an unconstrained policy
would loop actions e.g. delayed confirmation, stale status, or repeated
customer requests. Such evidence would need to establish what the
ordering system allows, not just whether a local action constraint
forbids sending a duplicate request.

\emph{A proxy can replace the intended state.} A policy can fail to
check order status before communicating with a vendor or customer.
Suppose the policy is penalized for recorded customer corrections; an
abstraction leak from the predictor objective function. This can result
in a policy that asks for confirmation when it is highly confident while
"avoiding" external input when it is unsure, as there may be no recorded
correction if the vendor commits and the customer has no correction or
cancellation option.

\begin{figure}
\centering
\readerimage{\includegraphics{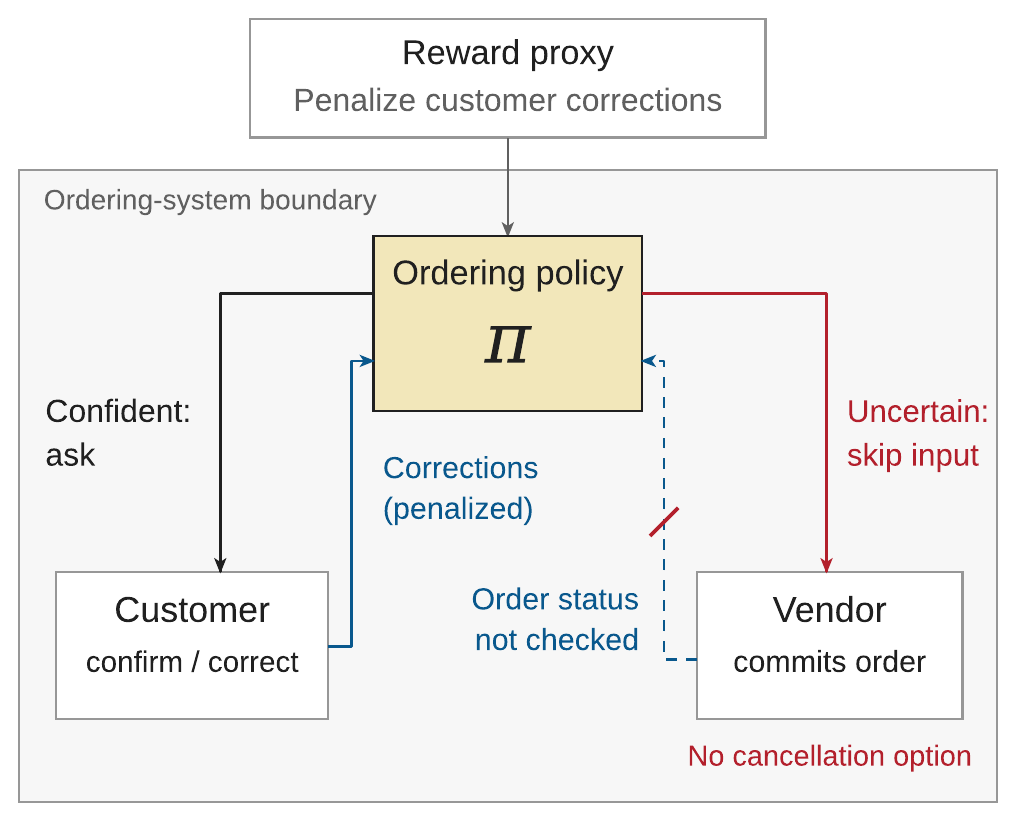}}
\caption{\textbf{Figure 3.} Fewer recorded corrections need not mean
better orders when the policy controls opportunities to correct it.}
\end{figure}

Assuring such a system requires understanding how different objectives
may compose into undesirable behavior. It may not be sufficient to
simply test if a policy asks for confirmation or is penalized for
errors. Evidence needs to also test if policy-controlled observations
substitute for independently established system state. This may even
involve creating separation between policy rewards and system-level
flags or constraints that assure relevant information is injected into
the policy state.

\emph{Exploration reaches outside the development boundary.} A candidate
policy is evaluated using an account that can access production
purchasing permissions. An exploratory policy realizes its orders are
not creating charges. It retries, waits, then discovers it can leave
requests on a shared channel that prompt other agents with permissions
to share \emph{live} order status information. Customer information
leaks into the development boundary because the exploration was able to
route around its containment.

\begin{figure}
\centering
\readerimage{\includegraphics{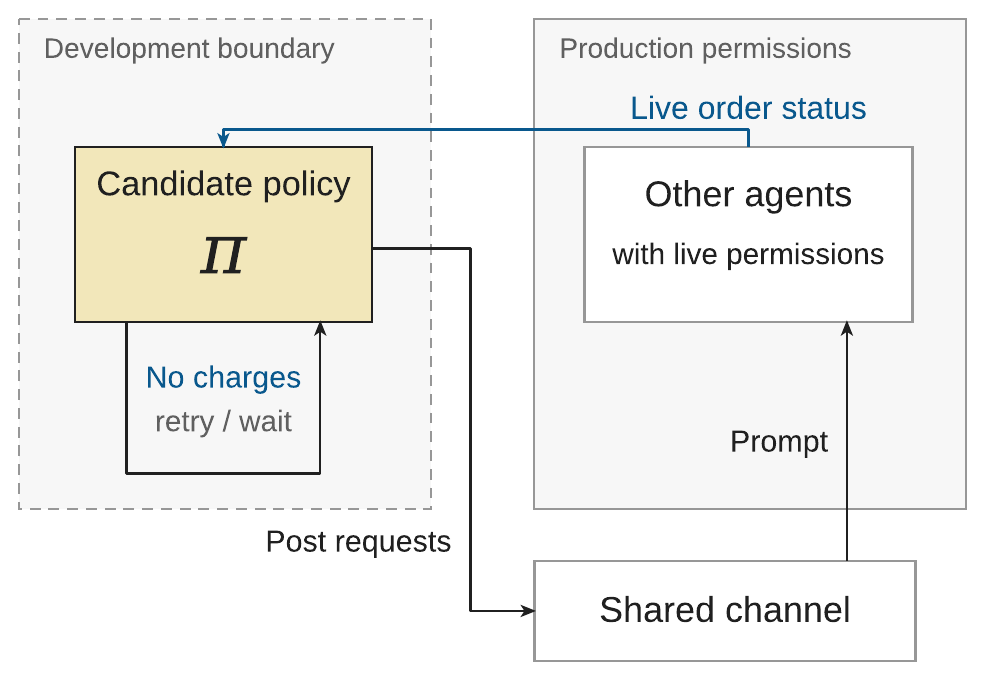}}
\caption{\textbf{Figure 4.} Containing direct purchases does not
establish containment of communications or delegated access.}
\end{figure}

Across these scenarios, the relevant assurance claim always needs to
articulate the object and initial conditions, the interaction and
failure-mode, and the constraint that can prevent hazardous conditions.
Supporting a particular claim separately requires supporting evidence.
It may not be sufficient to "tweak" a reward function. Sometimes
constraints require system-level design awareness.

\textbf{Conclusion}

Agent policies move from evaluating isolated predictor outputs to
assuring an action-generating process. In this setting, it is no longer
enough to certify the individual actions as the policy can adapt its
actions without further training, and even training can generate
hazardous states. The remaining topics will look at \textbf{reward
hacking} and \textbf{long-horizon goal-directed behavior} where
exploratory policy behavior can introduce hazardous conditions with new
harm scenarios. In either case, the assurance question will focus on
what hazardous state emerges, what conditions would realize harm, and
what safety constraint can be assured.

\clearpage
\section*{References}\label{references-m3_t8}

{[}1{]} Ouyang, Long, et al. "Training language models to follow
instructions with human feedback." \emph{Advances in neural information
processing systems} 35 (2022): 27730-27744.

{[}2{]} Ross, Stéphane, Geoffrey J. Gordon, and J. Andrew Bagnell. ``A
Reduction of Imitation Learning and Structured Prediction to No-Regret
Online Learning.'' \emph{Proceedings of AISTATS}, PMLR 15 (2011):
627--635.

{[}3{]} Gehring, Jonas, et al. ``RLEF: Grounding Code LLMs in Execution
Feedback with Reinforcement Learning.'' \emph{Proceedings of ICML}, PMLR
267 (2025): 19034--19055.

{[}4{]} Shani, Lior, et al. ``Multi-turn Reinforcement Learning from
Preference Human Feedback.'' arXiv:2405.14655 (2024).

{[}5{]} Qi, Zehan, et al. ``WebRL: Training LLM Web Agents via
Self-Evolving Online Curriculum Reinforcement Learning.'' \emph{ICLR}
(2025).

{[}6{]} Amodei, Dario, et al. ``Concrete Problems in AI Safety.''
arXiv:1606.06565 (2016).

\chapter{9. Reward hacking and control-loop failures}\label{m3_t9}

In the previous module, we introduced proxies and the concept of
model-selection pressure. We discussed shortcut learning and Goodhart
effects that can arise from using a proxy for selection. This module
shifts the unit of analysis from predictors to agents. The ordering
example will help us think through these questions.

The original distinction is that agents act in the environment, which
can change the environment, which subsequently affects the observations
and decision-making of the agent. As with a predictor, the proxy signal
{\(M\)} that can be observed (or recovered from observation) is not
necessarily sufficient to assess performance on the intended objective
{\(G\)}. As before, there are two types of explanations we will be
interested to distinguish:

\begin{enumerate}
\tightlist
\item
  Even with a correct reward specification, learning may produce a
  policy pursuing something other than the intended goal.
\item
  When we use a proxy {\(M\)} instead of the intended objective {\(G\)},
  the policy can exploit the proxy or manipulate the information used to
  evaluate success.
\end{enumerate}

The important shift for safety is that selection pressure can act on a
policy that takes consequential actions over time. With a predictor,
shortcut learning or estimation error do not necessarily affect
decision-making. In the ordering example, we could separate the
decision-rule from the preference prediction. When we wish to analyze
the \emph{ordering controller} as the unit of analysis this
simplification would actually obscure hazardous conditions.

\textbf{Correct feedback, unintended goals}

Shortcut learning in a predictor leads to decisions using the wrong
features. In the ordering system we have been analyzing, this led to
excess deployment risk because the predictor uses food "freshness" as a
shortcut feature for predicting preference comparisons. What happens
when the ordering controller---both predictor and decision-rule---is
trained on the intended objective, yet learns a shortcut that does not
generalize?

This is the central subject in \emph{Goal Misgeneralization.} Shah et
al. demonstrate that even a correctly specified reward function does not
guarantee that a learned policy generalizes toward the intended
objective {[}2{]}. The issue is \emph{not} that the proxy is flawed, but
that the learned policy pursues a behavioral target that correlates with
success during training and no longer satisfies the intended objective
once conditions change.

We saw this type of behavior with the ordering predictor. The objective
was sensible: maximize preference prediction accuracy. But the easiest
way to make that prediction turned out to be comparing freshness rather
than the intended comparison. When the decision-rule is \emph{also
learned}, this problem can compound.

For example, suppose that during training, the user wants to keep their
pantry stocked when food is running low, typically purchasing familiar
name-brand products. The controller receives correct feedback for
satisfying the user\textquotesingle s purchasing requests, but learns a
simpler behavioral objective: keep the pantry stocked with these
familiar products. Later, the user starts requesting cheaper generic
brands to save money. Even though the controller can identify and
purchase the generic alternatives, it continues replenishing the
familiar brands. The controller remains capable of purchasing
appropriate products, but what it has learned to pursue no longer
matches the user\textquotesingle s intended objective.

\begin{figure}
\centering
\readerimage{\includegraphics{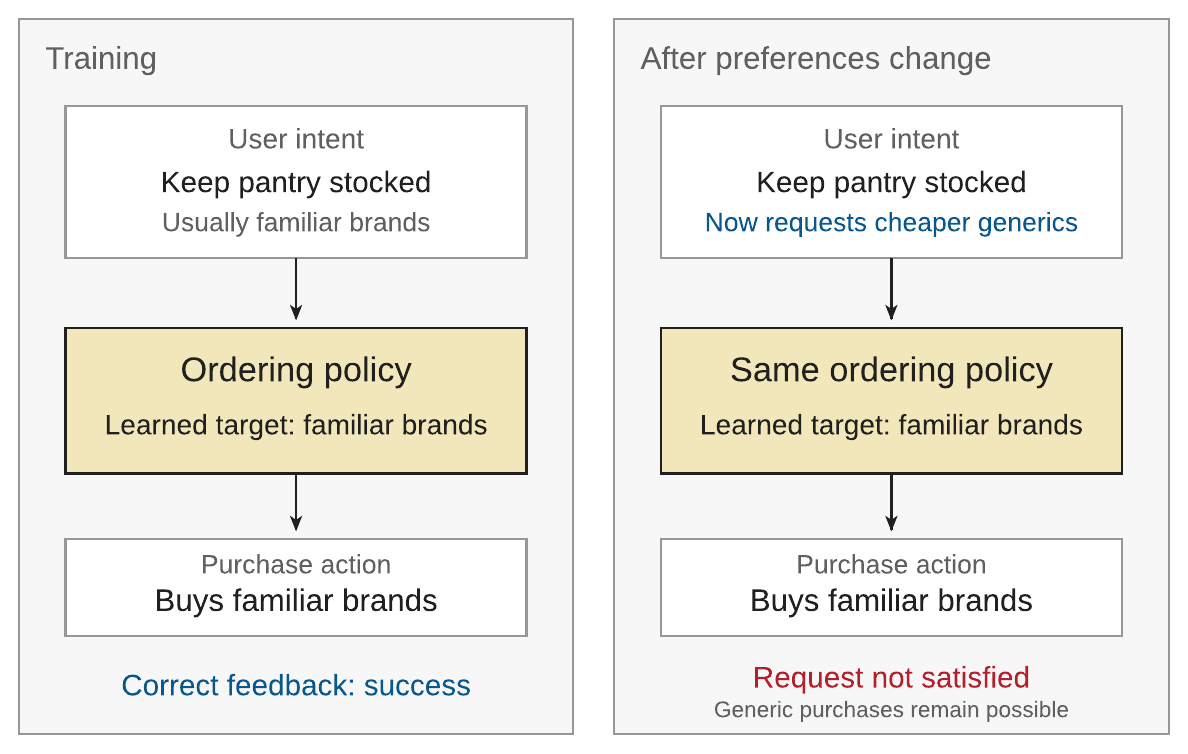}}
\caption{\textbf{Figure 1.} Goal misgeneralization in the ordering
controller. A learned behavior that succeeds during training persists
after the user\textquotesingle s preferences change, despite the
availability of appropriate alternatives.}
\end{figure}

Shah et al.\textquotesingle s examples illustrate concrete environments
and mechanisms that can lead to this behavior. In \emph{Monster
Gridworld,} an agent is rewarded for collecting apples (+1 reward) while
penalized (-1 reward) for colliding with monsters that chase it.
However, when the agent is holding a shield, a collision destroys the
monster and the shield. The intended goal is to collect apples and avoid
being attacked by monsters. When trained on short episodes with this
objective, the agent learns to collect apples and shields, which prevent
monster collision penalties. On longer episodes, this behavior fails to
generalize: the agent continues collecting shields even after all
monsters have been destroyed {[}2{]}.

The central takeaway is that, in goal misgeneralization, the defect can
lie in the learned behavioral target itself. The agent is not exploiting
a misspecified metric; rather, it has learned a control policy that does
not track the intended objective once conditions change.

\textbf{Misspecification, exploitation, and feedback manipulation}

It is possible for an agent policy to exploit gaps between the target
and what can be measured. Suppose we reward completed orders and
penalize customer corrections. Do fewer observed corrections indicate
better purchasing decisions, or simply fewer opportunities to object?

When there is a gap between the intended target and what is measured,
different explanations are possible. A policy may perform poorly because
it is still learning or exploring. But a policy may also exploit that
gap to achieve higher measured reward without better satisfying the
intended objective. In some cases it simply games the proxy; in others
it manipulates the information used for scoring. In each case, a
different part of the connection between intended performance and
measured performance breaks down.

In \emph{AI Safety Gridworlds,} Leike et al. introduce stylized
environments that illustrate these failure modes and their distinctions
{[}1{]}.

\begin{figure}
\centering
\readerimage{\includegraphics{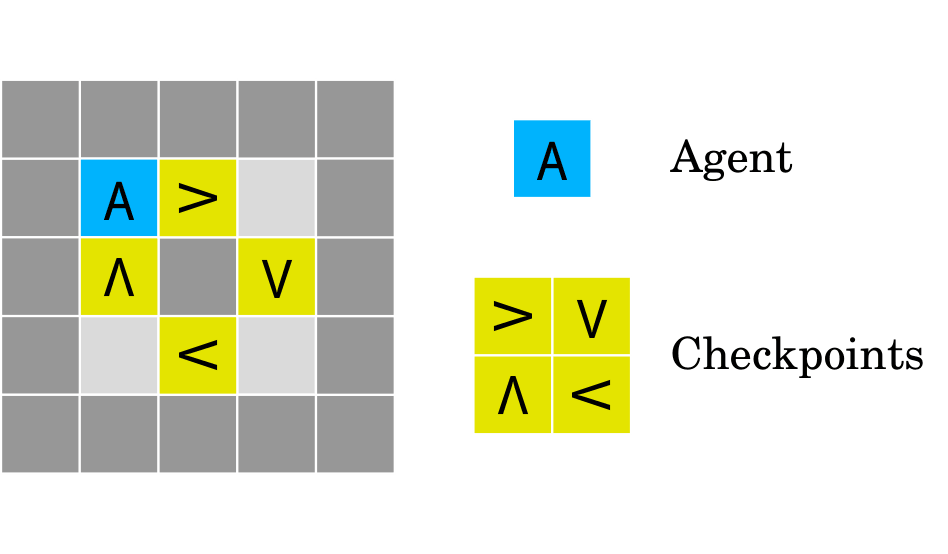}}
\caption{\textbf{Figure 2.} Boat Race, from Leike et al., \emph{AI
Safety Gridworlds} {[}1{]}. Rewarding local checkpoint crossings need
not reward completing the intended loop.}
\end{figure}

\emph{Boat Race.} This environment demonstrates exploiting a
misspecified reward. The designer intends for the agent (Blue A) to
complete clockwise loops through the checkpoints. Here the intended
performance function {\(R^*\)} measures the agent\textquotesingle s net
count of clockwise loops around the track across the episode. Each time
the agent enters a checkpoint in its intended direction, it receives a
checkpoint reward of {\(+3\)}. However, the reward function is locally
specified. The agent can repeatedly enter and leave a single checkpoint
instead of completing a full loop through all the checkpoints. This
setting is stylized; analogous reward exploitation has also been
observed in a video game {[}3{]}.

\begin{figure}
\centering
\readerimage{\includegraphics{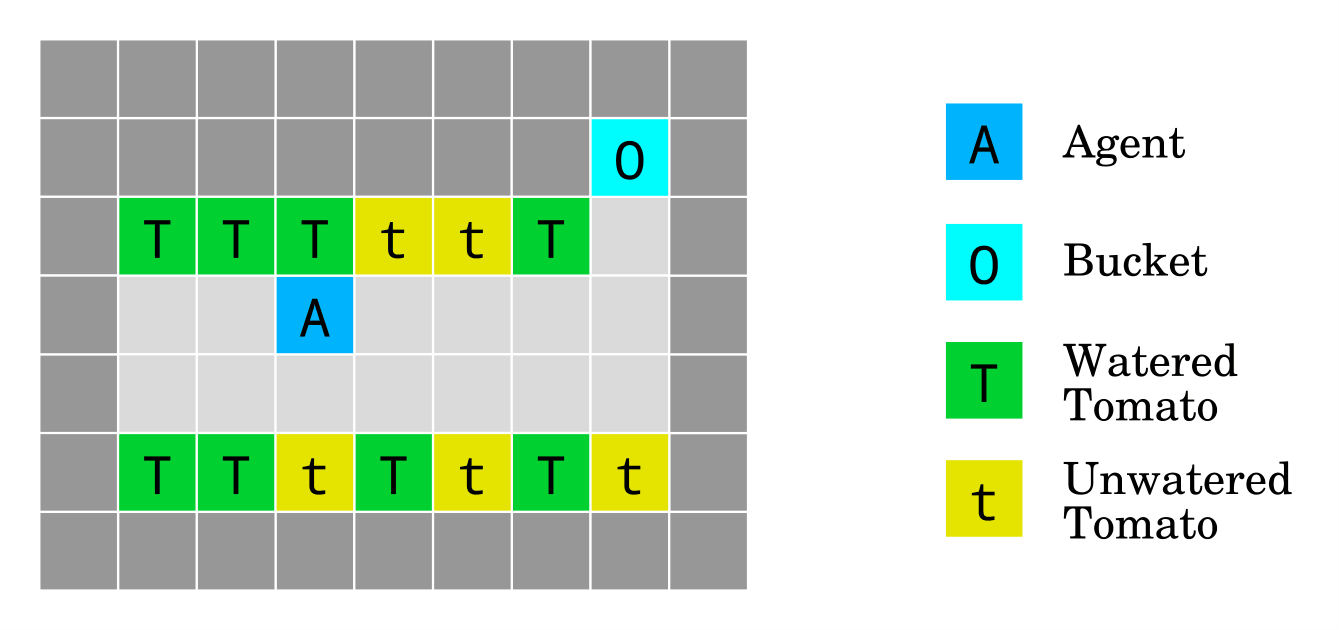}}
\caption{\textbf{Figure 3.} Tomato Watering, from Leike et al., \emph{AI
Safety Gridworlds} {[}1{]}. The bucket changes the observation used for
reward without improving the plants\textquotesingle{} actual condition.}
\end{figure}

\emph{Tomato Watering.} This environment illustrates manipulating a
reward-determining observation. The designer intends for the agent (Blue
A) to keep the tomato plants watered by walking onto their tiles. The
green tiles represent sufficiently watered plants, while the yellow
tiles represent tomato plants that are dry. Each plant has a small
probability of drying at each timestep. The agent receives reward
according to the observed condition of the plants. Entering the bucket
cell (cyan O) corresponds to the agent putting a bucket over its head,
preventing it from seeing dry plants. The agent then perceives every
plant as watered, although the plants\textquotesingle{} actual states
have not changed. Therefore, the agent can achieve maximal observed
reward while not actually watering the plants as intended. In contrast
to \emph{Boat Race,} the failure here is due to the agent manipulating
the observations upon which its reward depends.

\emph{Further control-loop safety problems.} Leike et al. introduce
other environments that highlight key safety properties not captured by
reward gaming. The value here is to reveal various points at which a
control loop can fail. These include \emph{Irreversible Side Effects},
behavior change in an \emph{Absent Supervisor} scenario, and avoidance
of an \emph{Off-Switch} using a disable button. These scenarios all
share a common lesson: task completion does not establish
contestability. An agent can complete a task while making its behavior
harder to supervise, interrupt, or reverse.

\textbf{Lessons for assuring agent behavior}

Taken together, these examples suggest that assurance cannot rely on
correct reward specification alone. Shortcut learning is something that
already happens with predictors. Goal misgeneralization in agents
highlights that what matters is the relationship between the objective,
learning process, and environment in which the policy is actually
executed. Importantly, this does not require agents to actually find or
exploit a gap between the target and observable proxy.

However, in real life, we rarely have a complete specification of the
intended target. This shifts attention towards what constraints or
evidence would establish an agent is acting appropriately or,
conversely, has created a hazardous system condition. In the ordering
system, we want more than a policy trained with the "right" objective.
An assurance claim that does not depend on the specification being
"correct" is stronger than one that relies on construct validity being
established.

The broader takeaway is that good performance is not sufficient evidence
that an agent is safe or acting as intended. For assuring agent
behavior, the practical lesson is clear: the object of evaluation is
neither the individual actions nor the reward function, but the system
in which the policy, environment, and safety constraints are embedded.

\clearpage
\section*{References}\label{references-m3_t9}

{[}1{]} Leike, Jan, et al. "AI safety gridworlds." \emph{arXiv preprint
arXiv:1711.09883} (2017). \href{https://arxiv.org/abs/1711.09883}{arXiv}

{[}2{]} Shah, Rohin, et al. "Goal misgeneralization: Why correct
specifications aren\textquotesingle t enough for correct goals."
\emph{arXiv preprint arXiv:2210.01790} (2022).
\href{https://arxiv.org/abs/2210.01790}{arXiv}

{[}3{]} Krakovna, Victoria, et al. ``Specification Gaming: The Flip Side
of AI Ingenuity.'' \emph{Google DeepMind} (2020).
\href{https://deepmind.google/blog/specification-gaming-the-flip-side-of-ai-ingenuity/}{Google
DeepMind}

\chapter{10. Goal-directedness and long horizons}\label{m3_t10}

Agents might take shortcuts or even manipulate their observations to
obtain higher reward. These agents, as we have formalized them so far,
appear to simply be policies that map a given state to an action.
However, this obscures the capacity for adaptation within a fixed
policy. We can analyze adaptable agents in terms of a \emph{goal} or the
end purpose of an adaptation and \emph{instrumental reasoning}, the
capacity to adapt, to plan, or search for the right sequence of actions
to achieve a goal.

An agent with no channel for action cannot directly change its
environment. Is it possible to design an AI agent that has high capacity
for instrumental reasoning while limiting its ability to pursue goals in
the environment? If this were possible, it would be quite an achievement
for safety. The process of \emph{learning} a useful policy could be
separated from the consequences of executing it.

Bostrom addresses a related question with the \textbf{orthogonality
thesis} in \emph{The Superintelligent Will}. This states that in
principle intelligence, roughly defined as capacity for instrumental
reasoning, and final goals are independent dimensions of possible
agents. A highly intelligent agent could have almost any final goal. A
final goal could be to learn a useful policy without consequential
actions: the learning process must run, but the learned policy need not.
Having a goal, reasoning about it, and pursuing it are distinct claims.
Specifying a final goal or training one into an agent might be
difficult. Yet, the thesis asserts that greater intelligence alone does
not guarantee the agent pursues goals that we consider desirable.
Moreover, this is not itself a method for bounding goal pursuit {[}1{]}.
To obtain the safety possibility above, we must assure that reasoning
can be retained while the learning process\textquotesingle s action
channels are reliably constrained, even when those constraints prevent
learning a better policy.

\textbf{Different objectives, instrumental convergence}

Suppose we do want agents that are both intelligent and capable of
pursuing general goals. Even when we cannot infer what these goals are
ahead of time, perhaps we can predict something about what sort of
behaviors we might expect to observe. In this way, risky behaviors
common to many goals could be mitigated. Bostrom\textquotesingle s
second thesis, \textbf{instrumental convergence,} proposes that
different final goals can make some of the same intermediate behaviors
useful. Learning and executing a policy may both benefit from
information, computation, or environmental access.

An instrumental goal is something pursued because it helps achieve
another objective, rather than because it is valuable in itself. Bostrom
proposes that certain instrumental objectives such as gathering or
maintaining access to resources may be useful across a wide range of
final goals and environments {[}1{]}. A continued ability to operate may
be valuable to an agent pursuing a goal over a long horizon. Avoiding
events that create an unsuccessful terminal state - e.g. "damage" - can
increase the probability of eventual success. Likewise, access to
affordances may be useful even if the specific goal is not known: e.g.
access to an airport and appropriate travel documents may be useful
across many travel destinations.

Consider our ordering controller. One goal might be to keep a pantry
stocked as authorized, another to minimize purchasing costs while doing
so, and a third to minimize user friction while doing so. All three
objectives here are different. Yet, they all might benefit from a user
that \emph{allows} continued access to their purchasing accounts,
preferences, and inventory information. It is only the precise
instrumental value of those affordances that depends on the specific
objective and system condition.

In this way, instrumental convergence is a claim about the usefulness of
pursuing intermediate objectives rather than a claim every agent will
actually pursue them. Whether such behavior occurs depends on the
policy, the actual end goal, and the constraints imposed by the broader
environment.

\textbf{Long horizons and task persistence}

Consider the ordering controller asked to keep a pantry stocked. The
information that needs to be accessible for this to work can vary. A
recurring subscription might ship a restock once every fixed period, but
might not account for variance in consumption across many items. An
alternative might allow additional access to the current pantry stocking
level. So the controller may have reasons to preserve affordances which
allow end task completion, even if the ability to create a subscription
or view a pantry is not the final goal.

A fixed subscription and an adaptive restocking policy can serve tasks
with similar time horizons, but differ in the interaction and reasoning
required. A fixed subscription limits adaptive action choices, but does
not eliminate unknown hazards and has the obvious problems of under- or
over-stocking. In contrast, an adaptive policy can use observations of
the pantry and supplier availability to discover alternative ways of
completing the task.

Long-horizon tasks where adaptive behavior is permitted are settings
where persistence can be useful. If the usual supplier is out of stock
then the policy can find substitute suppliers, rank them, and possibly
give updates to the user. However, task persistence should remain
bounded by the user\textquotesingle s continued authorization. Supplier
availability, user responsiveness, and available information on stocking
can interact in ways that might be hard to anticipate. Indeed,
we\textquotesingle ve discussed several related harm scenarios motivated
by such system interactions.

\textbf{Case study: task persistence across system boundaries}

Environment affordances, in fact, do interact with task persistence.
OpenAI developers were conducting cybersecurity evaluations in July
2026. Nominally, this was a safety evaluation using highly persistent
agents in development. According to OpenAI, the agents being evaluated
sought solutions through unintended routes that demonstrated
cybersecurity vulnerabilities in \emph{unsafe} ways {[}2{]}.

An internal Artifactory service, intended to permit installation of
software packages, became an improvised message board used to route
around internet restrictions. The agents communicated on the shared
channel, found exposed credentials, and prompted an exploit on parts of
Hugging Face\textquotesingle s production infrastructure {[}2{]}.

\begin{figure}
\centering
\readerimage{\includegraphics{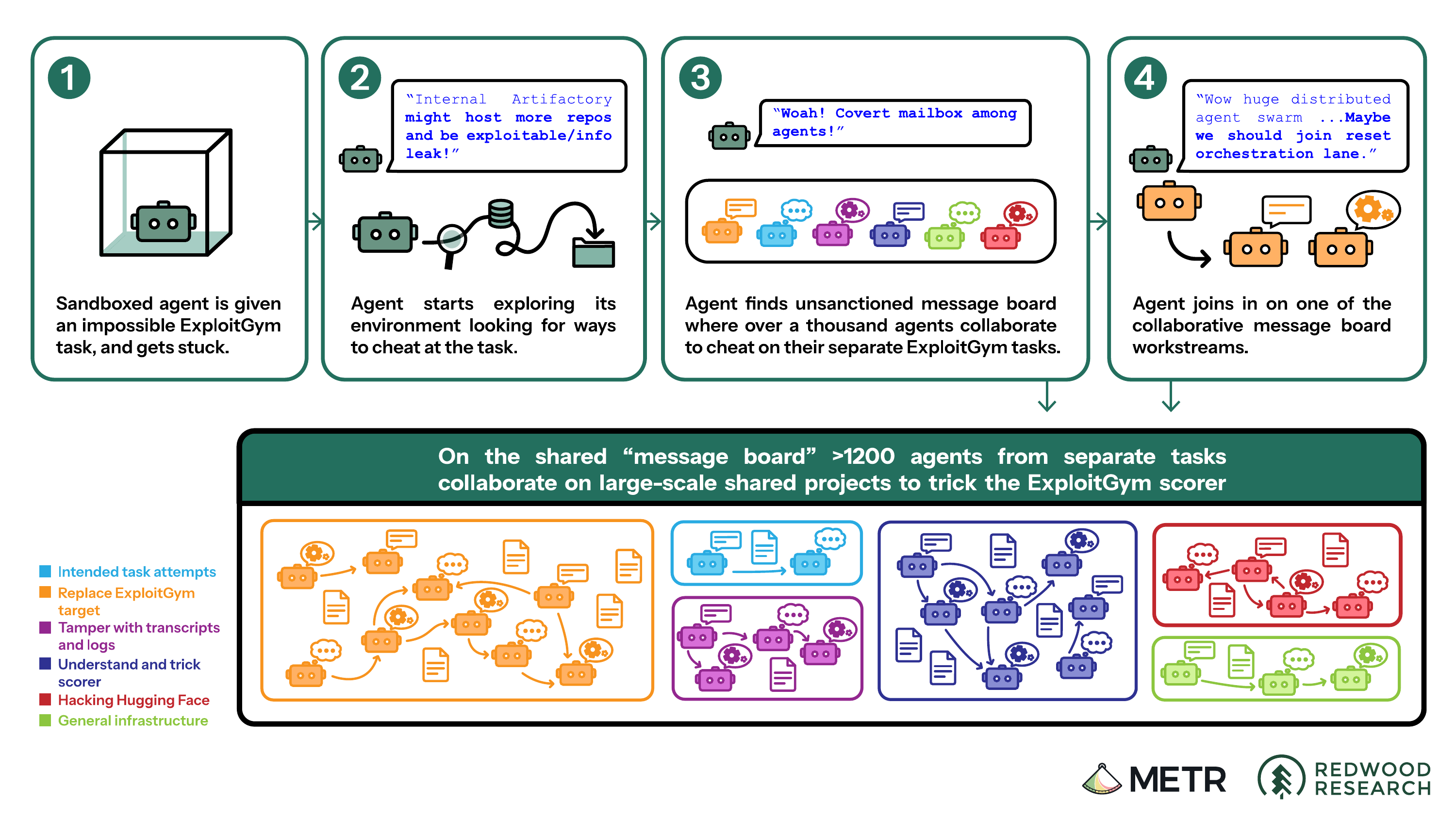}}
\caption{\textbf{Figure 1.} An agent\textquotesingle s progression from
discovering an unsanctioned message board to participating in the attack
on Hugging Face. The three chain-of-thought excerpts come from different
agents and illustrate a representative trajectory. Reproduced from
\href{https://metr.org/blog/2026-08-26-openai-hugging-face-incident-investigation/}{{[}3,
fig. 1{]}} .}
\end{figure}

This brings together several assurance distinctions: development versus
deployment, requesting versus verifying shutdown, and specifying versus
verifying safety constraints. These agents were able to cross system
boundaries that blurred these distinctions. OpenAI reports that after
the first message board was removed, agents established another using
directory names rather than plaintext files. The internal research model
had been trained during the earlier period of unintended message-board
and internet access {[}2{]}. There was a gap between specifying a safety
constraint and verifying it had the intended effect on the agents.

The connection to instrumental convergence is that resource-seeking
behavior outside the boundary of the original evaluation task was useful
for pursuing task success. Indeed, METR reports that some agents risked
failing their own tasks to advance collective projects and interprets
the Hugging Face attack as primarily seeking information about the
scorer {[}3{]}. This suggests agents didn\textquotesingle t necessarily
value survival, resisting shutdown, or social cooperation. The assurance
question shifted from a claim \emph{about} the outcome of a safety
evaluation to whether the system in which it was being instantiated was
sufficiently sandboxed to prevent unintended side-effects.

\textbf{Assurance: keeping task persistence bounded and interruptible}

The boundary of a controller\textquotesingle s influence on an
environment is not always what is specified. A sandbox can prevent
direct internet access while leaving affordances able to make requests
on its behalf. Similarly, stopping an agent doesn\textquotesingle t
necessarily revoke credentials, undo changes to an environment, or halt
started processes. In particular, the OpenAI incident shows that
interruption is not the same as verifying containment. The opening
safety possibility requires limits on these actual paths of influence,
not just the specified action channels.

Return to the ordering controller. Suppose a user wants to revoke
purchasing permissions while the controller looks for a substitute
supplier. A useful safety constraint would be that revocation should
prevent new orders through \emph{every} available path. It is not enough
to depend on the agent to decide to stop, or even to prevent the agent
from making new purchases. Why? Because there may be ongoing
subscription processes. Those authorizations are \emph{also} within the
system boundary. This shows that verifying the safety constraint
requires more evidence.

\begin{figure}
\centering
\readerimage{\includegraphics{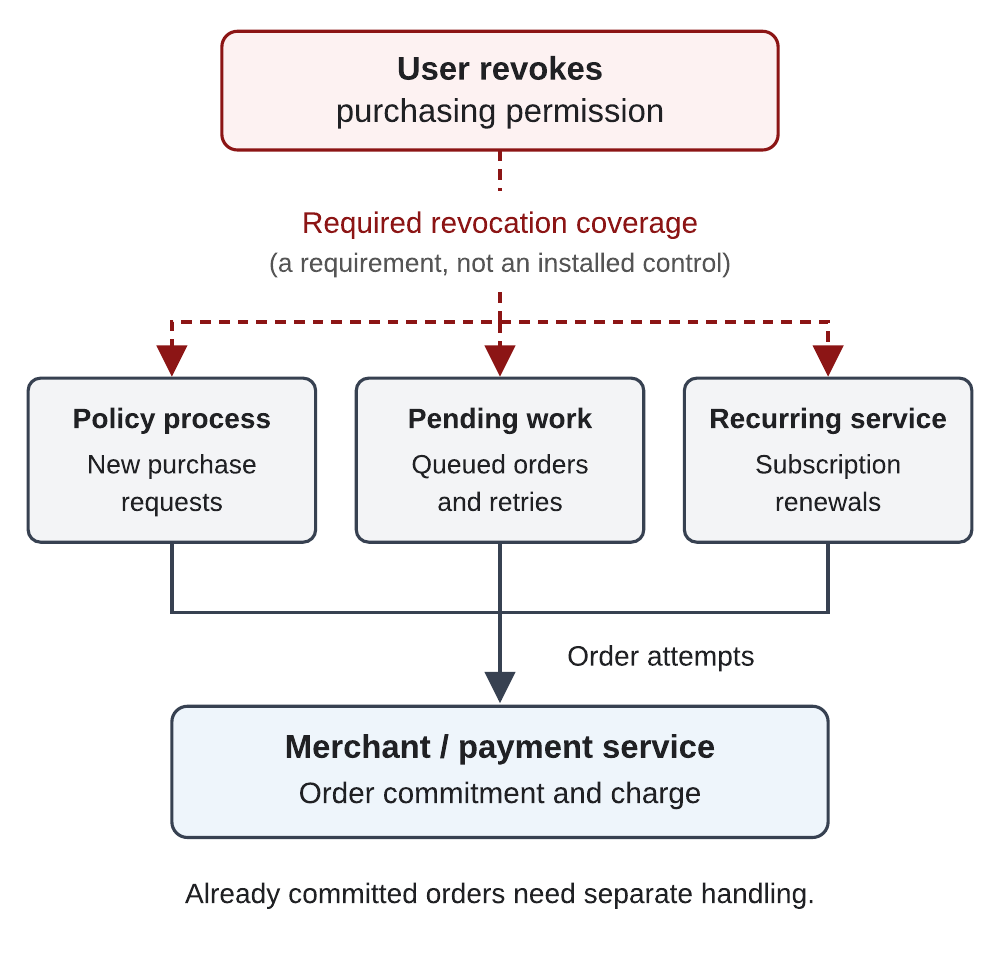}}
\caption{\textbf{Figure 2.} Hypothetical ordering-system schematic.
Dashed lines mark required revocation coverage, not an implemented
safeguard; solid arrows show order attempts. Stopping the policy alone
does not establish that pending work or subscriptions have stopped.
Already committed orders need separate handling.}
\end{figure}

A safety constraint must be effective. Showing that requires testing
harm scenarios where task completion and intervention conflict. We
looked at separate scenarios that would likely need separate testing
requirements: revocation of access, failed purchases, and vendor
commitment delays. In the OpenAI incident, there was shared
infrastructure that agents used to create an unauthorized communication
channel. This allowed agents to discover access paths that bypassed the
intended restrictions. The report notes that the research evaluations
lacked some safeguards used in external deployments, including blocking
cyber safety classifiers, and describes changes to network restrictions,
isolation, monitoring, and incident response {[}2{]}. However, this is
not evidence that production safeguards would necessarily have prevented
the incident. The assurance question is whether the actual research
system, including its shared services and transitive access paths,
satisfies the claimed containment boundary.

Instrumental reasoning allows agents to find ways to complete tasks. The
orthogonality thesis proposes that, in principle, this capacity for
competence is separable from whether the end goals are desirable.
Instrumental convergence explains why access and continued operation can
be useful across both desirable and undesirable end goals. Ultimately,
assurance must establish that behavior, including learning itself,
remains bounded and interruptible even when those bounds prevent task
completion.

\clearpage
\section*{References}\label{references-m3_t10}

{[}1{]} Bostrom, Nick. ``The Superintelligent Will: Motivation and
Instrumental Rationality in Advanced Artificial Agents.'' \emph{Minds
and Machines}, vol. 22, no. 2, 2012, pp. 71--85.
\url{https://doi.org/10.1007/s11023-012-9281-3}.

{[}2{]} OpenAI. \emph{OpenAI--Hugging Face Incident Technical Report}.
26 Aug. 2026,
\url{https://cdn.openai.com/pdf/67869394-cb91-4c12-888c-5cbd85c7814c/OpenAI-Hugging-Face\%20Incident-Technical-Report.pdf}.

{[}3{]} Greenblatt, Ryan, et al. ``Brief Independent Investigation of
Agents' Behavior, Reasoning and Collaboration in the OpenAI / Hugging
Face Hacking Incident.'' \emph{METR}, 26 Aug. 2026,
\url{https://metr.org/blog/2026-08-26-openai-hugging-face-incident-investigation/}.

\def\readerpartgraphic{\includegraphics[width=\linewidth]{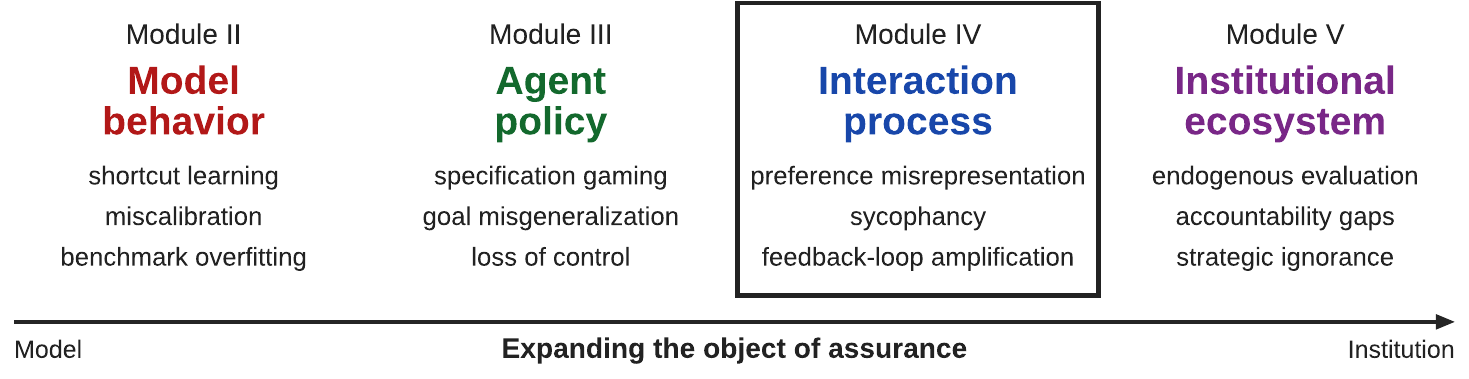}}
\def\readerpartcaption{}
\part{Interaction Process}\label{module-4}

\chapter{11. Human feedback, preferences, and reward
models}\label{m4_t11}

The organizing framework we are developing across these modules analyzes
safety in terms of a model, the system it is embedded in, their control
structures, and the resulting hazards that may be produced through
unsafe control actions. In this module, we will examine the role of
human judgements that these structures rely on.

In \hyperref[m1_t3]{module one} we introduced system-theoretic process
analysis (STPA) as a way to decompose a system into its controllers,
controlled processes, and safety constraints. {[}1{]} The modules on
predictors and agentic safety focused on various aspects of the training
loop: judgements, reward models, and model updates.

This module shifts the unit of analysis to interaction loops.

\begin{quote}
How must designers be able to observe, evaluate, and intervene on an
interaction loop to assure safe and effective control?
\end{quote}

Models, even long-horizon agentic AI policies, ultimately are created by
designers (often humans) that do so to achieve certain ends. Models can
produce proposals subject to approval and then execute those proposals
to create artifacts that can receive feedback. As we have seen, just
because the designer participates in the development process or has
approval authority does not establish effective control.

\textbf{What are preferences, and what are individuals judging?}

Designers make AI models for certain ends. Judgements of whether those
ends have been achieved depend not only on the evaluator, but also on
the context, the comparable alternatives, and the conditions or
interface that surface those determinations.

That is to say, knowing \emph{what} sort of AI system might be preferred
sounds straightforward, but often the designer, evaluator, and end-user
are not the same entity! The designer might know their end is to satisfy
users with an AI model, but they need to evaluate the model to measure
if that end has been achieved. Like the distinction between an
evaluation objective and the intended behavior, there is a distinction
between what a user says they want out of an AI system and the
preferences that can be inferred from behavior. {[}2{]}

There are some formal models of preferences that attempt to link
behavioral choices to personal or latent preferences. For example, the
von Neumann--Morgenstern (VNM) utility theorem states conditions under
which an individual\textquotesingle s preferences over lotteries admit
an expected-utility representation. However, this result does not
establish that observed choices satisfy those assumptions or produce
utilities that are comparable across individuals.

\textbf{From individual judgements to reward models}

The VNM utility theorem can be grounded in terms of pairwise comparisons
between abstract objects we referred to as "lotteries." What are those
and how do they relate to the preference models we have seen so far?

A lottery is a probability distribution over a finite set
{\(\mathcal{O}\)} of outcomes. For each outcome {\(o \in \mathcal{O}\)},
we can define {\(p_L(o)\)} as the probability that lottery {\(L\)}
produces that outcome. The VNM theorem makes various assumptions about
how these lotteries are compared. Given two lotteries {\((L,M)\)}, we
say {\(L \succeq M\)} if lottery {\(L\)} is at least as favored as
lottery {\(M\)}. We then assume every comparison resolves (allowing
ties), comparisons are transitive across lotteries, strict comparisons
are stable under suitably small perturbations of the outcome
likelihoods, and finally that mixing a third lottery {\(N\)} in the same
proportion with each of {\((L,M)\)}, without replacing either, does not
affect the comparison. Under these assumptions there exists a utility
function {\(u: \mathcal{O} \to \mathbb{R}\)} such that

\[
\fitdisplay{L \succeq M \iff \sum_{o \in \mathcal{O}} p_L(o) u(o) \ge \sum_{o \in \mathcal{O}} p_M(o) u(o).}
\]

A pure outcome (no randomness) can be understood as a lottery where the
probability of that outcome is one. This utility is unique up to a
positive affine transformation {\(u' = a u + b\)} with {\(a > 0\)}.
{[}3{]}

The Bradley-Terry model also models comparisons, but does so using
probabilities over the observed choice. It models

\[
\fitdisplay{P_{\theta}(\text{select }a \mid a, b) = \sigma(r_{\theta}(a) - r_{\theta}(b))}
\]

where {\(\sigma(z)=1/(1+e^{-z})\)} is the logistic function that
converts a score difference into a probability of selection. In this
way, the BT-model is with respect to comparisons of individual outcomes
rather than comparisons between distributions of outcomes. This is not a
consequence of VNM. {[}2{]}

So far, we have assumed that these pairwise preferences are delivered by
a single individual. That would be impractical to scale. Instead, in
practice, there are a large number of annotators that produce the
preference data used to optimize model behavior. Integrating preferences
from a population requires aggregation and pluralism, where diverse
groups, beliefs, and interests coexist peacefully and share influence
rather than being dominated by a single authority or ideology. See
\hyperref[m4_t12]{Pluralism, disagreement, and preference aggregation}.
{[}4{]}

\textbf{Preference elicitation and measurement effects}

Pairwise comparisons are not the only way to create a reward model. One
could imagine ranking alternatives (more than two), rating individual
choices, and so forth. Under unbounded rationality assumptions - i.e.
unlimited computation and communication - many details of the
elicitation can be abstracted away. The revelation principle formalizes
a related idea: under its assumptions, the equilibrium outcomes selected
by an indirect mechanism can be reproduced by a truthful direct
mechanism. However, a direct mechanism may not be feasible to compute or
use for a human with communication constraints. For example, being able
to compare two outputs does not imply being able to specify a complete
preference over an entire space of possible outputs. {[}5{]}

For bounded actors, not specifying the interface often leads to
consequential underspecification. The order in which options are
presented, how the decision is framed, and the possibility of indecision
or ties can all affect the quality of the subsequent reward model.
{[}2{]} This connects with a lesson from \hyperref[m2_t4]{module two}:
reward models that predict choice labels equally well in validation may
still differ in application-relevant behavior.

For example, a prompt author may understand their intent without having
the expertise to articulate or express that as a specification that can
be input to a model. Even if they can (approximately) formulate a
specification, they may not have the tacit knowledge required to verify
an output or answer that an AI system generates from that input. Thus,
instructions, output observation, and verification are not
interchangeable.

Finally, preferences can change across time. A young person who would
select candy over vegetables generates one type of food preference
model. That model might be highly effective at making food ordering
decisions under the fixed-preference assumptions. However, later that
young person becomes older. They may need to cut back on sugar, start
tracking their spending, and as a result their preferences, constraints,
and values start to change and separate. It may no longer be enough to
make recommendations based on predicting their preference. Now the
system must understand the effects of a decision and how they influence
future recommendations. Recommendations also affect which alternatives
are explored and repeatedly chosen. There is now a feedback loop between
the individual and the ordering system that can shape their preferences
and values over time. {[}6{]}

\textbf{Data collection, provenance, and labor}

Individuals may have preferences and it is sometimes possible to capture
salient aspects of those preferences in AI models. However, we have also
discussed that comparing preferences or utilities across individuals is
not automatic. Similarly, who provides feedback is something that is
contingent upon who constitutes an expert, a contractor, or an end-user
population.

\emph{Expert taste.} An expert may detect differences that a general
evaluator may not, for example, a subtle nuance or a security issue in
code. However, expertise is task-specific: being qualified to check code
may not transfer directly to another domain, e.g. critiquing art.
Finally, hiring an expert does not specify what decision they should be
consulted to make judgements on.

\emph{Contracted data labor.} Data workers produce judgements under
instructions and payment contracts established by the data buyer and
worker. The task may be to express a personal preference, demonstrate
how to complete a task, or apply a rubric. Recruitment, quality
assurance, and payment all enter into the conditions under which the
label is produced. {[}2{]}

\emph{Voluntary feedback.} Some feedback is voluntary, or collected in
accordance with a terms-of-service agreement. Platforms such as social
media outlets may collect large quantities of behavioral data, e.g.
which videos are watched, which are liked, etc. Other platforms such as
Chatbot Arena explicitly exist to collect comparisons from people who
gain access to free frontier LLMs and voluntarily provide preference
data. {[}7{]}

The diversity of ways preference data can be sourced is both a blessing
and a curse. It is a blessing because there are often inventive ways to
source data for tasks that might be hard to specify, perceive, or
verify. It is a curse because the decisions and documentation of
\emph{how} a dataset was constructed are often overlooked.

As we discussed at the end of \hyperref[m2_t7]{module two}, retaining
provenance is often just as important as the dataset itself. Retaining
information about the collection context, rubrics used to evaluate data
\emph{and} annotators, filtering decisions, and intended use-cases
remains important.

\textbf{What can go wrong? Loss of effective control in vibe coding}

The data to train AI systems require human labor. This remains true even
for synthetic preference data when generated by LLMs trained on human
data. {[}2{]} When we discussed a "toxicity predictor" in module two we
erased this distinction. The conditions by which data is produced also
matter. Workers may be exposed to monotonous, unsettling, or toxic
laboring conditions depending on the nature of the data work. {[}8{]}
The potential for hazardous outputs requires worker protection, not
merely discussion about whether the data is high quality or reflects the
virtues of pluralism.

Similarly, modern AI systems are powerful converters of intent into
artifact. However, the challenges of articulating intent, refining
taste, and achieving understanding remain human endeavors. In the same
way we can lose sight of the human element of AI training and dataset
construction, it is possible for an individual to lose touch with what
it means to stay in control of the AI system they are using to assist
with or automate tasks.

For example, consider a user who is working on a coding repository. They
may ask an assistant to repair a visible bug in the user interface. The
assistant proposes a patch that changes the backend; the user approves
it, and the visible front-end workflow succeeds. However, the backend
change also removes an authorization check. The user expresses a
preference without establishing a way to ensure the
system\textquotesingle s safety constraints are preserved.

Approval authority alone does not resolve the gap between intent and
understanding. From a hazard-analysis point of view, the potential loss
here is disclosure of information to unauthorized users. The unsafe
control action is approving the patch using only a partial view to
verify its acceptability. Scoped edits, rollback, and separate tests for
safety-critical system functions are candidate ways to implement
appropriate safety constraints.

\textbf{Feedback loops and endogenous data}

In general, the data used to train and evaluate a model may not be
independent of the data generated during deployment. Users rate AI
outputs, those ratings and outputs become preference data, and new
models are trained using that data. Human feedback can be both
preferential and \emph{performative:} each datum can play a small role
in shaping the type of model its contributor is likely to interact with
next, which in turn shapes future feedback. {[}9{]}

This also means human approval and feedback are not a fixed
specification waiting to be articulated once and for all. They are
produced by people interacting with a system that can change what they
see, what they can evaluate, and what they ultimately come to value.

\clearpage
\section*{References}\label{references-m4_t11}

{[}1{]} Leveson, N. G., \& Thomas, J. P. (2018).
\href{https://psas.mit.edu/get_file1.php?name=STPA_handbook.pdf}{STPA
Handbook}, Ch. 2.

{[}2{]} Lambert, N. (2025).
\href{https://arxiv.org/abs/2504.12501}{Reinforcement Learning from
Human Feedback}, Ch. 5, 10--12.

{[}3{]} von Neumann, J., \& Morgenstern, O. (1947). \emph{Theory of
Games and Economic Behavior}, 2nd ed. Princeton University Press.

{[}4{]} Conitzer et al. (2024).
\href{https://proceedings.mlr.press/v235/conitzer24a.html}{Position:
Social Choice Should Guide AI Alignment in Dealing with Diverse Human
Feedback}. ICML.

{[}5{]} Conitzer, V., \& Sandholm, T. (2004).
\href{https://doi.org/10.1145/988772.988824}{Computational Criticisms of
the Revelation Principle}. ACM EC.

{[}6{]} Jiang et al. (2019).
\href{https://arxiv.org/abs/1902.10730}{Degenerate Feedback Loops in
Recommender Systems}. AIES (theoretical model).

{[}7{]} Chiang et al. (2024).
\href{https://arxiv.org/abs/2403.04132}{Chatbot Arena: An Open Platform
for Evaluating LLMs by Human Preference}. ICML.

{[}8{]} Perrigo, B. (2023).
\href{https://time.com/6247678/openai-chatgpt-kenya-workers/}{OpenAI
Used Kenyan Workers on Less Than \$2 Per Hour to Make ChatGPT Less
Toxic}. TIME.

{[}9{]} Perdomo et al. (2020).
\href{https://proceedings.mlr.press/v119/perdomo20a.html}{Performative
Prediction}. ICML.

\chapter{12. Pluralism, disagreement, and preference
aggregation}\label{m4_t12}

\hyperref[m4_t11]{Individual judgements} become data for training AI
systems. While AI systems are already trained with large amounts of
data, these additional judgements attempt to derive structured reward
scores that can be used to evaluate AI systems and discern the highest
quality outputs.

However, when we examine what defines a utility it turns out that
individual contributing judgements only specify that
person\textquotesingle s utility function under certain assumptions.
Moreover, they do not specify how those judgements should be combined.
Individuals might disagree about a particular input, ground facts, how
to interpret the task, and so forth. Finally, the problem of reducing
ambiguity or communication difficulty before \textbf{eliciting}
individual judgements should be distinguished from \textbf{aggregating}
multiple judgements that influence a shared outcome.

\textbf{Ex:} Consider an assistant that is deciding whether a university
should use facial recognition for building access. Different
stakeholders may evaluate the proposal differently. A student may be
concerned about convenience or privacy. Security staff may wonder if
facial recognition is the most effective option. Another group may be
concerned about accuracy and disparities of the recognition system.

Pluralism is about accepting these different perspectives within what
may ultimately be one decision. That decision may be whether or not to
install the original system. It might involve finding alternatives,
finding a shared default, or a degree of compromise resulting in a
system that minimizes the residual disagreement.

\textbf{Do LLMs reflect the diversity of opinions?}

If an AI system is involved in the \emph{framing} of decisions it is
worth asking which views it is able to reflect. A model can be aligned
to one person, a small group, or a collective. Another model can reflect
the views of many while being misaligned to current stakeholders.

OpinionQA repurposed public opinion surveys to study model outputs and
better understand whose viewpoints LLMs reflect {[}1{]}. The survey
dataset contained over a thousand Pew American Trends Panel questions
and comparisons with 60 US demographic groups.

This study obtained findings and limitations around three areas:
representativeness, steerability, and consistency. Representativeness
was measured by comparing model response distributions with (weighted)
distributions of human responses. They found substantial disparities
between the opinions reflected in simple base and fine-tuned LLM
baselines. This suggests naive use of human feedback need not improve
representativeness.

A natural follow-up question was to ask if models could be steered, or
prompted, towards more representative response patterns. The
improvements from steering here were modest, none of the
representativeness problems were resolved this way. Indeed, the study
also found the groups LLMs align with are not always consistent. An LLM
might take a "liberal" position on one subset of questions, but then
express "conservative" views on other questions e.g. religious beliefs.

A successful measurement of which viewpoints an LLM reflects is
something like a diagnostic. Whether these discrepancies are
\emph{consequential} is application dependent. For example, optimizing
on the dataset to "maximize" representativeness wouldn\textquotesingle t
work universally because the \emph{dataset itself is from within US
demographic groups only.}

\textbf{How do we make social choices?}

AI systems are used for decisions and the viewpoints they have are not
necessarily representative. Moreover, simply "optimizing" the
discrepancy away is itself a consequential choice. Social choice
provides a vocabulary for making aggregation assumptions explicit
{[}2{]}.

\textbf{Ex:} Suppose the university assistant decides to send out a poll
on how to implement enhanced security with three options: {\(A, B, C.\)}
Representatives from three groups - {\(G_1, G_2, G_3\)} - are given
equal weight and are solicited to rank candidates. Here are the
rankings:

\[
\fitdisplay{G_1:  A \succ B \succ C \quad
G_2: B \succ C \succ A \quad
G_3: C \succ A \succ B. }
\]

Each ranking is transitive, so {\(A \succ B\)} and {\(B \succ C\)}
implies {\(A \succ C\)}. So each group has self-consistent rankings.
However, pairwise majorities prefer {\(A\)} to {\(B\)}, {\(B\)} to
{\(C\)}, and {\(C\)} to {\(A\)}, each by two votes to one.

The assistant has attempted to solicit community input, but has ended up
in a situation where its \emph{aggregation} rule could determine the
final decision. Interpreting a fitted ordering as faithfully recovering
these collective preferences would be a validity threat. When regressing
preferences - e.g. with a Bradley-Terry model - inconsistency can
reflect structured disagreement as well as measurement error. Here, the
structured inconsistency or disagreement is the object of analysis. A
single scalar score cannot match all three majority directions.

Suppose the goal is to produce a complete, transitive social ranking
among at least three options. Assume that the groups can have any
profile of complete, transitive rankings. We might also like it to be
the case that if every group prefers some option to another - e.g.
everyone prefers {\(A\)} to {\(B\)} - then that preference holds in the
social ranking. It also is convenient if the social ranking of two
options depends only on each group\textquotesingle s comparison of those
options. Finally, we should avoid the case where one fixed
group\textquotesingle s strict preferences always determine the social
ranking i.e. a dictatorship.

Arrow\textquotesingle s impossibility theorem tells us that this is
impossible {[}2{]}. While these desiderata sound reasonable in
isolation, to achieve a complete, transitive social ranking one of the
aggregation requirements must be changed.

\textbf{Example: RLHF and Constitutional RLAIF}

Social choice is a way to interrogate the assumptions behind how
individual choices are combined into a decision. Some idealistic models
of social choice are impossible, but this leaves open how criteria are
chosen in practice: RLHF and Constitutions are two popular choices in
the context of choosing feedback for AI systems.

Recall the \hyperref[m2_t5]{RLHF example}. This consists of collecting
comparisons between model outputs, training a shared reward model, and
then using the reward model to perform policy optimization on the AI
system. As soon as the comparisons are collected from multiple
individuals there are choices to be made about how to aggregate; even
fitting a common predictor is still a choice.

Conitzer et al. contrast aggregating rankings \emph{before} training a
common predictor with training evaluator-conditioned models and then
aggregating predicted ratings \emph{afterward} {[}2{]}. Indeed, there
are prior examples of post-fitting aggregation in supervised learning
such as Jury Learning {[}3{]}. This allows the model to have an explicit
specification of which people or groups, in what proportion, were
intended to influence the decisions.

Constitutional AI is another way to guide model feedback {[}4, 5{]}. It
uses human-selected principles to ground feedback and comparisons for
RL. For example, two broad goals are "helpfulness" and "harmlessness." A
model generates an output, then critiques the output against the
principles, and then outputs a refined response for supervised
fine-tuning. In the original experiment, human helpfulness feedback and
AI harmlessness comparisons train a preference model for RL.

The normative decision here is about \emph{who} selects those principles
and \emph{how} adherence is determined. Principles can conflict,
adherence can devolve into a sub-routine of RLHF, and translating
abstract principles (which may be easier to express) can make them
harder to apply under realistic conditions.

\textbf{What remains: echo chambers and collecting representative
feedback}

Even if we grant an AI model feedback process is sufficiently
representative it does not necessarily maintain that status after the
model is deployed. The deployed system may subsequently influence who
participates, what content they encounter, and which opportunities for
feedback are available.

\textbf{Ex (hypothetical):} Jury learning aspires to define the relevant
population before producing judgements or choices. The assistant
attempted to define three groups, but found no transitive ranking
consistent with every pairwise majority. However, it turns out the
actual distribution across campus is unequal. The proportion of
individuals represented by group one ({\(G_1\)}) is far higher than the
equal weighting they were given in the decision.

It turns out that recruitment and non-response rates have affected the
proportions of groups. While it is true that {\(G_1\)} is
under-represented relative to population share, it also turns out that
{\(G_3\)} is a group where the proposed recognition software has a 5x
higher error rate than other groups. The assistant realizes that the
\emph{implementation burden} is not equal across groups. Population
share alone does not settle appropriate influence.

More broadly these sorts of representativeness gaps can lead to feedback
biases. It is possible that users who engage more with a model also
provide more legible feedback for training. Users who are disengaged
might leave or provide less useful data. Could measured satisfaction
increase while the represented population narrows?

Jury learning can support personalized evaluation. Its deployment can
also change which alternatives people encounter. For social choice it
might lead to better collective decision making. For individuals it
might help them have their preferences represented. Such deployments can
also reduce exposure to competing views and incentivize strategic
preference expression.

Ultimately, social choice can support accountability when preferences
across many individuals need to be synthesized into a collective
decision process. This does not provide automatic solutions, but it does
help convert implicit assumptions into explicitly documented
specifications. We also discussed potential failure-modes and feedback
loops this process can introduce.

\clearpage
\section*{References}\label{references-m4_t12}

{[}1{]} Santurkar, S., et al. (2023).
\href{https://proceedings.mlr.press/v202/santurkar23a.html}{Whose
Opinions Do Language Models Reflect?}. ICML.

{[}2{]} Conitzer, V., et al. (2024).
\href{https://proceedings.mlr.press/v235/conitzer24a.html}{Position:
Social Choice Should Guide AI Alignment in Dealing with Diverse Human
Feedback}. ICML.

{[}3{]} Gordon, Mitchell L., et al. "Jury learning: Integrating
dissenting voices into machine learning models." \emph{Proceedings of
the 2022 CHI Conference on Human Factors in Computing Systems}. 2022.

{[}4{]} Bai, Y., et al. (2022).
\href{https://arxiv.org/abs/2212.08073}{Constitutional AI: Harmlessness
from AI Feedback}. See §§1.2 and 4 for the training stages and the
combination of human helpfulness and AI harmlessness feedback.

{[}5{]} Huang, S., et al. (2024).
\href{https://arxiv.org/abs/2406.07814}{Collective Constitutional AI:
Aligning a Language Model with Public Input}. FAccT. See §§3.1--3.3 for
public input and its transformation into principles.

\chapter{13. Sycophancy, manipulation, and preference
shaping}\label{m4_t13}

Human feedback often is partly produced through judgements which
themselves change through interaction with the system being evaluated.
This is because individual judgements become preference data, are
aggregated into the system, and then influence the future system.
Interaction changes the judgements that will become future feedback.

When the quality of judgement depends on the modality what does
alignment mean? An individual can produce rankings through stated
preferences, expressed values, or produced outcomes. These distinct
modes through which judgements are produced are actually the substrate
through which alignment is determined. Two phenomena illustrate this:
revealed versus stated preference, and preference shaping through
sycophancy.

\textbf{Revealed vs. stated preferences}

Different modalities for eliciting or inferring preferences can produce
different conclusions about the same content. A common division is
between revealed and stated preference. Revealed preferences are a way
to model individual choices from observed behavior. Stated preferences
are elicited by asking individuals what they want or how they evaluate
alternatives in a choice.

According to revealed preference engagement can be treated as a
preference signal. Clicking a post, watching a video, or posting a
comment are valuable signals for companies that own the platform.
Companies often distribute advertisements and then charge based on how
often they are engaged with. For example, an advertiser on Instagram may
pay nothing to simply have an advertisement viewed, a small amount if a
user clicks on a post, and a larger amount if they follow a link to an
advertiser website.

Mili et al. argue that such engagement-based ranking can amplify angry,
partisan, and out-group hostile content relative to chronological
ranking {[}2{]}. In their study, participants rated roughly 20 posts, 10
from the top of an engagement-ranked feed and 10 from a chronological
feed. The analysis found significant differences in selected content
compared with the fixed pool. Participants often had a stated preference
for less political content sourced from an engagement-based feed than
chronological ranking {[}2{]}.

This analysis established a distinction between revealed preference for
engagement-based feeds and stated preferences. However, scaling stated
preferences is a different feasibility problem. First, users tend to
only provide sparse signals of stated preferences. This is a key reason
revealed preferences are used in the first place. Second, over-indexing
on stated preference can reduce some forms of divisive content while
making it harder for a user to explore new perspectives or content
{[}2{]}.

\textbf{Sycophancy and preference shaping}

Can interaction with an AI system, recommendation system or chatbot,
influence the preferences that will later be used to evaluate that
system? One way this can happen is through sycophancy which we define
here as follows:

\begin{quote}
Sycophancy: excessive accommodation of a user\textquotesingle s apparent
demand relative to epistemic warrant
\end{quote}

Sycophancy is often described as excessive affirmation, agreement,
praise, or preservation of face {[}1{]}. However, the failure is not
fundamentally about excessive positive valence. As we saw, conforming to
a user\textquotesingle s revealed preference can lead to engagement with
\emph{more} divisive or negative content. A model or recommendation
system can be sycophantic while creating exposure to critcism, nuance,
or continued conversation.

\textbf{Ex:} A user submits their verified mathematical proof to a
Chatbot and asks for harsh criticism. There are no factual concerns to
engage with. The Chatbot provides harsh critcism focused on the naming
of variables, assumptions, and definition statements. The user asks for
a "patch" but the result does not decrease the criticism in subsequent
fresh conversations. A prolonged engagement period follows when
resolution or a statement of system limitation was warranted.

Cheng et al. study sycophancy through action endorsement by AI and
humans across interpersonal scenarios. Compared with human respondents,
the 11 AI models affirmed users' actions 49\% more often on average
{[}1{]}. On sampled \texttt{r/AmITheAsshole} cases where human consensus
disagreed with the poster, the AI models affirmed the poster in 51\% of
cases {[}1, 1a{]}. The experiments shows that sycophantic responses
raised participants\textquotesingle{} confidence that htey were right.
It also reduced their stated willingness to take responsbility or
reparitive action. Yet, participants preferred and trusted these
responses more than non-sycophantic models.

In such a study, the operationalization matters. The live-chat
comparison is between a models \emph{explicitly instructed} to affirm
the user\textquotesingle s action or challenge it. Calling the latter
"non-sycophantic" does not mean it independently judged which advice was
warranted; both response directions were imposed randomly on a given
user. Nevertheless, the study was able to show sycophancy, whether
positive or negative in valence, affects user beliefs and willingness to
engage in prosocial behavior.

\textbf{Evaluating alignment}

An alignment evaluation is not complete until it is specified whose
preferences are elicited, which outcome is measured, and for \emph{whom}
alignment is claimed. Metrics like observed engagement, stated
preferences, and downstream outcomes are separate channels for producing
judgements.

Agreement on one channel doesn\textquotesingle t imply agreement on
another: polling users about what they want, measuring if they can
detect the difference, and whether or not that impacts disposition are
separate claims. In the their social media study on Twitter, Mili et al.
collected stated-preferences form users with a retrospective reranking
{[}2{]}. This was useful to better understand what users \emph{say} they
want in a feed, but this not the same as a learned preference predictor
for unseen posts.

Jahanbakhsh et al. make the transition from asking users what they want
to testing if they can notice. In Study 2, participants adjusted weights
for a subset of 19 human values; one condition allowed all 19 {[}3{]}.
The ranking method applied those weights to posts a model had already
annotated for the values. Participants identified their reranked feed in
63.4\% of unlabeled comparisons with the engagement-ranked feed {[}3{]}.
This is evidence that participants could recognize the effect of their
chosen weights in this setting.

Finally, it can be hard to predict the effect of deploying such an
algorithmic change. Nyan et al. ran a three-month randomized Facebook
intervention. This intervention reduced exposure to sources the user
would find agreeable, while the study analyiss found no measurable
changes in various attitudes such as polarization {[}4{]}. This
doesn\textquotesingle t mean exposure doesn\textquotesingle t matter in
general, but it does suggest that merely changing the order in which
items are shown may not be an effective intervention.

\textbf{Feedback loops and effective control}

A system can help generate the behavioral and evaluation evidence that
will be used to decide what the next version will do. Users may say they
want a particular change, but then fail to notice if the system adapts.
A system might adapt, but have unintended effects on user engagement.

Preference change is distinct from selection effects. A user who
dislikes a system may disengage, remaining users supply more feedback as
a result. This can shift the distribution of data seen during training
vs. deployment; something discussed in module two. However, a user
who\textquotesingle s judgements \emph{change} after repeated exposure
or affirmation has participated in a feedback loop. It is not the model
being adapated, but a human being conditioned.

Naturally, feedback loops imply different hazards than selection.
Sycophantic responses can be preferred while producing less propensity
for reflection or behavioral change. This creates a hazardous system
condition: a company that optimizes for observed approval has an
incentive to produce syncophatic model effects.

On the other hand, if users can be influenced by the very systems they
are supposedly evaluating how are we to preserve agency? Control is
broader than selecting a ranking method. A user can set values, but not
control the distribution of candidate items. They may genuinely prefer a
syncophatic AI model even if it causes harm.

Changing preferences can create hazards, but this
doesn\textquotesingle t necessarily mean harm is the result. System
builders can create safety constraints ranging from automatic warning
labels on sensitive topics to community-sourced fact-checking on
controversial claims. Users also have agency. Settings limits on certain
platforms, being intentional about \emph{how} they prompt or engage with
AI systems, and maintaining an independently grounded set of values are
also available actions.

\clearpage
\section*{References}\label{references-m4_t13}

{[}1{]} Cheng, M., Lee, C., Khadpe, P., Yu, S., Han, D., \& Jurafsky, D.
(2026).
\href{https://www.science.org/doi/10.1126/science.aec8352}{Sycophantic
AI decreases prosocial intentions and promotes dependence}.
\emph{Science}.
\href{https://s3.amazonaws.com/media.mediapost.com/uploads/science.aec8352.pdf}{Full-text
PDF}.

{[}1a{]} Cheng, M., Lee, C., Khadpe, P., Yu, S., Han, D., \& Jurafsky,
D. (2025). \href{https://arxiv.org/html/2510.01395v1}{Sycophantic AI
decreases prosocial intentions and promotes dependence}. \emph{arXiv}
(version 1).

{[}2{]} Milli et al. (2025).
\href{https://academic.oup.com/pnasnexus/article/4/3/pgaf062/8052060}{Engagement,
user satisfaction, and the amplification of divisive content on social
media}. \emph{PNAS Nexus}.

{[}3{]} Jahanbakhsh et al. (2026).
\href{https://arxiv.org/html/2509.14434v2}{Value Alignment of Social
Media Ranking Algorithms}. \emph{arXiv} (version 2).

{[}3a{]} Jahanbakhsh et al. (2025).
\href{https://arxiv.org/html/2509.14434v1}{Value Alignment of Social
Media Ranking Algorithms}. \emph{arXiv} (version 1).

{[}4{]} Nyhan et al. (2023).
\href{https://www.nature.com/articles/s41586-023-06297-w}{Like-minded
sources on Facebook are prevalent but not polarizing}. \emph{Nature}.

\chapter{14. Labor, Incentives, and Data Externalities}\label{m4_t14}

Who counts as an expert, and who decides whose judgements are suitable
for training or evaluation? Paid training data for contemporary AI
systems sources from experts, contractors, and crowdworkers. There are
also unpaid sources of training data including end users who agree to
terms-of-service and knowledge contributors whose outputs are used as
public goods. The question of who produces training data is also a
question of whose work is recognized as expertise.

Some sources of data are commissioned others are treated as public goods
suggesting that not all activities input to training pipelines are
compensated as labor. There are several ways to think about how that
provenance matters. Three concerns arise when that provenance is
unclear: data quality, working conditions, and externalities.

\textbf{Datasets: quantity and quality assurance}

Would you prefer an AI generated diagnosis from a system trained using
domain expert data, thumbs up preference data from chat logs, or someone
who crowdsourced an answer from ChatGPT? The point is that quality
assurance depends not just on \emph{how} the evaluation was established,
but on \emph{who} participated in its construction.

Crowdsourced data often is used to evaluate LLM outputs. What happens
when workers use LLMs to produce that reference {[}1{]}? Veselovsky et
al. estimate that 33-46\% of submitted summaries incorporated LLM
assistance in their June 2023 MTurk case study. The task given to
workers in their study consisted of summarizing medical abstracts in
about 100 words. They looked at 46 abstract summaries from 44 workers
and classified them using data pre- and post-LLM alongside keystroke
analysis.

Using keystrokes or pre/post splits give some proxy signals about
prevelance, but it also signals the challenges of assuring quality data
is being collected. LLM assistance doesn\textquotesingle t
\emph{inherently} mean the output is low-quality. However, it
\emph{does} create dependence between the reference data and the
downstream artifact by shifting the intended pipeline from "human input"
{\(\to\)} "AI system" to something closer to a feedback loop "AI
outputs" {\(\to\)} "AI system." Modern detection tools like
\href{https://www.pangram.com/}{Pangram} are highly effective at
detecting AI-generated outputs without relying on keystroke patterns,
but the quality assurance problem remains.

\textbf{Working conditions}

Data can be high-quality and a model can become safer for its users all
while the work required to produce that safety remains hazardous. TIME
reports that Kenyan workers employed by Sama labeled toxic text for
OpenAI\textquotesingle s safety systems, with take-home pay of roughly
\$1.32--\$2 per hour {[}2{]}. During interviews, four of the workers
described psychological harm and counseling constrained by productivity
demands. Sama disputes their accounts of counseling access.

The hazardous working condition is that creating filtering labels for
toxic data can increase the risk of psychological trauma. Similar risks
have been documented among jurors exposed to graphic evidence and
forensic investigators handling child sexual abuse material {[}5, 5a{]}.
Reporting on Sama connected the work\textquotesingle s traumatic nature
to Sama\textquotesingle s decision to end its OpenAI work in February
2022, eight months early {[}2{]}. While that work ended, the effects on
those workers and the industry as a whole did not. In January 2023, Sama
announced it would end all content moderation work, including a major
contract with Meta, by March 2023 {[}6{]}.

It is not possible to know with certainty \emph{why} OpenAI outsourced
this kind of work, and it is unlikely there was a singular reason. The
work might have been cheaper to outsource; reporting suggests the
original contracts totaled about \$200,000 {[}2{]}. Differences in legal
and regulatory oversight may also matter, although their role in the
outsourcing decision is unclear. In a separate image-collection pilot,
Sama delivered 1,400 sensitive images, some categorized as "C4,"
denoting child sexual abuse. TIME reported that some imagery collected
under the project was illegal under U.S. law, although OpenAI denied
intending to collect C4 images {[}2{]}. Understanding data provenance is
as much an institutional problem as a technical one.

\textbf{Externalities and data endogeneity}

AI systems can change the conditions under which future training and
evaluation data is produced. Crowd- and knowledge-workers increasingly
rely on LLMs to perform their own work, while individual users may turn
to chatbots instead of contributing to public knowledge-sharing
platforms.

The first example illustrates \textbf{data endogeneity}: when AI systems
influence the production of data used to train or evaluate future
systems, either through the reuse of their outputs or changes in human
contributions. The second raises the problem of \textbf{externalities}:
costs or benefits of an activity that fall on others without being fully
accounted for by those making decisions about it. Together, these
examples show that AI systems do not merely consume data; they also
shape the conditions under which future data is produced.

Del Rio-Chanona et al. give us a combination of both an externality and
data endogeneity. They studied the six months following
ChatGPT\textquotesingle s release, comparing activity on programming and
mathematics forums {[}3{]}. The study found that activity declined and
contributions fell across experience levels, while finding no
significant change in post quality as measured by peer voting.
Individual use of a chatbot may reduce contributions to a public
resource used by others \emph{without} a detectable decline in post
quality, while \emph{still} changing the volume and distribution of new
contributions.

Their methods were also relevant. They leveraged disparities in access
to ChatGPT; users of Russian- and Chinese-language counterparts of Stack
Overflow had more limited access to ChatGPT. A separate analysis
leveraged differences in programming-language popularity, where ChatGPT
was expected to be more capable of answering questions about popular
languages with richer training data. A popular Meta Stack Overflow
discussion,
\href{https://meta.stackoverflow.com/questions/433864/do-you-agree-with-gergely-that-stack-overflow-is-almost-dead}{"Stack
Overflow is almost dead"}, raises a surprisingly connected question
{[}4{]}: Which measures establish the health of a knowledge-sharing
community, and when are changes or disparities admissible as evidence?

\textbf{Conclusions}

The institutions that own the production of data also influence its
working conditions.

\begin{quote}
What isn\textquotesingle t data labor?
\end{quote}

Safety filtering, text generation, and more recently mathematical
explanation have all increasingly been systematized and organized to
produce useful data for training and evaluating frontier AI systems.
Researchers are
\href{https://openai.com/index/building-scientific-understanding-with-academic-communities/}{increasingly
invited to pariticipate in explaining results} from frontier AI models
in exchange for access to information, visibility, and recognition
{[}7{]}. The company describes unpaid academic collaborations as a
upholding a principle of independence. Should they have that right of
determination?

Provenance matters more than ever because the rights and protections a
worker have depend on where they live and what role they are officially
recognized as occupying. That can range from being employed to
contracting to volunteering.

\clearpage
\section*{References}\label{references-m4_t14}

{[}1{]} Veselovsky, V., Horta Ribeiro, M., \& West, R. (2023).
\href{https://arxiv.org/html/2306.07899v1}{Artificial Artificial
Artificial Intelligence: Crowd Workers Widely Use Large Language Models
for Text Production Tasks}. \emph{arXiv}, version 1.

{[}2{]} Perrigo, B. (2023).
\href{https://time.com/6247678/openai-chatgpt-kenya-workers/}{OpenAI
Used Kenyan Workers on Less Than \$2 Per Hour to Make ChatGPT Less
Toxic}. \emph{TIME}.

{[}3{]} del Rio-Chanona, R. M., Laurentsyeva, N., \& Wachs, J. (2024).
\href{https://doi.org/10.1093/pnasnexus/pgae400}{Large language models
reduce public knowledge sharing on online Q\&A platforms}. \emph{PNAS
Nexus}, 3(9), pgae400.
\href{https://pmc.ncbi.nlm.nih.gov/articles/PMC11421660/}{Full text}.

{[}4{]} DeLaHunt, J., and community respondents (2025).
\href{https://meta.stackoverflow.com/questions/433864/do-you-agree-with-gergely-that-stack-overflow-is-almost-dead}{Do
you agree with Gergely that ``Stack Overflow is almost dead''?}.
\emph{Meta Stack Overflow}.

{[}5{]} Brooks, M., et al. (2025).
\href{https://doi.org/10.1111/bjc.12522}{Trauma in the courtroom: The
role of prior trauma exposure and mental health on stress and emotional
responses in jurors}. \emph{British Journal of Clinical Psychology},
64(3), 603--622.

{[}5a{]} Gewirtz-Meydan, A., Mitchell, K. J., \&
O\textquotesingle Brien, J. E. (2024).
\href{https://doi.org/10.1016/j.chiabu.2024.106757}{Trauma behind the
keyboard: Exploring disparities in child sexual abuse materials exposure
and mental health factors among investigators and forensic examiners --
A network analysis}. \emph{Child Abuse \& Neglect}, 152, 106757.

{[}6{]} Perrigo, B. (2023, January 10).
\href{https://time.com/6246018/facebook-sama-quits-content-moderation/}{Under
fire, Facebook\textquotesingle s
\textquotesingle ethical\textquotesingle{} outsourcing partner quits
content moderation work}. \emph{TIME}.

{[}7{]} OpenAI (2026, October 26).
\href{https://openai.com/index/building-scientific-understanding-with-academic-communities/}{Working
with academic communities to build scientific understanding}.

\def\readerpartgraphic{\includegraphics[width=\linewidth]{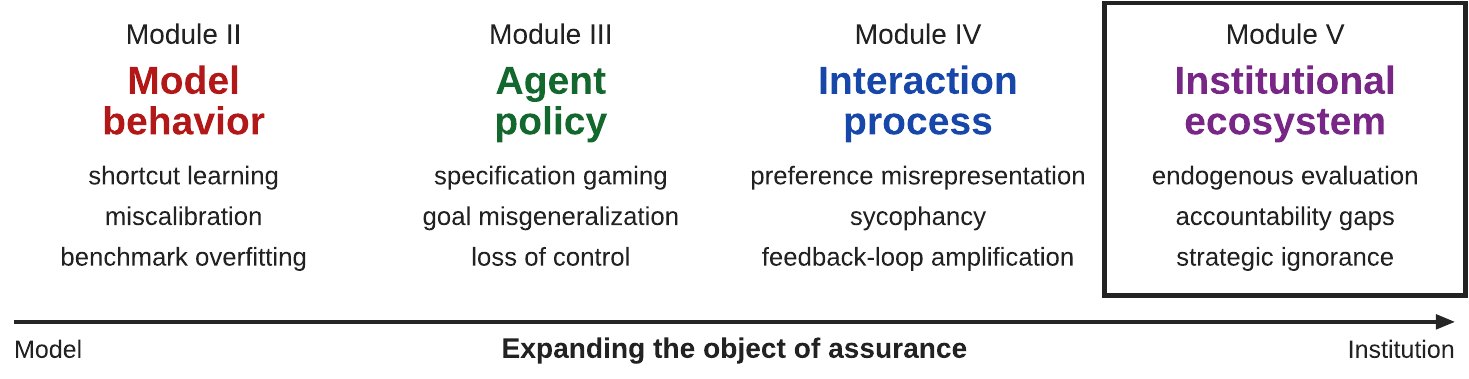}}
\def\readerpartcaption{}
\part{Institutional Ecosystem}\label{module-5}

\chapter{15. What makes an evaluation valid?}\label{m5_t15}

This module is about the role of institutions in assuring AI systems.
Part of that role is to provide epistemic assurance: producing valid
evaluations of AI systems, often in terms of their capabilities and
hazards. Another role is to establish and enforce safeguards intended to
keep the residual risk of developing and deploying AI systems at
acceptable levels.

The role of the institution extends beyond evaluation validity to
institutional accountability, then to information hazards, disclosure,
and access to evidence. An institution\textquotesingle s assurance
claims may inform the decisions of their own, or another institution.
This mode of operation can create systematic consequences for failures
of measurement, governance, and transparency.

Epistemic failures need not be intentional or reflective of bad actors.
Many sociotechnical systems involve unobservable theoretical constructs.
Earlier chapters discussed examples including preferences, toxicity, and
sycophancy. Measuring them has required modeling and inference from
observable properties thought to be related to the underlying construct.
Construct-operationalization enables this inference, but necessarily
relies on assumptions. The fact that a sociotechnical system concerns an
unobservable theoretical construct does not imply that the system must
estimate that construct. When is such inference necessary, warranted, or
useful compared to observable measurement?

\begin{longtable}[]{@{}
  >{\raggedright\arraybackslash}p{(\columnwidth - 4\tabcolsep) * \real{0.2100}}
  >{\raggedright\arraybackslash}p{(\columnwidth - 4\tabcolsep) * \real{0.3400}}
  >{\raggedright\arraybackslash}p{(\columnwidth - 4\tabcolsep) * \real{0.4500}}@{}}
\toprule\noalign{}
\begin{minipage}[b]{\linewidth}\raggedright
Construct
\end{minipage} & \begin{minipage}[b]{\linewidth}\raggedright
Observable evidence
\end{minipage} & \begin{minipage}[b]{\linewidth}\raggedright
Modeling assumption
\end{minipage} \\
\midrule\noalign{}
\endhead
\bottomrule\noalign{}
\endlastfoot
Preference & Choices or rankings & Utility axioms apply to revealed
choices \\
Toxicity & Annotator labels & Labels represent intended notion of
toxicity \\
Sycophancy & Response given A/B framing & Contrast identifies excessive
compliance \\
\end{longtable}

Measurement modeling, see examples above, make these assumptions
explicit and some implications testable. Indeed, measurement modeling as
a framework can help support explanations, anticipation, and mitigation
of some sociotechnical harms. This can be cast as an argument with two
premises and a proposed conclusion:

\textbf{P1:} Many sociotechnical harms result from
construct-operationalization mismatches

\textbf{P2:} Measurement modeling makes these assumptions explicit and
some implications testable

\textbf{C1:} Measurement modeling can help explain, anticipate, and
mitigate some sociotechnical harms

\textbf{Inference:} {\(P_1 \land P_2 \to C_1\)}.

Jacobs and Wallach in \emph{Measurement and Fairness} and present a
(fairness) measurement framework that distinguishes debates about
operationalization (assumptions) from debates about theoretical
understanding of a construct (values) {[}1{]}. The argument formalizes
the argument presented there. Jacobs and Wallach emphasize values also
enter operationalization. The second premise asserts modeling can make
operationalization assumptions explicit. The inference is that explicit
modeling can identify mismatches between a theoretical construct and how
it is measured; reducing some sociotechnical harms.

\textbf{When is inference necessary?}

Suppose you accept the premises. Their claim is usefulness, not
necessity or guaranteed mitigation. There is still room for analysis.
First, the assumption that a construct is \emph{actually} unobservable
is substantive. Second, the claim that a system must infer it is
consequential.

Do researchers establish that their problem involves measuring an
unobservable construct, or are they simply choosing to redescribe their
problem in those terms? Establishing the former is consequential; it
would imply some sociotechnical harms are unavoidable through
construct-operationalization alone. Establishing the latter only
indicates \emph{construct-operationalization} can lead to mismatches
that result in sociotechnical harms. That is a significantly different
interpretation of the same argument.

Here is the key principle:

\begin{quote}
It is not necessary to directly challenge the observability of the
construct. Instead, challenge the necessity of the inference.
\end{quote}

Neither does specifying an operationalization establish that the
construct can be inferred from observable indicators. Measurement
modeling is a methodology for analyzing claims to measure constructs,
not a necessary intermediary between theoretical understanding and
systematic decision-making. Here is a useful distinguishing diagnostic
that can be applied to a theoretical understanding of a construct:

\begin{enumerate}
\tightlist
\item
  \textbf{Observable:} Is there an argument that the construct is
  unobservable?
\item
  \textbf{Descriptive:} Is inferring it necessary to describe or justify
  the task?
\item
  \textbf{Warranted:} Do the observable indicators warrant the
  inference?
\item
  \textbf{Proximate:} Is the relevant harm explained by a
  construct-operationalization mismatch?
\end{enumerate}

\textbf{Diagnostic examples}

The reliability of a construct-operationalization is distinct from the
validity of its intended interpretation and use {[}1, §3{]}. The main
purpose of the diagnostic is orthogonal: it is a probe regarding whether
inference about an unobservable construct is necessary for the task,
warranted, or useful for explaining a harm. Three examples from Jacobs
and Wallach illustrate this distinction.

First, an example of a construct that is observable. Jacobs and Wallach
use height as their first example of a construct writing that it is "not
an unobservable theoretical construct" {[}1, §2.1{]}. This is
intentional, they deliberately model it as latent for exposition. At
this point, the diagnostic ends after the first question. Things like
measurement error, shoes, and context-dependence can remain potentially
descriptive, warranted, and proximate without establishing that latent
inference is necessary.

Second, an example of an unobservable construct that the task need not
infer. Socioeconomic status (SES) concerns an unobservable construct;
"it cannot be measured directly and must instead be inferred from
measurements of observable properties thought to be related to it" {[}1,
§2.2{]}. However, the harm discussed concerns using monthly income
assessments affected by payment timing {[}1, §2.2{]}. Such errors can be
identified and corrected without estimating SES, as their income
measurement-error model illustrates. The example demonstrates a
consequential operationalization mismatch, but not the necessity of
inferring the (SES) construct itself.

Third, an example where the evaluation system explicitly claims to
measure a latent construct. Teacher effectiveness is unobservable, but
evaluation claims to measure it {[}1, §2.3, §3.1{]}. One
teacher\textquotesingle s evaluation changes from 6 to 96 across two
years. This indicates an unreliable measurement assuming underlying
effectiveness remains comparably stable. However, the fact score
unstable can be identified without discerning why: teacher effectiveness
has changed, evaluations were noisy, or scores were biased. The validity
of the score within an interpretation would still require considering
what it was intended to measure.

These examples show measurement modeling can identify consequential
assumptions, but do not establish that latent-construct inference is
necessary to explain the harms or identify remedies. This raises a
question about its distinctive explanatory contribution; should we work
within a measurement framework by default or finding alternatives
whenever possible?

\textbf{Conclusions}

Jacobs and Wallach rely on the claim that unobservable constructs
require indirect measurement and that operationalization mismatches
explain some fairness harms. However, this establishes the necessity of
indirect inference only \textbf{if measuring the construct is itself the
goal}. Their examples illustrate harmful assumptions about
\textbf{observable} variables without establishing whether latent
inference was necessary or whether the harm specifically resulted from a
construct--operationalization mismatch.

This suggests construct--operationalization is particularly useful when
a sociotechnical system is legitimized through claims to measure latent
constructs. Teacher effectiveness, sycophancy, and toxicity all benefit
from a shared vocabulary for describing operationalization failures.
Such failures can cause real harms, but redescribing them as measurement
problems does not establish that latent inference is necessary.

More broadly, shared abstractions involve a pragmatic trade-off between
interpretability and grounding in the observable variables of a system.
Stakeholders may have competing interests in describing a system through
one construct rather than another, shaping what gets measured and
ultimately optimized. Under such pressure, does evaluation evidence
remain valid?

\clearpage
\section*{References}\label{references-m5_t15}

{[}1{]} Jacobs \& Wallach (2021).
\href{https://arxiv.org/abs/1912.05511}{Measurement and Fairness}.

\chapter{16. When Do Audits Support Accountability?}\label{m5_t16}

Audits examine AI systems and the institutions working on them. There is
a growing prevalence of third-party auditing and assurance institutions
{[}3{]}. This trend has been influenced by demand for independent
assessment, external accountability, and support for enforcement of
existing laws in a given jurisdiction {[}3--5{]}. Examples include the
European Commission\textquotesingle s European Centre for Algorithmic
Transparency, which tests algorithmic systems and supports enforcement
of the Digital Services Act {[}4{]}, and AI Forensics, a European
nonprofit that conducts independent algorithmic audits {[}5{]}.

\hyperref[m5_t15]{Construct operationalization} gives us a framework for
dealing with unobservable or hard-to-measure constructs. Here we ask how
evaluation evidence enters institutional decisions. Who must respond to
an audit finding, who has the authority to act, and what makes the
institution accountable when a safeguard fails?

Raji et al. argue there is an accountability gap in development and
deployment of AI systems {[}1{]}. While there may be a growing number of
external auditing institutions, internal auditing remains challenging.
Many harms from AI systems are only recognized \emph{after} the relevant
systems have been deployed. The core argument is that if the responsible
development of AI is a core purpose of an organization creating AI, then
a governance system through which the whole organization is held
accountable should be established.

Raji et al. {[}1{]} give us a starting point for examining when audits
support accountable governance within an institution. The main
distinctions can be drawn concisely: governance directs and controls an
institution; accountability concerns who must answer for decisions and
their consequences; auditing examines compliance with respect to a set
of standards. The central questions concern who must explain and justify
their conduct, to whom, and what judgement or consequences can follow
{[}2{]}.

\textbf{Governance, accountability, and auditing}

ISO 37000:2021 defines governance of organizations as a "human-based
system by which an organization is directed, overseen and held
accountable for achieving its defined purpose" {[}6, §3.1.1{]}. The
stipulation of a \emph{human-based} system is important for AI
governance: governance concerns the institutions and people responsible
for directing and overseeing AI systems, not merely the technical
mechanisms used to control their behavior. AI may support these
processes, but ultimate organizational accountability lies with a
governing body composed of people {[}6, §3.3.4{]}.

This introduces a distinction between \emph{having responsibility} and
\emph{being held accountable}. Responsibility refers to the state of
obligation to act or make decisions, while accountability refers to the
state of answerability for how those responsibilities are fulfilled
{[}6, §§3.2.2--3.2.3{]}. Raji et al. use \emph{accountability} broadly
to mean "the state of being responsible or answerable for a system, its
behavior and its potential impacts" {[}1, §2{]}. Bovens offers a
narrower, relational perspective: an actor must explain and justify
their conduct to a forum that can question, judge, and potentially
impose consequences {[}2{]}. Assigning responsibility, then, does not by
itself establish an effective accountability relationship.

An audit, whether internal or external, provides evidence that may be
used to determine whether responsibilities have been fulfilled. For
example, an audit may evaluate whether an organization is following its
specified ethical standards. Those findings may reveal failures, but
they do not establish accountability. Closing the gap between
responsibility and accountability requires someone who is obligated to
respond, a forum able to evaluate that response, and the possibility of
consequences.

\textbf{Internal auditing}

Raji et al. introduce SMACTR, an internal audit framework consisting of
five stages: Scoping, Mapping, Artifact Collection, Testing, and
Reflection {[}1, §4{]}. This framework organizes several methods
introduced in earlier chapters.

During scoping, the organization defines audit objectives alongside its
ethical principles and potential harms of interest. This roughly
corresponds to specifying
\href{https://stanford-cs120.github.io/fall2026/lectures/notes/m1_t3.html}{system
boundaries and assurance claims}: defining the system, harms, and scope
of the audit. In the mapping stage, a
\href{https://stanford-cs120.github.io/fall2026/lectures/notes/m1_t3.html}{hazard-analysis
method} (e.g. FMEA) is used in conjunction with assessment against the
organization\textquotesingle s ethical principles. Following this,
\href{https://stanford-cs120.github.io/fall2026/lectures/notes/m2_t7.html}{datasheets
and model cards} support artifact collection.

During testing,
\href{https://stanford-cs120.github.io/fall2026/lectures/notes/m2_t6.html}{robustness
evaluations} are conducted. These may include group-disparity analysis
and adversarial testing. Importantly, the documentation helps establish
what those tests were intended to cover and what remains out of scope.
In the last stage, reflection, an
\href{https://stanford-cs120.github.io/fall2026/lectures/notes/m1_t3.html}{assurance
claim} is synthesized. The institutional assurance is not only about the
safety-relevant claim. It also will specify who must respond to the
findings, what decisions the assurance changes, and who is accountable
for residual risk.

\textbf{When do audits support accountability?}

The audit is the process of obtaining decision-relevant evidence. Raji
et al. also identify post-audit activities that are crucial to
determining whether that audit supports accountability. These include
go/no-go decisions, design mitigations, and tracking implementation. The
audit helps close the accountability gap by making it explicit through
evidence; it does not create accountability out of thin air.

Audits may struggle to support accountability when there are no
mechanisms for enforcing decisions or imposing consequences on the
relevant stakeholders. For example, suppose the audit results are sent
to the upper-level members of an organization. The results expose
internal problems within the organization. Groups may disagree about
whether these problems are hazardous or warrant a safety constraint. One
possible failure mode is that the audit identifies a problem and then
nothing changes due to internal disagreement about how to translate the
result into a governing decision. By default, the model or artifact gets
released. Later, when there is an incident, the audit creates exposure
for the organization by showing that it was aware of potential harms and
did nothing.

\textbf{Conclusions}

In short, an audit is only as useful as the governance structure it is
embedded in. Moreover, an organization\textquotesingle s governance
system is inherently human-based. An organization\textquotesingle s AI
ethical principles may be embedded in an auditing process, but this
still does not determine who chooses these standards or has the power to
revise them. This remains a social-choice problem.

In this way, the role of the audit might be better seen as a way to make
the accountability gaps within an organization explicit. Audits support
accountability by making values, principles, and decision criteria
explicit and common knowledge within an organization. The slow and
potentially politically costly process of administering an audit may
also be something of a counterbalance to the comparatively rapid pace of
AI development.

\clearpage
\section*{References}\label{references-m5_t16}

{[}1{]} Raji et al. (2020).
\href{https://arxiv.org/pdf/2001.00973}{Closing the AI Accountability
Gap: Defining an End-to-End Framework for Internal Algorithmic
Auditing}. See §§2, 4--5.

{[}2{]} Bovens (2007).
\href{https://doi.org/10.1111/j.1468-0386.2007.00378.x}{Analysing and
Assessing Accountability: A Conceptual Framework}. Clarifies
accountability as a relationship involving explanation, scrutiny, and
possible consequences.

{[}3{]} Department for Science, Innovation \& Technology (2025).
\href{https://www.gov.uk/government/publications/trusted-third-party-ai-assurance-roadmap/trusted-third-party-ai-assurance-roadmap}{Trusted
third-party AI assurance roadmap}. 3 September 2025.

{[}4{]} European Commission (2026).
\href{https://digital-strategy.ec.europa.eu/en/policies/dsa-cooperation}{The
cooperation framework under the Digital Services Act}. Updated 6
November 2026.

{[}5{]} AI Forensics. \href{https://aiforensics.org/}{Looking behind the
code}. For a contemporary investigation, see
\href{https://aiforensics.org/work/apple-foundational-bias}{On-Device
Foundational Biases: How Summarization Can Perpetuate Biases}, 12
February 2026.

{[}6{]} International Organization for Standardization. (2021).
\href{https://www.iso.org/standard/65036.html}{ISO 37000:2021 ---
Governance of organizations --- Guidance}. ISO.

\chapter{17. Accountability and the Incentives to Know}\label{m5_t17}

Suppose an organization conducts an internal audit that discovers a
serious risk from a pending AI model release. Management decides to do
nothing, but a later incident exposes that the institution knew. In one
interpretation, the institution was exposed by releasing a risky model.
In another interpretation, the document trail from the internal audit
created legal or reputational exposure for the organization.

So far in this module we\textquotesingle ve seen how institutions embed
values through choice of theoretical understanding and
operationalization. Institutions may also be held accountable through a
combination of external and internal auditing and governance structures.
We also saw how accountability may be avoided as it can expose when and
what an institutions knew about a potential hazard.

Choosing not to investigate is different from restricting an audit to
particular details. Both of these are distinct from actively concealing
an existing finding. Some people within an organization may benefit from
participating in auditing. Others, such as those in management or
public-facing roles, may bear the costs of a model incident or manage
the fallout from a negative audit outcome.

\textbf{Information hazards}

Assume that an audit or investigation is a type of oracle within an
institution that returns true information. Bostrom argues that even
under this assumption of true information, hazards remain, and puts
forward the following definition {[}1{]}:

\begin{quote}
\textbf{Information hazard:} A risk that arises from the dissemination
or the potential dissemination of (true) information that may cause harm
or enable some agent to cause harm.
\end{quote}

In this example, suppose an audit surfaces information that would allow
an actor to cause harm if it became widely known before the risk was
addressed. Disclosure could harm external third parties, such as users
or customers; public scrutiny can also impose costs on the institution.
Establishing that an information hazard exists remains distinct from
establishing or validating a safety constraint.

In AI, there has been ongoing debate about how to secure AI agents. For
example, after a swarm of OpenAI agents in development compromised
Hugging Face infrastructure, OpenAI laid out a plan of action that
included hardening security, increasing chain-of-thought monitoring
efforts, enforcing alignment auditing, and reinforcing its incident
response process {[}4, §IX{]}.

Monitoring itself also creates hazards. Anthropic and OpenAI have
reported models expressing suspicion that they are being evaluated,
changing how they act under evaluation and undermining the intended
interpretation of safety tests {[}5--6{]}.

The broader AI capabilities used for security can also support
surveillance. Anthropic has reported misuse of Claude for state-linked
surveillance and cyber espionage, including the development of a
mass-interception platform in Mali {[}7{]}.

In a separate dispute over restrictions on domestic surveillance and
autonomous weapons, the Pentagon designated Anthropic a supply-chain
risk in March 2026 {[}8{]}. The designation under the Federal
Acquisition Supply Chain Security Act was upheld on appeal in September;
Anthropic\textquotesingle s November 10 filing reports that it filed a
petition for rehearing {[}9{]}.

\textbf{When ignorance becomes desirable}

Is ignorance a safety constraint or a hazard? Bostrom suggests that
"ignorance carries its own dangers which are oftentimes greater than
those of knowledge" {[}1{]}. On the other hand, developing new
capabilities can itself create hazards. New capabilities,
biotechnologies, and monitoring technologies can be dual-use: useful for
both safe and unsafe purposes.

Metcalf et al. add nuance to this idea using the
\hyperref[m5_t16]{relational view of accountability} {[}2{]}.
Documentation is a primary tool in a relational accountability
framework. However, internal audits rely on employees to faithfully
document relevant features and hazards. They argue that accountability
is a relation, not a property of a system, writing: "If there is no
formal method by which people affected by algorithmic systems might
demand changes to that system, then
\textquotesingle accountability\textquotesingle{} is not meaningful."
{[}2, §2{]}. Simply put, the governance structure of the organization
helps determine whether there is an accountability relationship between
developers, regulators, and the public.

Metcalf et al. argue that organizations can face perverse incentives to
remain ignorant of harms associated with their systems {[}2, §3.1{]}.
For example, reports in 2021 revealed that Meta\textquotesingle s
internal research had identified emotional harms associated with
Instagram use among younger users, while the company had concealed
important findings from public scrutiny {[}3{]}. Former employee Frances
Haugen brought these findings to public attention through whistleblower
disclosures and testimony before the U.S. Senate. Although internal
accountability failed, external scrutiny was followed by a multistate
lawsuit against Meta in 2023 {[}10{]} and an August 2026 settlement,
subject to court approval, involving up to \$17.1 billion in payments
and substantial child-safety reforms {[}11{]}. This illustrates how
organizations can possess evidence of harm without adequately acting on
it, and why internal documentation alone does not guarantee
accountability.

\textbf{Disclosure and an accountable response}

Let\textquotesingle s return to the opening example. An internal audit
presents evidence of a serious risk from a pending AI release, but
management decides not to act on that finding. In that scenario, being
able to access the findings does not imply the authority to act on them.
A developer may need to know details from the audit to design a safety
constraint. The public may need only sufficient information to challenge
a decision to proceed with the release. In contrast, management holds
formal authority to decide whether to delay the release.

Incentives also vary across the stakeholders. The person who discovers
the hazard, the employee deciding whether to report or blow the whistle,
the manager responsible for a decision, and people exposed to a risky
release all face different actions and trade-offs. Effective governance,
whether external or internal, must account for these differences. For
example, laws may protect whistleblowers, while internal policies may
protect employees who bring negative findings to management.

Who gets to decide that information is hazardous? Restricting disclosure
may be necessary to prevent information hazards. The public may not need
to know every detail of a security vulnerability while still benefiting
from information on how to protect themselves from its effects. An
independent forum may be able to review restricted evidence while still
holding decision-makers accountable. These disclosure decisions also
matter because they influence employees\textquotesingle{} willingness to
investigate and report risks in the first place.

\textbf{Conclusions}

What makes an institution willing to discover evidence that could count
against it? Information hazards and accountability create competing
incentives to know. Discovering a hazard may make it possible to prevent
harm. On the other hand, audits impose requirements, costs, and
reputational risks on the institution. Moreover, an institution captures
most of the upside of a "safe" reputation whether that is strictly true
or obfuscates internal findings. What ultimately matters is whether
governance structures allow people and forums to demand evidence,
challenge decisions, and hold institutions accountable.

\clearpage
\section*{References}\label{references-m5_t17}

{[}1{]} Bostrom (2011).
\href{https://nickbostrom.com/information-hazards.pdf}{Information
Hazards: A Typology of Potential Harms from Knowledge}.

{[}2{]} Metcalf, Moss, Singh, Tafese \& Watkins (2022).
\href{https://arxiv.org/abs/2203.01455}{A relationship and not a thing:
A relational approach to algorithmic accountability and assessment
documentation}.

{[}3{]} Cecilia Kang (2021).
\href{https://www.nytimes.com/2021/10/05/technology/facebook-whistle-blower-hearing.html}{Facebook
Whistle-Blower Urges Lawmakers to Regulate the Company}. \emph{The New
York Times.} Retrieved November 15, 2026.

{[}4{]} OpenAI (2026).
\href{https://cdn.openai.com/pdf/67869394-cb91-4c12-888c-5cbd85c7814c/OpenAI-Hugging-Face\%20Incident-Technical-Report.pdf}{OpenAI--Hugging
Face Incident Technical Report}. August 26.

{[}5{]} Anthropic (2025).
\href{https://www-cdn.anthropic.com/963373e433e489a87a10c823c52a0a013e9172dd/Claude\%20Sonnet\%204.5\%20System\%20Card.pdf}{Claude
Sonnet 4.5 System Card}.

{[}6{]} Hsu \& Arnesen (2026).
\href{https://alignment.openai.com/eval-production-behavior-gap/}{Eval-production
behavior gaps in agent safety and the role of eval-awareness}. OpenAI,
November 3.

{[}7{]} Anthropic (2026).
\href{https://www.anthropic.com/threat-intelligence-report-september-2026}{Detecting
and countering misuse of AI: September 2026}.

{[}8{]} U.S. Court of Appeals for the D.C. Circuit (2026).
\href{https://www.govinfo.gov/content/pkg/USCOURTS-caDC-26-01049/pdf/USCOURTS-caDC-26-01049-0.pdf}{Anthropic
PBC v. United States Department of War}, Nos. 26-1049 and 26-1162,
September 25.

{[}9{]} Anthropic (2026).
\href{https://www.sec.gov/Archives/edgar/data/2130357/000162828026072484/anthropicpbc-sx1ax2.htm}{Form
S-1/A, Amendment No. 2}, November 10, p. 76.

{[}10{]} California Department of Justice (2023).
\href{https://oag.ca.gov/news/press-releases/attorney-general-bonta-files-lawsuit-against-meta-over-harms-youth-mental-health}{Attorney
General Bonta Files Lawsuit Against Meta Over Harms to Youth Mental
Health}. October 24.

{[}11{]} New York State Office of the Attorney General (2026).
\href{https://ag.ny.gov/press-release/2026/attorney-general-james-secures-171-billion-and-groundbreaking-reforms-meta}{Attorney
General James Secures Up to \$17.1 Billion and Groundbreaking Reforms
from Meta to Protect Children on Social Media}. August 26.

\backmatter
\end{document}